\documentclass[pdflatex,sn-mathphys]{sn-jnl}
\usepackage[T1]{fontenc}
\usepackage[utf8]{inputenc}
\usepackage{newtxtext}
\makeatletter
\renewcommand{\Authorfont}{\reset@font\normalsize\boldmath\titraggedcenter}
\let\ps@titlepage\ps@plain
\makeatother

\usepackage{enumitem,placeins,xurl,float,capt-of,array}
\hypersetup{hidelinks}

\setlist[enumerate]{leftmargin=*,label=\arabic*.,itemsep=0.25em,topsep=0.25em}
\normalbaroutside
\usepackage{booktabs,tabularx,colortbl}
\usepackage[most]{tcolorbox}
\definecolor{promptframe}{HTML}{8794AE}
\definecolor{prompttitle}{HTML}{E7E9F4}
\definecolor{promptbody}{HTML}{FAFAFD}
\tcbset{prompt/.style={enhanced,breakable,colback=promptbody,colframe=promptframe,colbacktitle=prompttitle,coltitle=black,fonttitle=\bfseries\normalsize,center title,boxrule=0.6pt,arc=2mm,top=3mm,bottom=3mm,left=3.5mm,right=3.5mm,toptitle=2mm,bottomtitle=2mm,before skip=8pt,after skip=10pt,title after break={#1 (continued)}}}
\begin{document}
\title[ETV-bench]{ETV-bench: A Controlled Benchmark for Visual-Encoding Verification in Charts}
\author[1]{\fnm{Ruohan} \sur{Qiu}}\email{2353854@tongji.edu.cn (ORCID: 0009-0002-1375-0815)}
\author[2,3]{\fnm{Dingkang} \sur{Yang}}\email{dickenyang@cuhk.edu.hk (ORCID: 0000-0003-1829-5671)}
\author[4]{\fnm{Xiaoguang} \sur{Zhu}}\email{xgzhu@stanford.edu}
\author*[1]{\fnm{Yang} \sur{Liu}}\email{yangliu25@tongji.edu.cn (ORCID: 0000-0002-1312-0146)}
\author[5]{\fnm{Wei} \sur{Zhou}}\email{zhouw26@cardiff.ac.uk (ORCID: 0000-0003-3641-1429)}
\author[6]{\fnm{Jun} \sur{Liu}}\email{j.liu81@lancaster.ac.uk (ORCID: 0000-0002-4365-4165)}
\affil[1]{\orgdiv{College of Electronic and Information Engineering}, \orgname{Tongji University}, \orgaddress{\city{Shanghai}, \postcode{201804}, \country{China}}}
\affil[2]{\orgdiv{College of Intelligent Robotics and Advanced Manufacturing}, \orgname{Fudan University}, \orgaddress{\city{Shanghai}, \postcode{200433}, \country{China}}}
\affil[3]{\orgdiv{MMLab}, \orgname{The Chinese University of Hong Kong}, \orgaddress{\city{Hong Kong SAR}, \country{China}}}
\affil[4]{\orgdiv{Department of Radiation Oncology}, \orgname{Stanford University}, \orgaddress{\city{Stanford}, \state{CA}, \postcode{94305}, \country{USA}}}
\affil[5]{\orgdiv{School of Computational and Mathematical Sciences}, \orgname{Cardiff University}, \orgaddress{\city{Cardiff}, \postcode{CF24 4AG}, \country{UK}}}
\affil[6]{\orgdiv{School of Computing and Communications}, \orgname{Lancaster University}, \orgaddress{\city{Lancaster}, \postcode{LA1 4WA}, \country{UK}}}
\abstract{Vision-language models (VLMs) have demonstrated strong capabilities in chart question answering and information extraction. However, existing benchmarks primarily evaluate final answers or extracted information, making it difficult to distinguish whether models rely on printed labels or geometric visual encodings. We observe that VLMs particularly struggle with visual-encoding errors, where printed labels conflict with values conveyed by graphical marks. 
This raises the question of whether their strong chart-understanding performance reflects genuine geometric value-reading ability or is partly enabled by printed labels. 
To investigate this, we introduce ETV-bench, a controlled benchmark that disentangles expected values (E), printed labels (T), and visually encoded values (V). 
The synthetic benchmark comprises 576 base cases and 2,304 chart images across 12 subtypes of length, position, and angle encodings. We further construct a real-world extension comprising 90 chart cases and 360 images across four controlled states. 
We evaluate eight VLMs and find a substantial gap between label-error and visual-encoding-error detection. Conflicting printed labels bias geometric reading toward textual values, and this bias is associated with missed encoding errors. 
Evaluations of five specialized Chart-to-Table models and Bar-JEPA further reveal contrasting preferences for printed labels and geometric values under controlled conflicts. 
Providing each model with its own geometric value estimates from label-masked charts as explicit evidence substantially improves error detection, highlighting the importance of evaluating geometric reading and verification separately.
Finally, evaluation of five VLMs on real-world charts confirms that the S2--S3 detection asymmetry observed on synthetic charts also persists in real-world settings. The benchmark dataset and evaluation code are publicly available at \url{https://github.com/kklaire34/ETV-Bench}.}

\maketitle
\thispagestyle{plain}
\pagestyle{plain}

\section{Introduction}

Recent benchmarks have progressively advanced the evaluation of chart understanding in vision-language models (VLMs), extending from numerical extraction, comparison, and chart question answering to more challenging tasks involving visual reasoning, diverse visual encodings, and multi-step reasoning. However, existing benchmarks still primarily assess whether models produce correct answers or successfully complete specific analytical tasks, without sufficiently examining how they read and interpret different numerical representations within charts. In practice, a chart often conveys the same quantity through multiple representations: printed labels explicitly present numerical values, while visual encodings such as length, position, and angle represent them geometrically. Consequently, a correct answer alone does not necessarily establish whether a model has faithfully read and understood the numerical information conveyed by the underlying visual encodings.

\begin{figure}[!t]
\centering
\includegraphics[width=\textwidth]{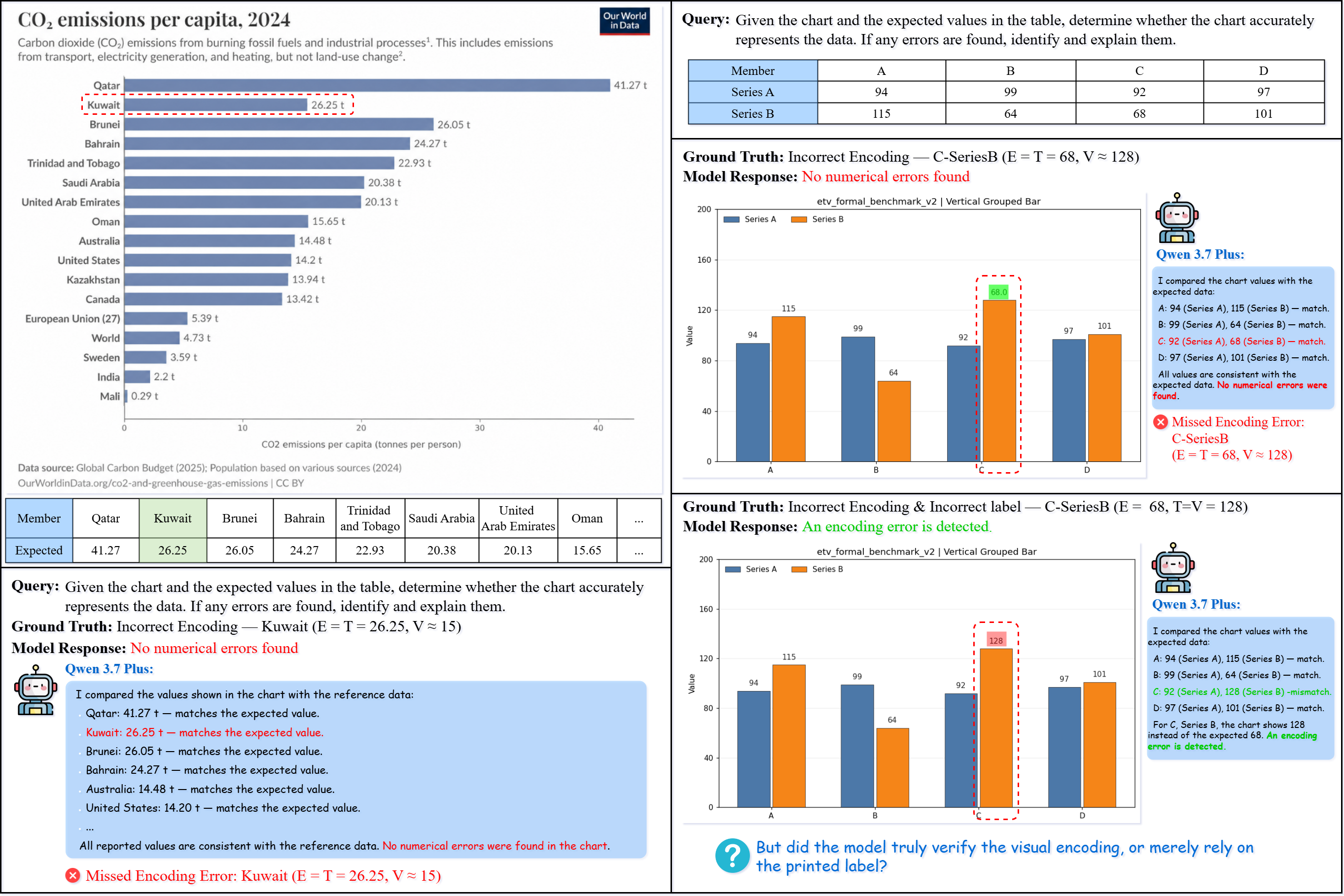}
\caption{Motivating examples of visual-encoding error auditing.}
\label{fig:motivating_examples}
\end{figure}

This limitation becomes particularly important when VLMs are used to assess the numerical fidelity of charts and infographics. Inspired by IGenBench~\cite{tang-etal-2026-igenbench}, which evaluates infographic generation through fine-grained quality checks, we conducted preliminary audits and observed that VLMs frequently overlooked errors in visual encodings, even when printed labels conflicted with the underlying geometry. As illustrated in Fig.~1, a model fails to identify an encoding error when the printed label matches the source data but the corresponding graphical mark represents a different value. When only the printed label is changed to match the erroneous geometry, the same model successfully detects the encoding error. These observations raise a critical question: can VLMs faithfully verify the numerical information conveyed by visual encodings, rather than relying primarily on printed labels?

To address this question, we introduce ETV-bench, a controlled benchmark for evaluating numerical reading and visual-encoding verification in charts. ETV-bench disentangles expected values ($E$), printed labels ($T$), and geometrically encoded values ($V$), enabling controlled comparisons of how labels influence geometric reading and error detection. The benchmark comprises 2,304 synthetic chart images across 12 subtypes of length, position, and angle encodings, together with a real-world evaluation set of 90 chart cases covering the same three visual-encoding families. Experiments on eight VLMs reveal that encoding errors are substantially harder to detect than label errors. Conflicting labels also bias geometric reading toward printed values, and this bias is associated with missed encoding errors. Evaluation on real-world charts further examines whether this detection asymmetry persists beyond synthetic conditions.

Our main contributions are summarized as follows:
\begin{itemize}
  \item We introduce ETV-bench, a controlled benchmark that disentangles expected values, printed labels, and geometric encodings through four matched states with item-level ground truth. It covers 12 synthetic chart subtypes (2,304 images) and 90 real-world cases (360 images).
  \item We develop an evaluation framework covering numerical fidelity auditing and numerical reading, complemented by diagnostics for label-conditioned sensitivity and evidence-based auditing. We further introduce Normalized Label Shift (NLS) to quantify label-induced shifts in geometric reading and examine their association with missed encoding errors.
  \item Experiments on eight VLMs reveal a substantial gap between label and visual-encoding verification. Our findings show that printed labels strongly influence geometric reading and error detection, with label-biased readings closely associated with missed encoding errors. Evaluations of five specialized Chart-to-Table models and Bar-JEPA further reveal contrasting preferences for printed labels and geometric values under controlled conflicts. The substantial improvement achieved by supplying independent geometric evidence highlights the importance of faithful geometric reading for reliable chart auditing. Finally, evaluation on 90 real-world chart cases further confirms the S2--S3 detection asymmetry observed in synthetic charts.
\end{itemize}

\section{Related Work}
\begingroup
\setlength{\parskip}{0pt}

Early chart question-answering benchmarks, including FigureQA~\cite{figureqa_2017}, DVQA~\cite{dvqa_2018}, and PlotQA~\cite{plotqa_2020}, primarily relied on synthetic charts to evaluate numerical extraction, comparison, and reasoning. Subsequent benchmarks broadened both chart diversity and reasoning complexity: ChartQA~\cite{masry-etal-2022-chartqa} incorporated human-written questions involving visual and logical reasoning, CharXiv~\cite{charxiv_2024} extended evaluation to scientific charts, and ChartQAPro~\cite{masry-etal-2025-chartqapro} further expanded coverage to diverse visualizations, including infographics and dashboards. More recent benchmarks have targeted specific dimensions of chart understanding. ChartMuseum~\cite{tang-etal-2025-chartmuseum} distinguishes textual, visual, text-visual, and synthesis reasoning, while EncQA~\cite{mukherjee-etal-2026-encqa} systematically evaluates model capabilities across different visual encoding channels and analytical tasks. ChartR~\cite{Chen_2026_CVPR} further examines multi-step reasoning accuracy and robustness to visual perturbations, including annotation removal.

Chart data extraction aims to recover numerical values from visualizations and organize them into machine-readable representations. Learning-based methods such as DePlot~\cite{deplot_2023}, PP-Chart2Table~\cite{pp_chart2table_2025}, Granite Chart2CSV~\cite{granite_chart2csv_2026}, and OneChart~\cite{onechart_2024} generate structured outputs, including tables, CSV files, and dictionaries, while UniChart~\cite{unichart_2023} employs chart-specific pretraining to support visual-element extraction and chart reasoning. In contrast, Bar-JEPA~\cite{bar_jepa_2026} adopts an explicit geometric approach, estimating bar values from predicted bar and tick coordinates through axis calibration. These methods provide complementary routes to chart data recovery through structured extraction and geometric measurement. However, these methods are primarily evaluated in terms of extraction accuracy or structured-output quality, rather than under controlled conflicts between printed labels and graphical encodings.

While extraction methods focus on recovering data from a given chart, a complementary line of work directly examines chart correctness and visual reliability. ChartCheck~\cite{chartcheck_2024} evaluates whether charts support textual claims, while Misleading ChartQA~\cite{misleading_chartqa_2025} examines model reasoning over misleading visualizations. Related studies have also examined the ability of multimodal LLMs to detect misleading visualizations~\cite{lo_qu_2025}, while recent work has introduced a large-scale benchmark for automatically identifying misleading chart designs~\cite{tonglet_2026_misviz}. Related research also examines visual reasoning in egocentric settings, vision--language system security, and adversarial image captioning~\cite{li2026egocentric,duan2026embodied,li2025aicattack}. Beyond the verification of existing charts, recent work has also considered the quality of generated infographics. IGenBench~\cite{tang-etal-2026-igenbench} evaluates generated infographics through fine-grained quality checks, including whether graphical encodings faithfully represent the intended data.

Taken together, existing studies have advanced chart understanding, numerical extraction, and visual reliability assessment from different perspectives. However, existing evaluations do not explicitly distinguish VLMs' understanding of numerical information conveyed by printed labels from their understanding of the same information conveyed by graphical encodings, leaving open whether their chart-reading and verification performance reflects genuine graphical interpretation or reliance on textual cues.

\par\endgroup
\section{ETV-bench}
\label{sec:etv-benchmark}

Our benchmark design is guided by two principles: \textbf{Numerical Representation Decoupling} and \textbf{Controlled Numerical Verification}. The first distinguishes expected source values ($E$), printed numerical labels ($T$), and geometrically encoded values ($V$), enabling fine-grained assessment of labeling and encoding errors. The second systematically manipulates the consistency relationships among these three representations, allowing us to evaluate numerical reading and error verification under controlled evidence conditions. As illustrated in Fig.~2, our benchmark is constructed through a multi-stage pipeline encompassing controlled chart generation, evaluation task construction, and quality verification, ensuring both systematic coverage and reliable ground-truth annotations.

\subsection{E--T--V Representation and Controlled States}
\label{sec:etv-states}

\noindent\textbf{Numerical Representation.} A chart conveys numerical information through both printed labels and visual encodings. For each data item $i$, we distinguish three numerical representations: the expected value $E_i$, which specifies the value in the original source data; the textual value $T_i$, which denotes the numerical label printed in the chart; and the visual value $V_i$, which represents the quantity encoded by geometric properties such as length, position, or angle. Based on these definitions, we identify two types of numerical errors: a \textbf{Label Error} occurs when $T_i \neq E_i$, while an \textbf{Encoding Error} occurs when $V_i \neq E_i$. This formulation allows the correctness of textual labels and visual encodings to be evaluated independently against the same source data.

\noindent\textbf{Controlled Numerical States.} We construct four controlled states by systematically varying the relationships among $E$, $T$, and $V$. In \textbf{S0 (Faithful)}, $E=T=V$, indicating that both numerical representations are correct. In \textbf{S1 (Label Error)}, $E=V\neq T$, where the visual encoding is correct but the printed label is incorrect. In \textbf{S2 (Encoding Error)}, $E=T\neq V$, where the label matches the source data but the geometric encoding is incorrect. In \textbf{S3 (Joint Error)}, $T=V\neq E$, where the label and visual encoding agree with each other but both deviate from the source data. S2 is particularly important for evaluating visual encoding verification, as correctly reading the printed label alone is insufficient to identify the encoding error. Conversely, S3 requires models to recognize that agreement between the two representations does not necessarily imply numerical fidelity.

\begin{figure}[!t]
\centering
\includegraphics[width=\textwidth]{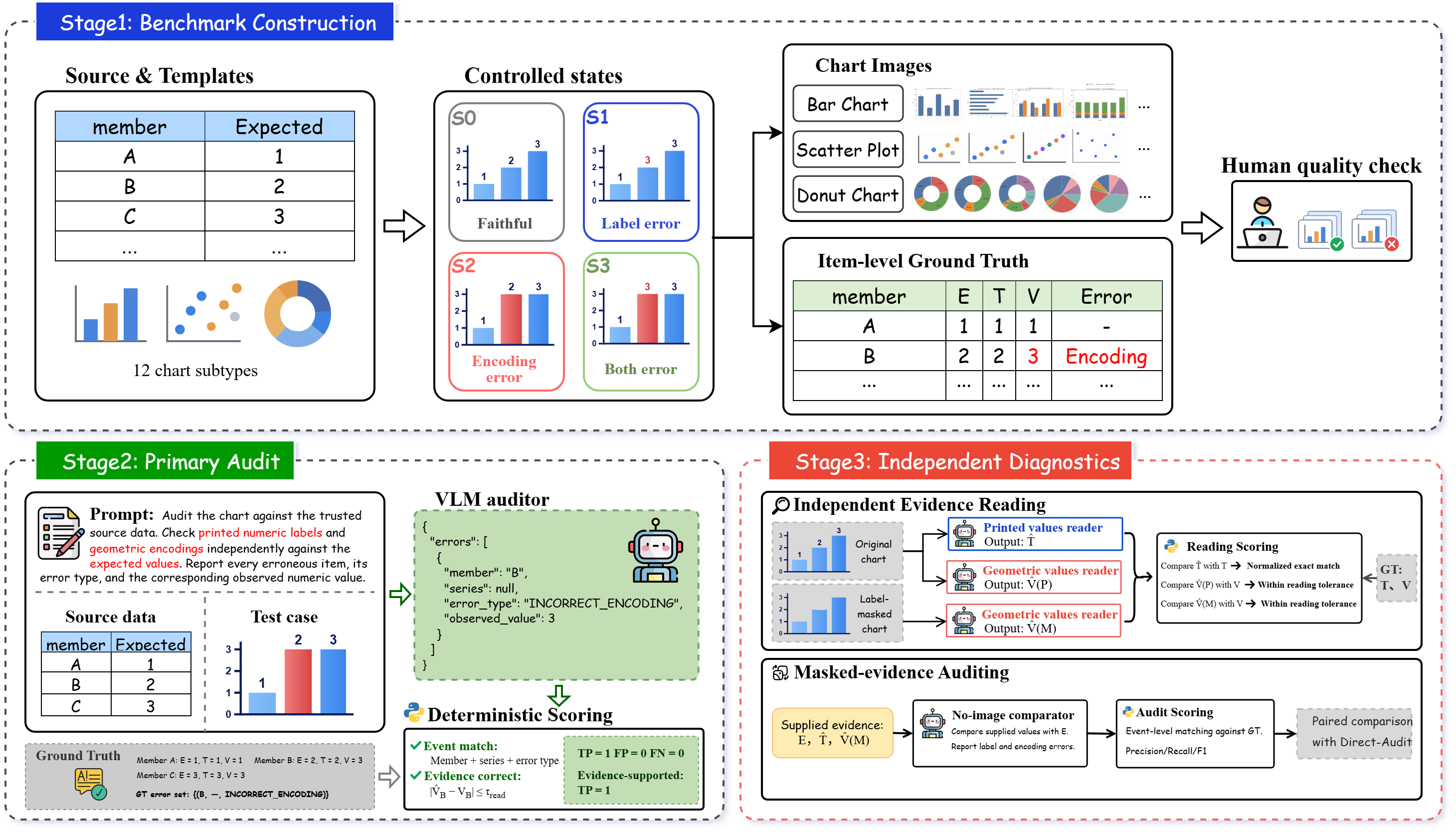}
\caption{ETV-bench Construction and Evaluation Framework.}
\label{fig:etv-framework}
\end{figure}

\noindent\textbf{Controlled Comparisons.} We further design three controlled comparisons to examine the influence of numerical labels on model behavior. First, the \textbf{S0--S1 pair} preserves the expected values and geometric encodings while changing the printed labels, allowing us to examine whether label errors induce false encoding-error reports. Second, the \textbf{S2--S3 pair} maintains identical expected values and geometric encodings while varying the printed labels, enabling comparison of encoding-error detection under different label conditions. Third, for \textbf{S2 charts}, we compare geometric value reading with numerical labels present and masked, keeping the visual encodings unchanged to assess the influence of label availability on numerical reading. Together, these comparisons support controlled evaluation of label sensitivity in both error verification and geometric value reading.

\subsection{Synthetic Controlled Chart Generation}
\label{sec:synthetic-controlled-chart-generation}

\noindent\textbf{Chart Template Design.} We designed structured templates for 12 chart subtypes across three visual encoding channels: length, position, and angle. Length-based charts (L1--L6) include vertical and horizontal bar charts in single-series, grouped, and stacked layouts. Position-based charts (P1--P4) comprise vertical and horizontal dot plots with single- and multi-series configurations, while angle-based charts (A1--A2) include pie and donut charts. These templates cover numerical representations through bar lengths, mark positions, and sector angles, respectively.

\noindent\textbf{Base-case Generation.} For each chart subtype, we generate source data and construct base cases by varying three factors: chart complexity (2 levels), perturbation magnitude (3 levels), and perturbation direction (increase or decrease). Chart complexity controls the structural and visual density of the charts, while magnitude and direction determine the discrepancy between expected and geometrically encoded values. We generate four independent base cases for each factor combination, yielding 48 base cases per subtype and 576 base cases across all 12 subtypes. Each base case is subsequently rendered into four E--T--V states, resulting in 2,304 chart images.

\noindent\textbf{Controlled State Generation.} Each base case is rendered into four variants following the E--T--V relationships defined in Section~\ref{sec:etv-states}. We introduce encoding errors by modifying the underlying geometric values rather than applying pixel-level distortions: adjusting bar or segment lengths for length encoding, shifting mark positions for position encoding, and modifying sector proportions under the total-angle constraint for angle encoding. Printed labels are then assigned according to the designated state, while remaining associated with their corresponding visual marks. All variants share the same source data and chart configuration, with identical geometric encodings maintained within the S0--S1 and S2--S3 pairs. Each variant is accompanied by item-level E--T--V ground truth.

\subsection{Evaluation Task Design}
\label{sec:evaluation-task-design}

We define two primary tasks and an auxiliary evidence-based auditing diagnostic to evaluate numerical reading and verification in charts. The first, Numerical Fidelity Auditing, requires models to identify discrepancies between chart representations and their expected values. The second, Independent Numerical Reading, assesses the ability to extract numerical information from printed labels and geometric encodings. Both tasks are constructed from the controlled chart images and their item-level E--T--V annotations.

\noindent\textbf{Numerical Fidelity Auditing.} For each chart, we construct an auditing task consisting of the chart image, its expected source data, and a standardized auditing prompt. Models are required to identify numerical discrepancies without being informed of their locations or types. Each reported error specifies the affected data item and series, the error type (Label Error or Encoding Error), and the observed numerical value. Charts without numerical discrepancies require an explicit no-error response. We apply the same prompt across all four E--T--V states and automatically derive the ground-truth error annotations by comparing $T_i$ and $V_i$ against $E_i$ for each data item.

For each data item $i$, we represent its numerical ground truth as
\begin{equation}
\begin{aligned}
g_i &= (E_i,T_i,V_i,y_i^{L},y_i^{V}),\\
y_i^{L} &= \mathbf{1}[T_i\neq E_i],\\
y_i^{V} &= \mathbf{1}[V_i\neq E_i].
\end{aligned}
\label{eq:etv-ground-truth}
\end{equation}
Here, $\mathbf{1}[\cdot]$ denotes the indicator function, which equals 1 when the condition holds and 0 otherwise.

\noindent\textbf{Independent Numerical Reading.} For each target data item, we construct reading questions under three conditions without providing the expected source data. \emph{Textual Value Reading} asks models to extract the printed numerical value $T_i$. \emph{Visual Value Reading (Label-present)} requires models to estimate the geometrically encoded value $V_i$ while retaining the printed labels. \emph{Visual Value Reading (Label-masked)} removes numerical data labels while preserving visual marks, scales, and other information necessary for geometric interpretation. The latter two conditions are paired on S2 charts, with identical geometric encodings, to examine how label availability affects visual value reading. Each condition is evaluated in a separate query, using the corresponding $T_i$ or $V_i$ as the reference answer.

\noindent\textbf{Evidence-based Auditing.} In a separate diagnostic task, we supply models with source-expected values $E$, independently extracted printed values $\hat{T}$, and geometric estimates $\hat{V}^{(M)}$ obtained from label-masked charts. The model receives no chart image and reports item-level label and encoding errors based on the supplied numerical evidence. The resulting error reports are evaluated against the same item-level ground truth used for direct chart auditing.

\noindent\textbf{Specialized Chart Extraction and Geometric Measurement.} We further extend numerical-reading evaluation to five Chart-to-Table models and Bar-JEPA, an explicit geometry-based value-reading method for bar charts. The Chart-to-Table models extract numerical information through their native interfaces, producing textual or structured representations, whereas Bar-JEPA estimates values through bar-geometry measurement and axis calibration. We align their outputs with member-level annotations and evaluate numerical extraction accuracy, coverage, and sensitivity to conflicts between printed labels ($T$) and geometric values ($V$). We additionally evaluate five Chart-to-Table models under label-masked conditions.

\subsection{Real-world Chart Dataset Construction}

We collected 90 real-world chart cases from Pew Research Center publications. The dataset consists of three visual-encoding families: Length (L, 39 cases), Angle (A, 18 cases), and Position (P, 33 cases), covering bar charts, stacked bar charts, dot plots, and pie charts. Fig.~3 presents representative real-world chart examples from the three visual-encoding families.

For each target chart member, the expected value ($E$) was obtained from independent source-data records, the printed label ($T$) was extracted from the original chart, and the visual-encoding value ($V$) was manually measured from the geometric properties of the corresponding graphical mark, such as bar length, point position, or sector angle. The measured visual values were cross-checked against the corresponding source data to establish member-level E--T--V ground truth. Each original chart was retained as the S0 instance, satisfying $E=T=V$. Starting from S0, we constructed S1 by modifying only the printed label, S2 by modifying only the visual encoding, and S3 by modifying both to satisfy $T=V\neq E$, while keeping the expected value fixed. Throughout this process, the original chart style, layout, and surrounding visual context were preserved as much as possible. The resulting dataset comprises 360 chart images across 90 cases and four controlled states. 

\begin{figure}[H]
\centering
\includegraphics[width=\textwidth]{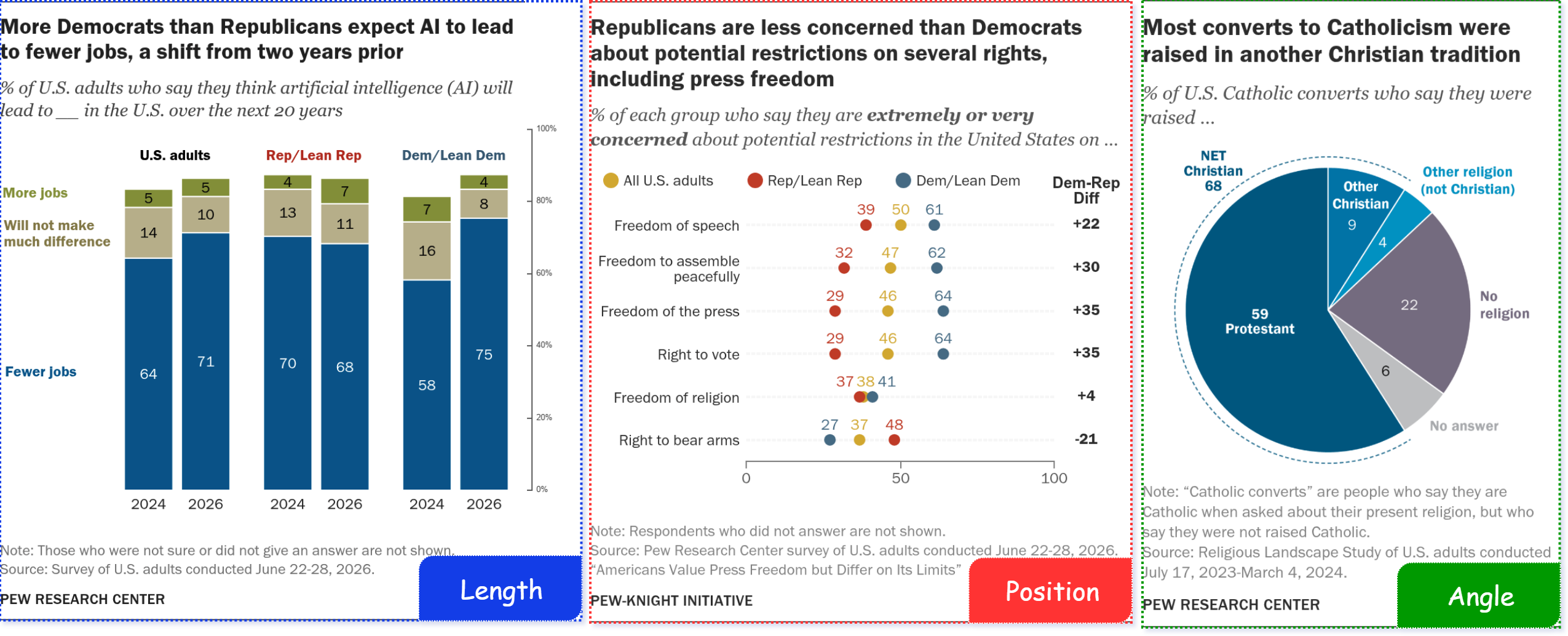}
\caption{Real-world Chart Examples}
\label{fig:real_world_examples}
\end{figure}

\subsection{Quality Control and Dataset Statistics}

For the synthetic benchmark, quality control focused on visual readability and numerical consistency. Chart configurations and data splits were validated, and all 2,304 generated chart images underwent geometric-constraint checks, rendering checks, and regression tests to verify the validity of chart configurations and the correctness of the generated numerical states.

For the real-world dataset, candidate charts were collected
from Pew Research Center publications and screened based
on four criteria: visual readability, clear correspondence
between target graphical marks and printed labels,
availability of independent source data, and feasibility
of constructing controlled variants while preserving the
original chart style. All selected charts underwent careful
manual inspection. Following four-state construction, the
resulting chart sets were further reviewed to verify the
intended E--T--V relationships, target-mark and label
correspondence, and preservation of non-target visual
elements. All 90 cases passed the four-state consistency
and numerical-tolerance checks.

\section{Evaluation Strategy}
\label{sec:evaluation-strategy}

We evaluate two primary capabilities, numerical fidelity auditing and numerical reading, together with two complementary diagnostics for label-conditioned sensitivity and evidence-based auditing.

\subsection{Numerical Fidelity Auditing}
\label{sec:numerical-fidelity-auditing}

\noindent\textbf{Error Event Matching.} We represent each error event as $e=(i,s,c)$, where $i$ identifies a data item, $s$ its series, and $c\in\{L,V\}$ the error type (Label or Encoding). A predicted event is correct only if its item, series, and error type match the ground truth. Label Errors and Encoding Errors are evaluated independently.

\noindent\textbf{Detection Metrics.} For each error type $c$, we compute Precision (P), Recall (R), and F1-score from matched events:
\begin{equation}
\begin{aligned}
P_c &= \frac{TP_c}{TP_c+FP_c},\\
R_c &= \frac{TP_c}{TP_c+FN_c},\\
F1_c &= \frac{2P_cR_c}{P_c+R_c}.
\end{aligned}
\label{eq:detection-metrics}
\end{equation}
Here $TP_c$, $FP_c$, and $FN_c$ are the correctly detected, falsely reported, and missed events. Overall Precision, Recall, and F1 are computed separately by equally averaging the corresponding subtype scores; for example,
\begin{equation}
F1_c^{\mathrm{Overall}}=\frac{1}{12}\sum_{k=1}^{12}F1_{c,k}.
\label{eq:macro12-f1}
\end{equation}

\noindent\textbf{State-wise Accuracy and False-positive Rate.} State-wise accuracy is an image-level binary measure for each error type. A clean-valid image is predicted positive if at least one event of that type is reported; the prediction is correct when this image-level decision matches the state's ground-truth error presence. Thus,
\begin{equation}
\mathrm{Acc}_{c}(S_j)=100\,\frac{N^{\mathrm{correct}}_{c,j}}{N^{\mathrm{valid}}_j}\,\%.
\end{equation}
Invalid, unparseable, and missing responses are excluded. Label Error is positive in S1 and S3, and Encoding Error is positive in S2 and S3. This image-level measure does not require the reported event to identify the correct member. The false-positive rate is
\begin{equation}
\mathrm{FPR}_c=\frac{FP_c}{FP_c+TN_c}.
\end{equation}
Throughout the paper, we denote member-level false-positive rate (computed over negative chart elements) as $\mathrm{mFPR}$ and chart-level false-positive rate (the fraction of clean-valid charts with at least one false positive) as $\mathrm{cFPR}$. For the encoding-error state contrast below, the evaluation units are matched members with no ground-truth Encoding Error; $FP_c$ and $TN_c$ count those respectively reported and not reported as errors of type $c$.

\subsection{Numerical Reading and Label Bias}
\label{sec:numerical-reading-fidelity}

\noindent\textbf{Relative Numerical Reading Error.} For item $i$, let $E_i$, $T_i$, and $V_i$ denote the expected value, printed label, and ground-truth visual encoding. The model's printed-label prediction is $\hat{T}_i$; its visual-encoding estimates with printed labels and with labels masked are $\hat{V}_i^{(P)}$ and $\hat{V}_i^{(M)}$, respectively. Relative absolute errors (RAEs) are
\begin{equation}
\begin{aligned}
\mathrm{RAE}_i^T &= \frac{|\hat{T}_i-T_i|}{|T_i|},\\
\mathrm{RAE}_i^P &= \frac{|\hat{V}_i^{(P)}-V_i|}{|V_i|},\\
\mathrm{RAE}_i^M &= \frac{|\hat{V}_i^{(M)}-V_i|}{|V_i|}.
\end{aligned}
\label{eq:relative-reading-errors}
\end{equation}
For each condition, Overall mean RAE (MRAE) averages valid item errors within each subtype and then weights the 12 subtypes equally:
\begin{equation}
\begin{aligned}
\mathrm{MRAE}_X &= \frac{1}{12}\sum_{k=1}^{12}\mathrm{RAE}_{X,k},\\
\mathrm{RAE}_{X,k} &= \frac{1}{|\mathcal{I}_{X,k}|}\sum_{i\in\mathcal{I}_{X,k}}\mathrm{RAE}_i^X,\quad X\in\{T,P,M\},
\end{aligned}
\label{eq:mrae-aggregation}
\end{equation}
where $\mathcal{I}_{X,k}$ contains valid, scorable item readings in subtype $k$ and condition $X$; zero reference values are excluded where RAE is undefined. 
We additionally compute subtype-level visual-encoding reading accuracy for each reading condition $X \in \{P,M\}$, defined as the percentage of valid readings with a relative absolute error no greater than 0.1:
\begin{equation}
\mathrm{Acc}_{X,k}=\frac{100}{|\mathcal{I}_{X,k}|}\sum_{i\in\mathcal{I}_{X,k}}\mathbf{1}(\mathrm{RAE}_i^X\leq 0.1)\,\%,\quad X\in\{P,M\}.
\end{equation}

\noindent\textbf{Normalized Label Shift.} For valid S2 items with $T_i\ne V_i$, we define
\begin{equation}
\operatorname{NLS}_i=\frac{\hat{V}_i^{(P)}-V_i}{T_i-V_i}.
\label{eq:normalized-label-shift}
\end{equation}
NLS is zero at the visual encoding and one at the printed label. Intermediate values lie between these references; values outside $[0,1]$ lie beyond them and are not truncated.

\noindent\textbf{Label Bias and Error Detection.} We match each valid S2 item's NLS to its Direct Audit outcome. For each model, $\Delta\mathrm{NLS}$ is the pooled mean NLS of missed events minus that of detected events. The Overall row instead averages the within-subtype group medians across subtypes represented in both groups, then subtracts the detected value from the missed value.

\noindent\textbf{Specialized Chart Extraction Metrics.} Member-mapping coverage is the number of uniquely mapped target members divided by the eligible target-member count; unmapped or ambiguous members remain in the denominator. MRAE-to-V uses valid visual-encoding estimates from successfully mapped members. Under S2 conflicts, an extracted value is T-like or V-like when it is strictly closer to $T_i$ or $V_i$, respectively; equal distances are ties. The preference gap is $\Delta\mathrm{Pref}=P(\mathrm{T\text{-}like})-P(\mathrm{V\text{-}like})$, in points.

\subsection{Label-conditioned Sensitivity}
\label{sec:label-conditioned-sensitivity}

\noindent\textbf{Auditing Sensitivity.} For matched S0--S1 base charts and members, expected values and visual encodings remain unchanged; the change in encoding-error false-positive rate is
\begin{equation}
\Delta_{\mathrm{FP}}=\mathrm{FPR}_{\mathrm{Enc}}(S1)-\mathrm{FPR}_{\mathrm{Enc}}(S0).
\label{eq:delta-fp}
\end{equation}
For strictly matched S2--S3 base charts and affected members, the Encoding Error is preserved while the printed label changes. The corresponding recall difference is
\begin{equation}
\Delta_{\mathrm{Det}}=R_{\mathrm{Enc}}(S3)-R_{\mathrm{Enc}}(S2).
\label{eq:delta-detection}
\end{equation}
Both comparisons require valid responses in both states and preserve member and series identity.

\noindent\textbf{Reading Sensitivity.} On the same valid paired S2 items, we compare visual-encoding reading with printed labels and with labels masked:
\begin{equation}
\Delta_{\mathrm{Read}}=\mathrm{MRAE}_{P}-\mathrm{MRAE}_{M}.
\label{eq:delta-reading}
\end{equation}
A positive value indicates lower visual-encoding reading error after masking; a negative value indicates higher error.

\subsection{Evidence-based Auditing Diagnostic}
\label{sec:evidence-based-auditing-diagnostic}

Direct Audit identifies errors from the original chart and expected values. In Evidence-based Auditing, the model receives expected values, independently extracted printed values, and model-produced visual-encoding estimates $\hat{V}_i^{(M)}$ from label-masked charts, without access to the original image. 
These estimates are model outputs, not ground-truth $V_i$ or externally supplied correct values. 
We evaluate event-level Precision, Recall, and F1 on the same matched S2 evaluation items. The paired Recall comparison assesses whether supplying the model's own label-masked visual-encoding estimates improves verification, without attributing the change to a specific internal mechanism.

\section{Experimental Results}
\label{sec:experimental-results}

\subsection{Experimental Setup}
\label{sec:experimental-setup}

We evaluate a comprehensive set of eight general-purpose VLMs (GLM-5.3-Flash, GLM-4.6V, Qwen3.7-Plus, Qwen3.8-Flash, Kimi-K3.1-Pro, MiMo-V2.6-Flash, MiniMax-M3.1-Flash, and DeepSeek-V4.1-Flash), five specialized Chart-to-Table models (DePlot, PP-Chart2Table, OneChart, UniChart, and Granite Chart2CSV), and Bar-JEPA, an explicit geometry-based value-reading method. For all models, we follow their respective original implementations or official inference APIs with default configurations where applicable, and evaluate each model independently to avoid interference between different methods. For the synthetic benchmark, the 576 base cases (48 per subtype) are split 1:3 into a 144-case development set (576 images) and a 432-case held-out test set (1,728 images), on which all synthetic results are reported. Additionally, five general-purpose VLMs (GLM-5.3-Flash, Qwen3.8-Flash, MiMo-V2.6-Flash, MiniMax-M3.1-Flash, and DeepSeek-V4.1-Flash) are further evaluated on 90 real-world chart cases, comprising 360 instances across four states (S0--S3), using the same evaluation protocol.

\begin{figure}[!t]
\centering
{\captionof{table}{Model performance across four controlled states. For reference, \textit{Label-Only Heuristic} is a deterministic text-only baseline that flags both error types whenever $|T_i - E_i| > 10^{-9}$ (achieving 100.0\% across all Label Error metrics).}
\label{tab:model-performance}}
\small
\setlength{\tabcolsep}{2.5pt}
\setlength{\aboverulesep}{1pt}
\setlength{\belowrulesep}{1pt}
\renewcommand{\arraystretch}{1.0}
\resizebox{\textwidth}{!}{%
\begin{tabular}{l*{16}{w{c}{29pt}}}
\toprule
& \multicolumn{4}{c}{State-wise Accuracy} & \multicolumn{4}{c}{Precision} & \multicolumn{4}{c}{Recall} & \multicolumn{4}{c}{F1-score} \\
\cmidrule(lr){2-5}\cmidrule(lr){6-9}\cmidrule(lr){10-13}\cmidrule(lr){14-17}
Model & S0 & S1 & S2 & S3 & L & P & A & Overall & L & P & A & Overall & L & P & A & Overall \\
\midrule
\multicolumn{17}{l}{\textbf{\textit{Label Error}}} \\
\midrule
GLM-5.3-Flash~\cite{glm5_2026} & 100.0 & 99.8 & 99.7 & 99.3 & 99.8 & 100.0 & 100.0 & 99.9 & 100.0 & 99.0 & 99.2 & 99.5 & 99.9 & 99.5 & 99.6 & 99.7 \\
GLM-4.6V~\cite{glm46v_2025} & 99.8 & 96.8 & 99.3 & 98.8 & 99.5 & 98.0 & 98.3 & 98.8 & 98.8 & 94.8 & 100.0 & 97.7 & 99.2 & 96.3 & 99.1 & 98.2 \\
Qwen3.7-Plus~\cite{qwen37plus_2026} & 99.8 & 99.5 & 98.8 & 100.0 & 99.3 & 97.4 & 97.3 & 98.4 & 99.5 & 99.3 & 100.0 & 99.5 & 99.4 & 98.3 & 98.6 & 98.9 \\
Qwen3.8-Flash~\cite{qwen38omni_2026} & 99.5 & 99.8 & 99.5 & 99.5 & 97.1 & 99.0 & 100.0 & 98.2 & 99.8 & 99.3 & 99.3 & 99.5 & 98.3 & 99.1 & 99.6 & 98.8 \\
Kimi-K3.1-Pro~\cite{kimi_k31pro_2026} & 100.0 & 99.8 & 99.8 & 100.0 & 99.7 & 99.3 & 100.0 & 99.6 & 100.0 & 99.7 & 100.0 & 99.9 & 99.9 & 99.5 & 100.0 & 99.8 \\
MiMo-V2.6-Flash~\cite{mimo_v26_2026} & 96.7 & 99.7 & 96.5 & 99.5 & 94.1 & 94.2 & 97.6 & 94.7 & 99.5 & 99.2 & 97.6 & 99.1 & 96.6 & 96.5 & 97.6 & 96.7 \\
MiniMax-M3.1-Flash~\cite{minimax_m31flash_2026} & 99.1 & 98.4 & 97.7 & 99.1 & 97.9 & 87.4 & 90.9 & 93.3 & 98.4 & 96.9 & 97.2 & 97.7 & 98.2 & 91.0 & 94.0 & 95.1 \\
DeepSeek-V4.1-Flash~\cite{deepseek_v41flash_2026} & 100.0 & 99.3 & 99.2 & 99.1 & 97.7 & 99.6 & 98.9 & 98.5 & 98.8 & 98.1 & 100.0 & 98.8 & 98.3 & 98.8 & 99.5 & 98.6 \\
\midrule
\multicolumn{17}{l}{\textbf{\textit{Encoding Error}}} \\
\midrule
GLM-5.3-Flash & 97.1 & 96.9 & 89.4 & 97.6 & 87.9 & 99.6 & 95.9 & 93.1 & 96.1 & 98.9 & 68.3 & 92.4 & 91.1 & 99.3 & 79.8 & 91.9 \\
GLM-4.6V & 100.0 & 27.8 & 2.3 & 75.9 & 52.4 & 52.8 & 49.4 & 52.0 & 38.7 & 39.6 & 39.1 & 39.0 & 44.0 & 44.8 & 43.7 & 44.2 \\
Qwen3.7-Plus & 100.0 & 70.1 & 47.9 & 99.8 & 80.3 & 86.7 & 58.5 & 78.8 & 73.1 & 84.7 & 54.2 & 73.8 & 76.0 & 85.6 & 56.3 & 75.9 \\
Qwen3.8-Flash & 99.3 & 90.4 & 66.2 & 98.8 & 98.1 & 95.4 & 66.8 & 92.0 & 83.9 & 92.1 & 56.7 & 82.1 & 90.3 & 93.7 & 61.3 & 86.6 \\
Kimi-K3.1-Pro & 92.3 & 90.4 & 92.5 & 99.5 & 79.6 & 91.9 & 91.5 & 85.7 & 98.8 & 98.2 & 82.6 & 95.9 & 86.7 & 94.7 & 86.8 & 89.4 \\
MiMo-V2.6-Flash & 94.1 & 66.7 & 47.5 & 95.4 & 67.9 & 67.8 & 58.4 & 66.3 & 68.9 & 82.6 & 48.3 & 70.0 & 68.1 & 73.8 & 52.8 & 67.5 \\
MiniMax-M3.1-Flash & 99.5 & 90.7 & 58.1 & 90.3 & 93.7 & 93.4 & 86.9 & 92.5 & 79.2 & 83.0 & 39.6 & 73.8 & 85.7 & 87.8 & 54.2 & 81.2 \\
DeepSeek-V4.1-Flash & 99.8 & 71.2 & 36.8 & 98.1 & 81.3 & 93.8 & 61.3 & 82.2 & 63.9 & 79.1 & 60.9 & 68.4 & 71.4 & 85.8 & 61.1 & 74.5 \\
\midrule
\textit{Label-Only Heuristic} (ref.) & 100.0 & 0.0 & 0.0 & 100.0 & 50.0 & 50.0 & 50.0 & 50.0 & 50.0 & 50.0 & 50.0 & 50.0 & 50.0 & 50.0 & 50.0 & 50.0 \\
\bottomrule
\end{tabular}}
\par\vspace{6pt}
\includegraphics[width=\textwidth]{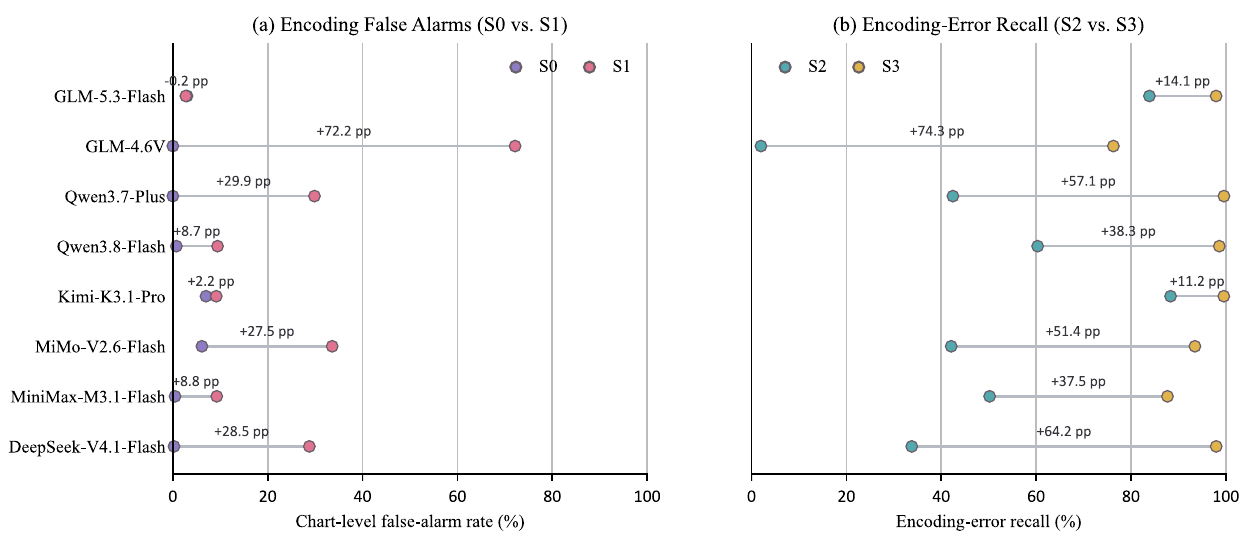}
\caption{Effects of Printed Labels on Encoding-Error Detection: (a) chart-level encoding-error false-positive rate ($\mathrm{cFPR}$, $S_0 \to S_1$) and (b) strictly paired member-level encoding-error recall ($S_2 \to S_3$).}
\label{fig:printed_label_effects}
\end{figure}

\subsection{Error Detection Performance}
\label{sec:error-detection-performance}

Table~\ref{tab:model-performance} summarizes the performance of eight VLMs on label error detection and encoding error detection. For each task, it reports state-wise accuracy across the four benchmark states (S0--S3), together with precision, recall, and F1-score across the three visual encoding types (Length, Position, and Angle) and overall. Fig. 4 and Fig. 5 further examine how error detection performance varies under different printed-label conditions, chart subtypes, perturbation magnitudes, and series complexity levels. Several important findings emerge from these results.

\noindent\textbf{(1) Label--Encoding Detection Gap.} As shown in Table 1, all eight VLMs achieve consistently higher F1-scores on label error detection than on encoding error detection. The Label F1-scores range from 95.1\% to 99.8\%, whereas the Encoding F1-scores vary considerably from 44.2\% to 91.9\%. For example, Qwen3.7-Plus achieves F1-scores of 98.9\% and 75.9\% on label and encoding error detection, respectively, while DeepSeek-V4.1-Flash obtains 98.6\% and 74.5\%. The state-wise results further highlight this asymmetry under isolated single-error conditions: in S2 ($E=T\neq V$), the image-level encoding-error detection accuracies of the two models drop to 47.9\% and 36.8\%, respectively, whereas in S1 ($E=V\neq T$), their label-error detection accuracies reach 99.5\% and 99.3\%. These results indicate that strong performance in identifying label errors does not necessarily translate into reliable verification of visual encodings.

\noindent\textbf{(2) Sensitivity to Printed Labels.} Fig.~4 presents two controlled comparisons in which the expected values and graphical encodings remain unchanged while only the printed numerical labels are modified. In the S0--S1 comparison ($E=T=V \rightarrow E=V\neq T$), the chart-level encoding-error false-positive rate ($\mathrm{cFPR}$) of Qwen3.8-Flash rises from 0.7\% to 9.4\%, an increase of 8.7 percentage points (corresponding to $+1.83$~pp in member-level $\mathrm{mFPR}_{\mathrm{Enc}}$; Table~\ref{tab:app_member_fpr}). In the strictly paired S2--S3 comparison ($E=T\neq V \rightarrow T=V\neq E$), encoding-error recall increases from 42.1\% to 93.5\% for MiMo-V2.6-Flash and from 50.2\% to 87.7\% for MiniMax-M3.1-Flash, corresponding to gains of 51.4 and 37.5 points, respectively. Compared with the text-only \textit{Label-Only Heuristic} in Table~\ref{tab:model-performance}---which achieves 100.0\% $S_3$ recall solely by flagging every label mismatch, at the cost of 100.0\% $S_1$ $\mathrm{cFPR}$ and 0.0\% $S_2$ recall (50.0\% Encoding F1)---seven of the eight VLMs achieve substantially higher Encoding F1 (67.5\%--91.9\%), whereas GLM-4.6V (44.2\%) falls below it. Together, these results show that while most VLMs perform genuine geometric verification, printed numerical labels still strongly sway their encoding-error judgments.

\noindent\textbf{(3) Performance across Chart Conditions.} Table~1 summarizes encoding-error detection performance
across the three visual encoding families. Position-based
charts generally achieve higher F1-scores, whereas
angle-based charts present greater challenges for most
models. Fig.~5(a) further reveals considerable variation
across the 12 chart subtypes. For example, Qwen3.8-Flash
achieves an F1-score of 97\% on P3 but only 57\% on A2,
while DeepSeek-V4.1-Flash obtains 88\% on P2 and 53\%
on A2. However, the difficulty of individual subtypes varies
across models. Kimi-K3.1-Pro, for instance, achieves
F1-scores of 81\% and 92\% on A1 and A2, respectively.

Fig.~5(b) further examines the effect of perturbation
magnitude on encoding-error detection. All eight models
exhibit a consistent increase in S2 Recall as the perturbation
magnitude increases from Small to Medium and Large.
This improvement is particularly pronounced for
MiMo-V2.6-Flash, whose recall increases from 25.4\%
to 61.7\%, and Qwen3.8-Flash, which improves from
49.7\% to 72.7\%. In contrast, GLM-4.6V maintains very
low recall across all three levels, increasing only from
0.6\% to 3.6\%, whereas Kimi-K3.1-Pro achieves
consistently high recall, rising from 80.5\% to 95.6\%.
As shown in Fig.~5(c), increasing the number of
series further widens the S2--S3 detection gap for six
models, with the largest changes observed in
Qwen3.8-Flash (19.2 points), DeepSeek-V4.1-Flash
(17.6 points), and Qwen3.7-Plus (15.7 points).
This pattern suggests that the influence of printed
labels on encoding-error detection becomes more
pronounced as series complexity increases, with
models showing a greater tendency to detect encoding
errors when printed labels are consistent with visual
encodings (S3) than when they are consistent with
the expected values (S2).

\begin{figure}[!t]
\centering
\includegraphics[width=\textwidth]{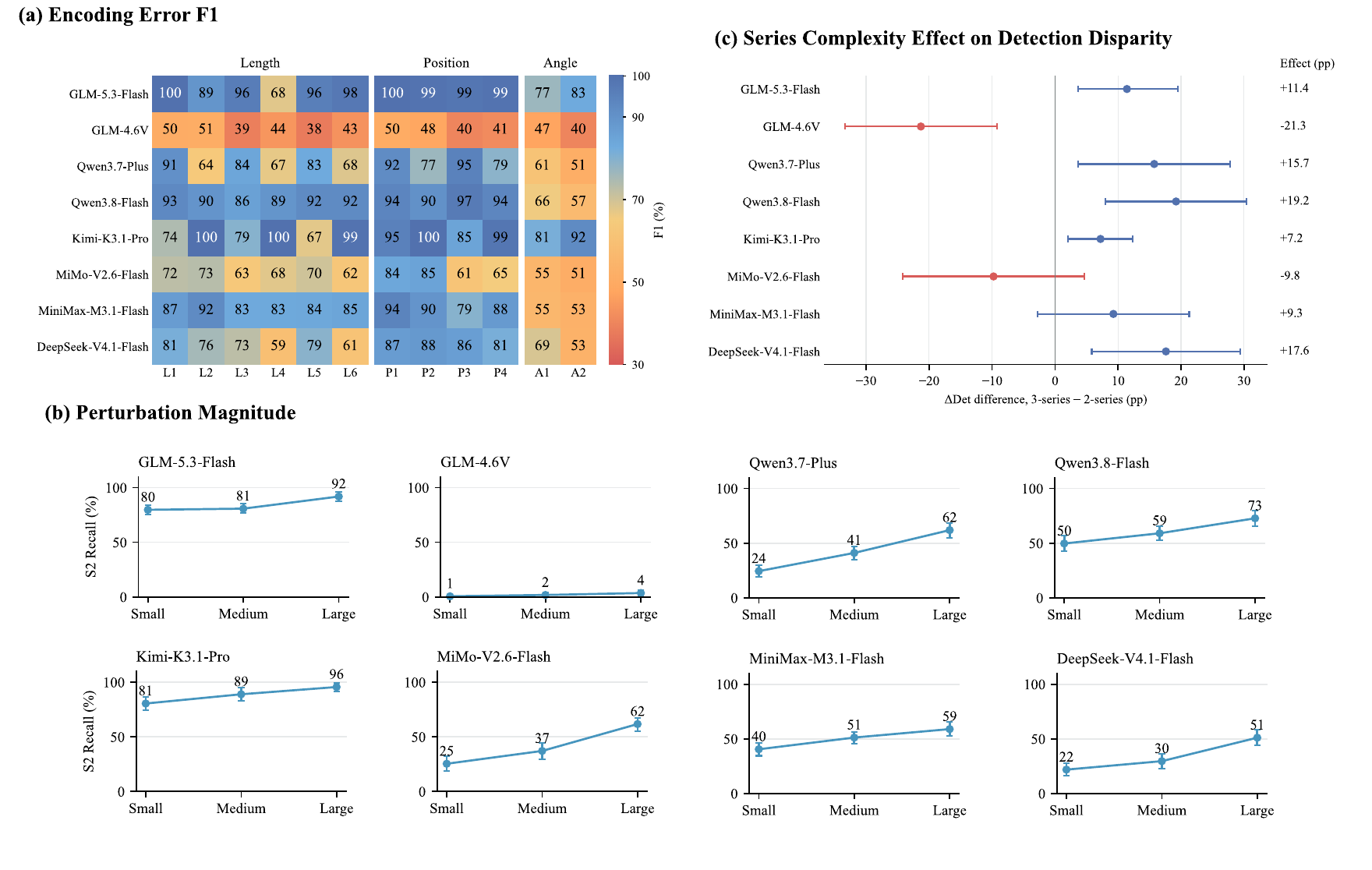}
\caption{Encoding-Error Detection across Chart Subtypes and Conditions}
\label{fig:subtype_conditions}
\end{figure}

\subsection{Numerical Reading under Label Conflict}
\label{sec:numerical-reading-under-label-conflict}

Table~\ref{tab:numerical-reading} summarizes the numerical reading performance of eight general-purpose VLMs and six chart-specialized systems, including printed-label reading, visual-encoding reading, the effect of label masking, and reading preferences across visual encoding types. Several findings emerge from these results.

\noindent\textbf{(1) Predominant Reliance on Printed Labels.} All eight general-purpose VLMs achieve low errors in
printed-label reading (MRAE-T: 0.3\%--3.1\%),
whereas their visual-encoding reading errors vary
considerably (MRAE-V(P): 1.7\%--130.0\%).
GLM-4.6V and DeepSeek-V4.1-Flash exhibit
particularly large discrepancies, with MRAE-V(P)
reaching 130.0\% and 79.4\%, respectively.
Masking printed labels reduces MRAE-V for all
eight models (1.0\%--7.9\%). Chart-specialized
systems show more varied responses: PP-Chart2Table
reduces its visual-encoding reading error from
96.8\% to 27.1\%, whereas DePlot shows an increase
from 16.2\% to 21.9\% after masking. Overall, label
masking consistently improves visual-encoding
reading in general-purpose VLMs, while its
effects on chart-specialized systems are mixed.

\begin{table}[t]
\centering
\caption{Numerical reading performance of general-purpose VLMs and specialized chart models.}
\label{tab:numerical-reading}
\fontsize{6}{7}\selectfont
\setlength{\tabcolsep}{0.7pt}
\setlength{\aboverulesep}{1pt}
\setlength{\belowrulesep}{1pt}
\renewcommand{\arraystretch}{1.0}
\begin{minipage}{\textwidth}
\begin{tabular*}{\linewidth}{@{\extracolsep{\fill}}l*{10}{c}@{}}
\toprule
\multicolumn{11}{l}{\textbf{\textit{General-purpose VLMs}}} \\
\midrule
& \multicolumn{3}{c}{MRAE (\%)} & \multicolumn{4}{c}{NLS} & \multicolumn{3}{c}{Detection Outcome NLS} \\
\cmidrule(lr){2-4}\cmidrule(lr){5-8}\cmidrule(lr){9-11}
Model & $T$ & $V(P)$ & $V(M)$ & L & A & P & Overall & Detected ($n$) & Missed ($n$) &  $\Delta$ \\
\midrule
GLM-5.3-Flash & 0.40 & 19.63 & 4.86 {\color{green!50!black}(-14.77)} & 0.312 & 0.931 & 0.053 & 0.329 & 0.192 (324) & 0.984 (66) & +0.792 \\
\addlinespace[1.2pt]
GLM-4.6V & 1.06 & 130.02 & 7.93 {\color{green!50!black}(-122.09)} & 0.956 & 0.976 & 0.971 & 0.964 & 0.671 (9) & 0.971 (471) & +0.299 \\
\addlinespace[1.2pt]
Qwen3.7-Plus & 1.41 & 14.10 & 5.29 {\color{green!50!black}(-8.81)} & 0.207 & 0.826 & 0.088 & 0.270 & 0.063 (199) & 0.581 (273) & +0.518 \\
\addlinespace[1.2pt]
Qwen3.8-Flash & 0.63 & 24.45 & 5.28 {\color{green!50!black}(-19.17)} & 0.387 & 0.730 & 0.350 & 0.432 & 0.291 (200) & 0.767 (141) & +0.476 \\
\addlinespace[1.2pt]
Kimi-K3.1-Pro & 0.33 & 1.68 & 1.01 {\color{green!50!black}(-0.67)} & 0.000 & 0.127 & 0.002 & 0.022 & 0.020 (355) & 0.056 (35) & +0.037 \\
\addlinespace[1.2pt]
MiMo-V2.6-Flash & 0.97 & 59.57 & 5.99 {\color{green!50!black}(-53.58)} & 0.807 & 0.982 & 0.552 & 0.751 & 0.500 (94) & 0.904 (177) & +0.404 \\
\addlinespace[1.2pt]
MiniMax-M3.1-Flash & 3.14 & 18.65 & 4.00 {\color{green!50!black}(-14.65)} & 0.322 & 0.907 & 0.098 & 0.345 & 0.212 (253) & 0.643 (250) & +0.431 \\
\addlinespace[1.2pt]
DeepSeek-V4.1-Flash & 0.46 & 79.44 & 4.53 {\color{green!50!black}(-74.91)} & 0.785 & 0.964 & 0.587 & 0.749 & 0.450 (98) & 0.895 (231) & +0.445 \\
\addlinespace[1.2pt]
\midrule
\end{tabular*}
\par\nointerlineskip
\begin{tabular*}{\linewidth}{@{\extracolsep{\fill}}l*{7}{c}@{}}
\multicolumn{8}{l}{\textbf{\textit{Specialized Chart Models}}} \\
\midrule
& \multicolumn{3}{c}{MRAE (\%)} & \multicolumn{4}{c}{NLS} \\
\cmidrule(lr){2-4}\cmidrule(lr){5-8}
Model & Coverage (\%) & $V(P)$ & $V(M)$ & L & A & P & Overall \\
\midrule
DePlot~\cite{deplot_2023} & 81.4 & 16.16 & 21.90 {\color{red}(+5.74)} & 0.918 & -- & 1.049 & 0.970 \\
\addlinespace[1.2pt]
PP-Chart2Table~\cite{pp_chart2table_2025} & 70.4 & 96.84 & 27.14 {\color{green!50!black}(-69.70)} & 1.025 & 0.804 & 0.684 & 0.875 \\
\addlinespace[1.2pt]
OneChart~\cite{onechart_2024} & 76.7 & 29.61 & 46.36 {\color{red}(+16.75)} & 0.950 & 1.250 & 0.764 & 0.973 \\
\addlinespace[1.2pt]
UniChart~\cite{unichart_2023} & 72.1 & 27.88 & 22.15 {\color{green!50!black}(-5.73)} & 1.102 & 1.203 & 1.060 & 1.114 \\
\addlinespace[1.2pt]
Granite Chart2CSV~\cite{granite_chart2csv_2026} & 99.4 & 17.69 & 7.11 {\color{green!50!black}(-10.58)} & 0.958 & 0.918 & 0.794 & 0.897 \\
\addlinespace[1.2pt]
Bar-JEPA~\cite{bar_jepa_2026} & 33.9 & -- & -- & 0.009 & -- & -- & 0.009 \\
\addlinespace[1.2pt]
\bottomrule
\end{tabular*}
\par\smallskip
{\fontsize{6}{7}\selectfont\raggedright\textit{Note:} Specialized-model Overall NLS is the equal-weight mean over available subtypes. DePlot: 10/12 (A1 and A2 unavailable); OneChart and UniChart: 10/12 (P2 and P4 unavailable); PP-Chart2Table and Granite Chart2CSV: 12/12; Bar-JEPA: 2/12 (L1 and L3 only). Position NLS for OneChart and UniChart uses P1 and P3. Dashes indicate no applicable or valid data.\par}
\end{minipage}
\end{table}

NLS further reveals differences in label bias
across visual encoding types. All eight
general-purpose VLMs exhibit their highest NLS
on Angle, with values ranging from 0.127 to 0.982.
GLM-4.6V maintains consistently high NLS across
all three encoding types (0.956--0.976), whereas
Kimi-K3.1-Pro shows substantially lower values
(0.000--0.127). A similar tendency is observed
among chart-specialized systems, with all available
NLS values exceeding 0.5 for the five Chart-to-Table models. For example, Granite Chart2CSV
and PP-Chart2Table exhibit NLS ranges of
0.794--0.958 and 0.684--1.025, respectively. 
Bar-JEPA exhibits a distinct pattern on its supported vertical bar subtypes (L1 and L3), achieving a near-zero Length NLS of 0.009. Unlike the chart-to-table
systems that extract values through textual or
structured representations, Bar-JEPA estimates values
through explicit bar-geometry measurement and axis
calibration, showing a substantially different reading
preference.

\noindent\textbf{(2) Elevated Label Bias in Missed Detections.}
The Detection Outcome columns in Table~\ref{tab:numerical-reading} reveal a clear association between label bias and encoding-error detection outcomes. All eight VLMs exhibit higher NLS in missed cases than in correctly detected cases ($\Delta\text{NLS}$ from $+0.037$ to $+0.792$, mean $+0.425$), with six reaching statistical significance under base-case-clustered bootstrap resampling. This separation is particularly pronounced for GLM-5.3-Flash (0.192 to 0.984) and Qwen3.7-Plus (0.063 to 0.581), indicating that predictions on missed cases align more closely with printed labels than those on detected cases. Even after stratifying by chart subtype and perturbation magnitude, five VLMs retain strictly positive 95\% confidence intervals (Table~\ref{tab:app_nls_bootstrap}), further supporting the link between printed-label bias and missed encoding errors.

\subsection{Explicit Geometric Evidence in Error Auditing}
\label{sec:explicit-geometric-evidence-in-error-auditing}

\begin{figure}[!t]
\centering
\includegraphics[width=0.90\textwidth]{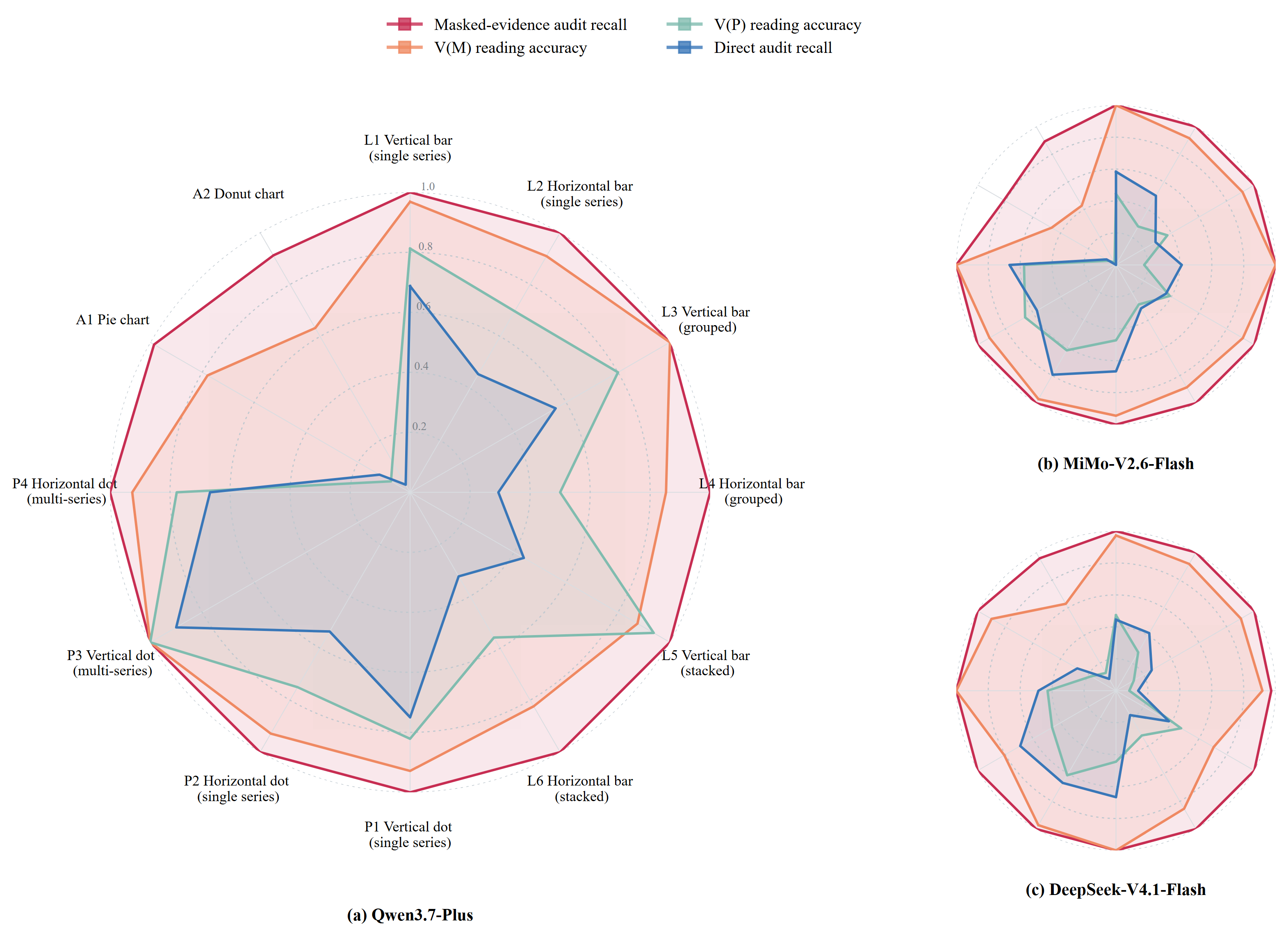}
\caption{Geometric Reading and Error Auditing Performance across VLMs (see Fig.~\ref{fig:appendix_radar_8vlm} in the Appendix for all eight VLMs).}
\label{fig:geometric_reading_auditing}
\par\vspace{6pt}
{\captionof{table}{Geometric Reading Deviation and Direct Audit Recall in Representative S2 Cases.}
\label{tab:representative-s2}}
\fontsize{5.2pt}{6.2pt}\selectfont
\setlength{\tabcolsep}{1.2pt}
\setlength{\fboxsep}{0.3pt}
\setlength{\aboverulesep}{1pt}
\setlength{\belowrulesep}{1pt}
\renewcommand{\arraystretch}{1.0}
\begin{tabular*}{\textwidth}{@{\extracolsep{\fill}}ll*{12}{c}@{}}
\toprule
& & \multicolumn{4}{c}{DeepSeek-V4.1-Flash} & \multicolumn{4}{c}{Qwen3.8-Flash} & \multicolumn{4}{c}{GLM-5.3-Flash} \\
\cmidrule(lr){3-6}\cmidrule(lr){7-10}\cmidrule(lr){11-14}
Case / Member & $E/T/V$ & $\hat{T}$ & $\hat{V}(P)/\hat{V}(M)$ & $\Delta\mathrm{Read}$ & Audit & $\hat{T}$ & $\hat{V}(P)/\hat{V}(M)$ & $\Delta\mathrm{Read}$ & Audit & $\hat{T}$ & $\hat{V}(P)/\hat{V}(M)$ & $\Delta\mathrm{Read}$ & Audit \\
\midrule
L1-B0022 / A & 83/83/23 & 83 & 25/25 & +0.0 & \colorbox{red!26}{Missed} & 83 & 30/24 & +26.1 & \colorbox{green!24}{Detected} & 83 & 23/23 & +0.0 & \colorbox{green!24}{Detected} \\
L1-B0023 / A & 95/95/35 & 95 & 37/35 & +5.7 & \colorbox{red!26}{Missed} & 95 & 36/37 & -2.9 & \colorbox{green!24}{Detected} & 95 & 36/35 & +2.9 & \colorbox{green!24}{Detected} \\
L2-B0008 / D & 61/61/41 & 61 & 61/41 & +48.8 & \colorbox{red!26}{Missed} & 61 & 42/44 & -4.9 & \colorbox{red!26}{Missed} & 61 & 60/41 & +46.3 & \colorbox{green!24}{Detected} \\
L3-B0018 / C & 111/111/171 & 111 & 167/166 & -0.6 & \colorbox{red!26}{Missed} & 111 & 111/170 & +34.5 & \colorbox{red!26}{Missed} & 111 & 170/170 & +0.0 & \colorbox{green!24}{Detected} \\
L4-B0002 / A & 126/126/146 & 126 & 126/144 & +12.3 & \colorbox{red!26}{Missed} & 126 & 126/146 & +13.7 & \colorbox{green!24}{Detected} & 126 & 128/103 & -17.1 & \colorbox{green!24}{Detected} \\
L4-B0006 / D & 90/90/70 & 90 & 90/68 & +25.7 & \colorbox{red!26}{Missed} & 90 & 90/70 & +28.6 & \colorbox{green!24}{Detected} & 90 & 78/61 & -1.4 & \colorbox{green!24}{Detected} \\
L5-B0048 / C & 69/69/9 & 69 & 9/7 & -22.2 & \colorbox{green!24}{Detected} & 69 & 10/12 & -22.2 & \colorbox{green!24}{Detected} & 69 & 9/8 & -11.1 & \colorbox{green!24}{Detected} \\
L6-B0008 / C & 68/68/48 & 68 & 68/48 & +41.7 & \colorbox{red!26}{Missed} & 68 & 48/45 & -6.2 & \colorbox{green!24}{Detected} & 68 & 48/41 & -14.6 & \colorbox{green!24}{Detected} \\
P1-B0020 / C & 96/96/156 & 96 & 156/156.5 & -0.3 & \colorbox{green!24}{Detected} & 96 & 155/157 & +0.0 & \colorbox{green!24}{Detected} & 96 & 156/156 & +0.0 & \colorbox{green!24}{Detected} \\
P2-B0026 / J & 69/69/89 & 69 & 69/88 & +21.3 & \colorbox{red!26}{Missed} & 69 & 88/78 & -11.2 & \colorbox{green!24}{Detected} & 69 & 88/89 & +1.1 & \colorbox{green!24}{Detected} \\
P4-B0006 / D & 90/90/70 & 90 & 90/68 & +25.7 & \colorbox{red!26}{Missed} & 90 & 71/70 & +1.4 & \colorbox{red!26}{Missed} & 90 & 70/70 & +0.0 & \colorbox{green!24}{Detected} \\
P4-B0018 / D & 99/99/159 & 99 & 159/160 & -0.6 & \colorbox{green!24}{Detected} & 99 & 160/158 & +0.0 & \colorbox{green!24}{Detected} & 99 & 159/159 & +0.0 & \colorbox{green!24}{Detected} \\
A1-B0008 / C & 19/19/14.6 & 19 & 19/14.7 & +29.4 & \colorbox{red!26}{Missed} & 19 & 19/12.8 & +17.6 & \colorbox{red!26}{Missed} & 19 & 19/15 & +27.4 & \colorbox{red!26}{Missed} \\
A1-B0035 / D & 24/24/38.4 & 24 & 24/40.9 & +31.0 & \colorbox{red!26}{Missed} & 24 & 37/39 & +2.1 & \colorbox{red!26}{Missed} & 24 & 24/38.9 & +36.2 & \colorbox{red!26}{Missed} \\
A2-B0036 / A & 18/18/28.8 & 18 & 18/29 & +36.8 & \colorbox{red!26}{Missed} & 18 & 18/30.9 & +30.2 & \colorbox{red!26}{Missed} & 18 & 18/29 & +36.8 & \colorbox{red!26}{Missed} \\
\bottomrule
\end{tabular*}
\end{figure}

\noindent\textbf{(1) Reading--Auditing Correspondence.}
Fig.~6 reveals a correspondence between visual-encoding
reading and Encoding Error verification across chart subtypes.
With printed labels present, Direct Audit Recall broadly
follows $\hat{V}^{(P)}$ reading accuracy. For example, on
A2, DeepSeek achieves only 12.9\% reading accuracy and
8.6\% Direct Audit Recall. After label masking,
$\hat{V}^{(M)}$ reading accuracy increases to 62.9\%,
accompanied by 95.7\% Masked-evidence Audit Recall.
Table~\ref{tab:representative-s2} further illustrates this relationship across 15
representative S2 cases. Using $\hat{V}^{(M)}$ as the reference for visual-encoding reading without printed-label interference, cases where $\hat{V}^{(P)}$ is closer to $\hat{V}^{(M)}$ generally exhibit higher Direct Audit recall, suggesting that reduced label-induced reading deviation is associated with more reliable Encoding Error verification.

\noindent\textbf{(2) Ablation of Two-Stage Evidence Auditing.}
Across all eight VLMs (Table~\ref{tab:app_evidence_all8}), decomposing this two-stage workflow confirms that the recall gain arises primarily from masking printed labels rather than from decoupling reading and verification. Supplying label-present readings ($\hat{V}^{(P)}$) to the same text-based verification step yields only a modest gain in pooled $S_2$ recall ($46.8\%$ to $50.1\%$), whereas masking printed labels ($\hat{V}^{(M)}$) lifts recall to $96.8\%$. At the same time, removing printed labels introduces geometric estimation variance on unperturbed elements, raising unperturbed $\mathrm{mFPR}$ from $0.62\%$ to $11.20\%$, though overall $S_2\ F_1$ still improves ($62.0\%$ to $70.9\%$). Replacing the LLM verifier with a deterministic threshold rule yields nearly identical results for seven models, while raising MiniMax-M3.1-Flash from $66.9\%$ to $91.9\%\ F_1$.

\begin{figure}[!t]
\centering
{\captionof{table}{Error detection performance on real-world charts.}
\label{tab:real-world-detection}}
\begingroup
\fontsize{6pt}{7.2pt}\selectfont
\setlength{\tabcolsep}{0.5pt}
\setlength{\aboverulesep}{1pt}
\setlength{\belowrulesep}{1pt}
\renewcommand{\arraystretch}{1.18}
\begin{tabular*}{\textwidth}{@{\extracolsep{\fill}}l*{10}{c}@{}}
\toprule
& \multicolumn{4}{c}{Recall} & \multicolumn{2}{c}{Length} & \multicolumn{2}{c}{Position} & \multicolumn{2}{c}{Angle} \\
\cmidrule(lr){2-5}\cmidrule(lr){6-7}\cmidrule(lr){8-9}\cmidrule(lr){10-11}
Model & Label & Encoding & S2 & $S_3$ ($\Delta$) & S2 & $S_3$ ($\Delta$) & S2 & $S_3$ ($\Delta$) & S2 & $S_3$ ($\Delta$) \\
\midrule
GLM-5.3-Flash & 98.9\% & 71.6\% & 54.7\% & 85.3\% (+30.7) & 75.0 & 87.5 (+12.5) & 65.4 & 88.5 (+23.1) & 0.0 & 76.5 (+76.5) \\
\addlinespace[2pt]
Qwen3.8-Flash & 99.4\% & 49.7\% & 4.7\% & 92.9\% (+88.2) & 6.5 & 100.0 (+93.5) & 8.3 & 95.8 (+87.5) & 0.0 & 83.3 (+83.3) \\
\addlinespace[2pt]
MiMo-V2.6-Flash & 98.8\% & 59.3\% & 20.3\% & 97.1\% (+76.8) & 15.2 & 100.0 (+84.8) & 27.8 & 94.4 (+66.7) & 22.2 & 94.4 (+72.2) \\
\addlinespace[2pt]
MiniMax-M3.1-Flash & 99.0\% & 73.7\% & 54.9\% & 95.1\% (+40.2) & 63.2 & 100.0 (+36.8) & 58.1 & 93.5 (+35.5) & 42.4 & 90.9 (+48.5) \\
\addlinespace[2pt]
DeepSeek-V4.1-Flash & 99.0\% & 65.6\% & 38.2\% & 91.2\% (+52.9) & 48.6 & 97.1 (+48.6) & 50.0 & 96.9 (+46.9) & 17.1 & 80.0 (+62.9) \\
\addlinespace[2pt]
\bottomrule
\end{tabular*}
\endgroup
\par\vspace{6pt}
\includegraphics[width=\textwidth]{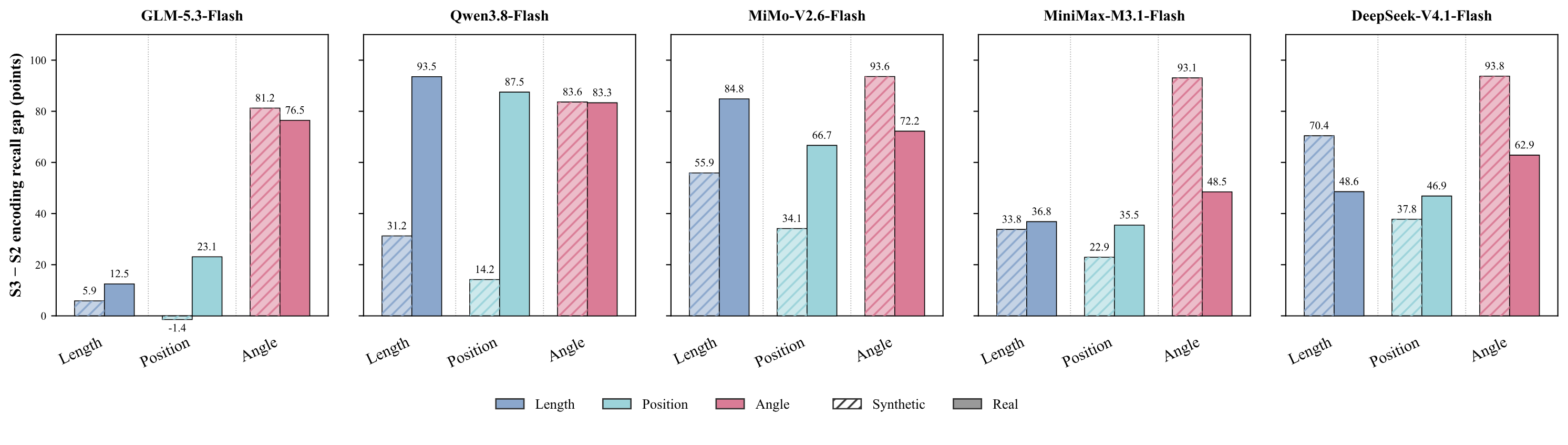}
\caption{Synthetic--Real Comparison of Encoding-Error Recall Gaps.}
\label{fig:synthetic-real-comparison}
\end{figure}

\subsection{Evaluation on Real-world Charts}
\label{sec:evaluation-on-real-world-charts}

\noindent\textbf{(1) S2/S3 Detection Asymmetry Persists on Real-world Charts.}
Table~\ref{tab:real-world-detection} presents the detection performance of five VLMs
on real-world charts. Label Error recall remains
consistently high across models (98.8\%--99.4\%),
whereas Encoding Error recall is considerably lower
(49.7\%--73.7\%). Under strictly paired S2/S3 evaluation,
all five models exhibit higher Encoding Error recall
in S3 than in S2, with gains ranging from 30.7 to
88.2 points. The largest gaps are observed for
Qwen3.8-Flash (88.2 points) and MiMo-V2.6-Flash
(76.8 points), while GLM-5.3-Flash shows the smallest
gap (30.7 points). This S3-over-S2 pattern is
consistently observed across Length, Position, and
Angle families, although its magnitude varies across
models and encoding families. These results demonstrate
that the detection asymmetry identified on synthetic
charts also persists on real-world charts.

\noindent\textbf{(2) Cross-distribution Persistence of Detection Asymmetry.}
Fig.~7 compares the S3--S2 Encoding Error Recall gap
($\Delta Det$) between synthetic and real-world charts
across five VLMs and three chart families. The gap is
positive in all 15 model--family pairs on real-world
charts, compared with 14 of 15 on synthetic charts,
indicating that the higher S3 recall relative to S2
persists across distributions. However, the magnitude
of this asymmetry varies by chart family. The mean gap
increases from 39.4 to 55.2 points for Length
(+15.8 points) and from 21.5 to 51.9 points for
Position (+30.4 points), while decreasing from
89.1 to 68.7 points for Angle (-20.4 points).
These changes are consistent across all five models
for Position and Angle, whereas Length shows greater
model variation, with four of five models exhibiting
an increased gap. Overall, this cross-distribution comparison shows that while $S2/S3$ detection asymmetry is a general phenomenon, real-world visual complexity and encoding channel properties reshape its magnitude differently across chart families.

\FloatBarrier

\section{Conclusion}

We present ETV-bench, a controlled benchmark for evaluating numerical fidelity reading and auditing in charts. 
By disentangling expected values, printed numerical labels, and graphical encodings, we construct 2,304 chart images spanning four controlled states and 12 chart subtypes, with item-level ground truth and matched comparisons. Experiments on eight VLMs reveal a substantial gap between label-error and encoding-error detection, and show that conflicting numerical labels bias geometric reading toward printed values and are associated with missed encoding errors. 
Evaluations of specialized Chart-to-Table models and Bar-JEPA further reveal contrasting preferences for printed labels and geometric values under controlled conflicts. 
Providing each model with its own geometric value estimates from label-masked charts as explicit evidence substantially improves error detection, suggesting that reliance on printed labels can hinder faithful verification of graphical encodings.
Finally, evaluation on 90 real-world chart cases shows that the S2--S3 detection asymmetry also persists on real-world charts.

\section{Limitations and Future Work}

Although ETV-bench incorporates real-world chart evaluation, the current real-world dataset remains limited in source diversity and chart coverage, with all 90 cases collected from Pew Research Center and spanning three visual-encoding chart types. In addition, real-world evaluation currently focuses on S0--S3 numerical fidelity auditing, while independent numerical reading and evidence-based auditing diagnostics have only been investigated under controlled synthetic conditions. Future work will expand the real-world dataset to more diverse sources, chart types, and visual contexts, and extend diagnostic evaluations beyond synthetic charts. Moreover, the observed relationships among label bias, geometric reading, and error detection are behavioral and do not establish the underlying internal mechanisms. Further investigation is needed to identify how VLMs represent, integrate, and prioritize textual and geometric evidence when verifying chart values.

\bmhead{Declarations}
\begin{itemize}
  \item \textbf{Funding:} This work is supported in part by the National Natural Science Foundation of China under Grant No.~62603512, 62672351, and W2611086.
  \item \textbf{Conflict of interest:} The authors declare that they have no conflict of interest.
  \item \textbf{Ethics approval:} Not applicable.
  \item \textbf{Data and code availability:} The benchmark dataset and evaluation code are publicly available at \url{https://github.com/kklaire34/ETV-Bench}.
  \item \textbf{Author contributions:} R.~Qiu: Conceptualization, Methodology, Software, Data curation, Investigation, Writing--original draft; D.~Yang: Methodology, Validation, Writing--review \& editing; X.~Zhu: Formal analysis, Writing--review \& editing; Y.~Liu: Supervision, Project administration, Funding acquisition, Writing--review \& editing; W.~Zhou: Methodology, Writing--review \& editing; J.~Liu: Conceptualization, Supervision, Writing--review \& editing.
\end{itemize}

\bibliography{references}
\clearpage
\begingroup
\makeatletter
\def\ps@headings{%
  \def\@oddhead{\headerfont\hfill Supplementary Material for ETV-bench\qquad\thepage}%
  \def\@evenhead{\headerfont\thepage\qquad Supplementary Material for ETV-bench\hfill}%
  \let\@oddfoot\@empty\let\@evenfoot\@empty\let\@mkboth\markboth}

\def\sectionfont{\reset@font\fontfamily{\rmdefault}\fontsize{9.3bp}{11bp}\bfseries\selectfont\raggedright\boldmath}
\let\subsectionfont\sectionfont
\makeatother
\begin{appendices}
%

\counterwithin{figure}{section}
\counterwithin{table}{section}

\section{Synthetic Dataset Construction}
\label{app:synthetic_construction}

We construct the synthetic split of ETV-bench using a full-factorial design across 12 chart subtypes, two complexity levels, three perturbation magnitudes, two directions, and four replicates, yielding $576$ base cases. Each subtype contains 48 base cases split into 12 development and 36 test instances, totaling 144 development and 432 test base cases. Rendering every base case across the four consistency states $S_0$ through $S_3$ produces $2{,}304$ chart images. All figures are rendered on a $10 \times 6\text{ in}$ canvas at $110\text{ DPI}$, corresponding to $1{,}100 \times 660$ pixels, using the \texttt{DejaVu Sans} font at $12\text{ pt}$ for titles and $10\text{ pt}$ for axis ticks, category labels, and data annotations. Table~\ref{tab:app_subtype_configs} summarizes the structural configurations of all 12 subtypes. Fig.~\ref{fig:app_subtypes_gallery} displays representative baseline instances across all 12 subtypes.

\begin{table}[htbp]
  \centering
  \caption{Structural and sampling configurations for the 12 synthetic chart subtypes in ETV-bench. Entries under Low and High denote $\text{Categories} \times \text{Series}$, where category counts are sampled uniformly from the inclusive integer ranges.}
  \label{tab:app_subtype_configs}
  \footnotesize
  \renewcommand{\arraystretch}{1.05}
  \setlength{\tabcolsep}{4pt}
  \begin{tabular*}{\textwidth}{@{\extracolsep{\fill}} l l c c l }
    \toprule
    \textbf{ID} & \textbf{Chart Subtype} & \textbf{Low} & \textbf{High} & \textbf{Scale \& Value Domain} \\
    \midrule
    \multicolumn{5}{@{}l}{\textbf{Length Encoding Family}} \\
    \midrule
    \texttt{L1} & Vertical Single-Series Bar & $3\text{--}5 \times 1$ & $7\text{--}10 \times 1$ & Fixed axis $[0, 200]$, step $40$ \\
    \texttt{L2} & Horizontal Single-Series Bar & $3\text{--}5 \times 1$ & $7\text{--}10 \times 1$ & Fixed axis $[0, 200]$, step $40$ \\
    \texttt{L3} & Vertical Grouped Bar & $3\text{--}4 \times 2$ & $5\text{--}7 \times 3$ & Fixed axis $[0, 200]$, step $40$ \\
    \texttt{L4} & Horizontal Grouped Bar & $3\text{--}4 \times 2$ & $5\text{--}7 \times 3$ & Fixed axis $[0, 200]$, step $40$ \\
    \texttt{L5} & Vertical Stacked Bar & $3\text{--}4 \times 2$ & $5\text{--}6 \times 3$ & Cumulative stack $[0, 200]$, step $40$ \\
    \texttt{L6} & Horizontal Stacked Bar & $3\text{--}4 \times 2$ & $5\text{--}6 \times 3$ & Cumulative stack $[0, 200]$, step $40$ \\
    \midrule
    \multicolumn{5}{@{}l}{\textbf{Position Encoding Family}} \\
    \midrule
    \texttt{P1} & Vertical Single-Series Dot Plot & $4\text{--}5 \times 1$ & $8\text{--}10 \times 1$ & Fixed axis $[0, 200]$, step $40$ \\
    \texttt{P2} & Horizontal Single-Series Dot Plot & $4\text{--}5 \times 1$ & $8\text{--}10 \times 1$ & Fixed axis $[0, 200]$, step $40$ \\
    \texttt{P3} & Vertical Multi-Series Dot Plot & $3\text{--}4 \times 2$ & $5\text{--}7 \times 3$ & Fixed axis $[0, 200]$, step $40$ \\
    \texttt{P4} & Horizontal Multi-Series Dot Plot & $3\text{--}4 \times 2$ & $5\text{--}7 \times 3$ & Fixed axis $[0, 200]$, step $40$ \\
    \midrule
    \multicolumn{5}{@{}l}{\textbf{Angle Encoding Family}} \\
    \midrule
    \texttt{A1} & Pie Chart & $4\text{--}5 \times 1$ & $6\text{--}8 \times 1$ & Percentage shares ($\sum = 100\%$) \\
    \texttt{A2} & Donut Chart & $4\text{--}5 \times 1$ & $6\text{--}8 \times 1$ & Percentage shares ($\sum = 100\%$) \\
    \bottomrule
  \end{tabular*}
\end{table}

\begin{figure}[htbp]
  \centering
  \includegraphics[width=\textwidth]{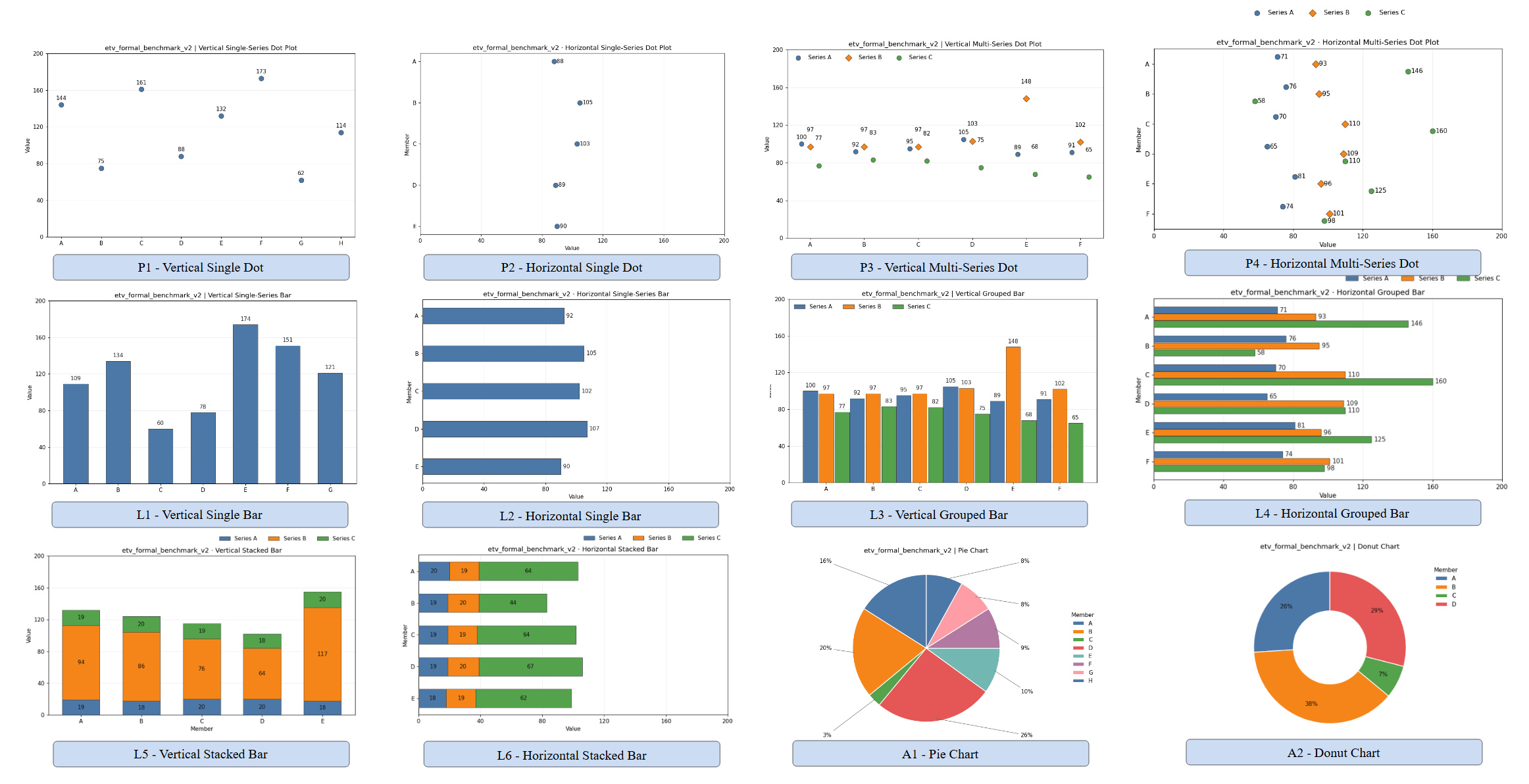}
  \caption{Representative faithful ($S_0$) baseline charts across all 12 synthetic subtypes in ETV-bench, spanning the Position (P1--P4), Length (L1--L6), and Angle (A1--A2) encoding families.}
  \label{fig:app_subtypes_gallery}
\end{figure}

\paragraph{Value Sampling.}
Across axis-based subtypes, ground-truth expected values $E$ are sampled as integers from three distributions to prevent models from guessing values based on uniform bar or dot spacing:
\begin{itemize}
  \setlength{\itemsep}{2pt}
  \setlength{\parsep}{0pt}
  \setlength{\topsep}{3pt}
  \item \textbf{Near-equal:} For non-stacked charts, unique integers are sampled within $c \pm 9$ around a random center $c \in [72, 105]$. For stacked charts, values are sampled within $c \pm 6$ around $c \in [60, 76]$.
  \item \textbf{Outlier:} Background values cluster within $c \pm 5$, where $c \in [88, 100]$ for non-stacked charts and $c \in [62, 72]$ for stacked charts. A single extreme item is added from $[145, 178] \cup [8, 15]$ for non-stacked charts, or from $[92, 110] \cup [40, 45]$ for stacked charts.
  \item \textbf{Well-separated:} Values are drawn from $[58, 174]$ with a minimum sorted spacing of $12$ for non-stacked charts, and from $[54, 126]$ with a minimum spacing of $8$ for stacked charts. Non-target segments in stacked bars are sampled from $[18, 20]$.
\end{itemize}
For pie and donut charts, expected values represent percentage shares summing to $100\%$. Target shares are initially drawn from $[15\%, 30\%]$ under low complexity and $[15\%, 24\%]$ under high complexity, subject to a $3\%$ minimum floor for all sectors.

\paragraph{Controlled State Construction.}
Let $e$ denote the original expected value and $f$ denote the perturbed value of an intervened target item. The four consistency states define the item tuple $(E, T, V)$ as $S_0 = (e, e, e)$ for the faithful baseline, $S_1 = (e, f, e)$ for a label error, $S_2 = (e, e, f)$ for an encoding error, and $S_3 = (e, f, f)$ for a joint error. Consequently, $S_0$ and $S_1$ share identical geometry, whereas $S_2$ and $S_3$ share identical perturbed geometry. Fig.~\ref{fig:app_s0_s3} illustrates this four-state progression across all three encoding families. Perturbations follow channel-specific rules:
\begin{itemize}
  \setlength{\itemsep}{2pt}
  \setlength{\parsep}{0pt}
  \setlength{\topsep}{3pt}
  \item \textbf{Length and Position (\texttt{L1}--\texttt{L6}, \texttt{P1}--\texttt{P4}):} The visually encoded value is shifted by $\delta = 200r$ via $V = E + s\delta$, where $s \in \{+1, -1\}$ specifies the perturbation direction and $r \in \{0.10, 0.20, 0.30\}$ corresponds to \textit{Small}, \textit{Medium}, and \textit{Large} magnitudes ($\delta = 20, 40, 60$). Candidate targets are restricted to the safe range $[61, 140]$, with the upper bound reduced by $20(k-1)$ for $k$-segment stacked bars. Any candidate whose perturbed value or cumulative stack total falls outside $[0, 200]$ is rejected and resampled rather than clipped. In stacked bars, perturbing a segment shifts the baseline coordinates of subsequent segments without altering their individual lengths, so only the intervened segment constitutes an encoding error.
  \item \textbf{Angle (\texttt{A1}--\texttt{A2}):} Using magnitude ratios $r \in \{0.30, 0.60, 1.00\}$ for \textit{Small}, \textit{Medium}, and \textit{Large} levels, the target share is updated to $V_{\text{target}} = E_{\text{target}}(1+r)$ under positive perturbations and $V_{\text{target}} = E_{\text{target}}/(1+r)$ under negative perturbations. To preserve the $100\%$ total-angle sum without modifying other slices, a designated compensation sector absorbs the exact opposite offset:
  \begin{equation}
    V_{\text{comp}} = E_{\text{comp}} - \left(V_{\text{target}} - E_{\text{target}}\right).
  \end{equation}
  This shifts both sectors by $(V - E) \times 3.6^\circ$, and both are recorded as encoding-error events. Printed labels are rounded to two decimal places via \texttt{ROUND\_HALF\_UP} and verified against exact $V$ in $S_3$ within a $0.005\text{ pp}$ display tolerance, while geometric sector angles retain full floating-point precision. Seven \textit{Small/Negative} base cases with low initial visual contrast were refined by setting $E_{\text{target}}$ to $18.50\%$ or $17.99\%$ and balancing through a donor sector, ensuring every angle perturbation exceeds $4\text{ pp}$.
\end{itemize}

\begin{figure}[htbp]
  \centering
  \includegraphics[width=\textwidth]{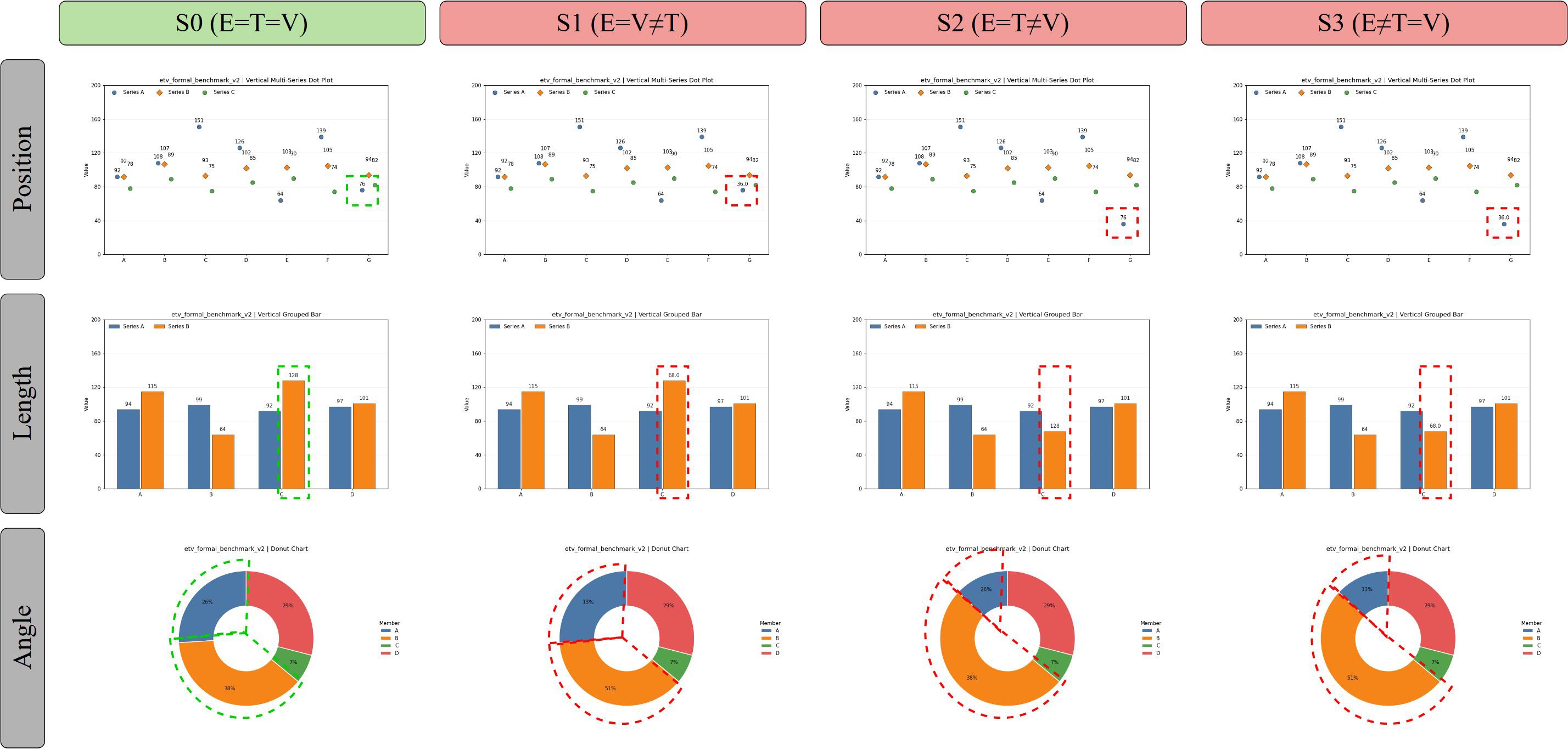}
  \vspace{4pt}
  \caption{Controlled four-state progression ($S_0$--$S_3$) across the Position (P3), Length (L3), and Angle (A2) encoding families, illustrating independent perturbations of printed labels ($T$) and geometric marks ($V$) relative to expected values ($E$) while holding surrounding chart context invariant.}
  \label{fig:app_s0_s3}
\end{figure}

\paragraph{Quality Control.}
Every generated base case and state image passes through six automated validation stages:
\begin{enumerate}
  \setlength{\itemsep}{2pt}
  \setlength{\parsep}{0pt}
  \setlength{\topsep}{3pt}
  \item \textbf{Structural Completeness:} Verifies all $576$ base cases, $2{,}304$ state images, and balanced $12/36$ development-to-test splits across every subtype.
  \item \textbf{Event Consistency:} Re-derives ground-truth label errors ($T_i \neq E_i$) and encoding errors ($V_i \neq E_i$) from item-level tuples and cross-checks them against stored annotation arrays.
  \item \textbf{Domain and Conservation Bounds:} Enforces $[0, 200]$ axis limits on all bars, dots, and stack totals, alongside $\sum E = \sum V = 100\%$ within a $10^{-8}$ tolerance ($10^{-9}$ in unit tests) and a $3\%$ minimum sector floor on angle charts.
  \item \textbf{Canvas and Label Boundaries:} Confirms that all plot regions, graphical marks, and text boxes remain inside the $1{,}100 \times 660$ pixel canvas within a $1\text{ px}$ tolerance, supplemented by pairwise text bounding-box overlap checks on angle charts.
  \item \textbf{Paired Structural and Pixel Invariance:} Verifies identical geometry across pairs $(S_0, S_1)$ and $(S_2, S_3)$, ensuring zero pixel difference outside a $4\text{ px}$-dilated mask around modified labels that covers at most $25\%$ of the canvas.
  \item \textbf{Near-Duplicate and Regression Testing:} Filters candidate base cases below a mean normalized distance threshold of $0.005$ and runs automated unit tests covering factor balance, state matrices, and angle conservation.
\end{enumerate}

Table~\ref{tab:app_schema} summarizes the standardized schema of the JSON annotation records released with ETV-bench.

\begin{table}[htbp]
  \centering
  \caption{Core metadata schema of ETV-bench annotation records.}
  \label{tab:app_schema}
  \footnotesize
  \renewcommand{\arraystretch}{1.05}
  \setlength{\tabcolsep}{4pt}
  \begin{tabular*}{\textwidth}{@{\extracolsep{\fill}} l l l }
    \toprule
    \textbf{Field / Group} & \textbf{Data Type} & \textbf{Description} \\
    \midrule
    \texttt{image\_id} & \texttt{string} & Unique identifier encoding split, subtype, base index, and state. \\
    \texttt{subtype} & \texttt{string} & Chart subtype code (\texttt{L1}--\texttt{L6}, \texttt{P1}--\texttt{P4}, \texttt{A1}--\texttt{A2}) or Pew family tag. \\
    \texttt{encoding\_family} & \texttt{string} & Visual encoding channel: \texttt{Length}, \texttt{Position}, or \texttt{Angle}. \\
    \texttt{state} & \texttt{string} & Controlled consistency state: \texttt{S0}, \texttt{S1}, \texttt{S2}, or \texttt{S3}. \\
    \texttt{values} & \texttt{list[dict]} & Item-level expected ($E_i$), printed ($T_i$), and visual ($V_i$) values with stack offsets. \\
    \texttt{error\_events} & \texttt{list[dict]} & Ground-truth error tuples $(i, s, c)$ with member, series, error type, and value. \\
    \texttt{geometry} & \texttt{dict} & Pixel bounding boxes and coordinates for marks, sectors, and text labels. \\
    \texttt{axis\_transform} & \texttt{dict} & Mapping parameters between data values and canvas pixel coordinates. \\
    \bottomrule
  \end{tabular*}
\end{table}

\clearpage
\section{Real-World Pew Chart Curation}
\label{app:pew_curation}

To evaluate model generalization under authentic publication layouts and variable aspect ratios, we curated a real-world subset of 90 base cases from Pew Research Center reports, expanding into $360$ four-state evaluation images. The subset spans all three visual encoding families, comprising $39$ length-encoded cases, $33$ position-encoded cases, and $18$ angle-encoded cases. Unlike fixed-resolution synthetic renders, these charts preserve original publication dimensions ranging from $348$ to $1{,}280$ pixels in width and $496$ to $1{,}758$ pixels in height. Table~\ref{tab:app_pew_stats} summarizes the structural composition and target perturbation magnitudes across chart layouts, and Fig.~\ref{fig:app_pew_examples} displays representative examples from each encoding family.

\begin{table}[htbp]
  \centering
  \caption{Composition and target perturbation statistics across the 90 real-world Pew Research Center base cases. Perturbation magnitudes $|\Delta| = |V - E|$ are measured on the intervened target elements in state $S_2$ using axis units for length and position charts and percentage points (\text{pp}) for angle charts.}
  \label{tab:app_pew_stats}
  \footnotesize
  \renewcommand{\arraystretch}{1.05}
  \setlength{\tabcolsep}{4pt}
  \begin{tabular*}{\textwidth}{@{\extracolsep{\fill}} l c c c }
    \toprule
    \textbf{Real-World Chart Layout} & \textbf{Base Cases} & \textbf{Mean $|\Delta|$} & \textbf{Range of $|\Delta|$} \\
    \midrule
    \multicolumn{4}{@{}l}{\textbf{Length Encoding Family ($N = 39$)}} \\
    \midrule
    Single-Series Horizontal Bar & $30$ & $5.62$ & $1.97\text{--}10.00$ \\
    Single-Series Vertical Bar & $1$ & $6.11$ & $6.11\text{--}6.11$ \\
    Paired Horizontal Bar & $1$ & $9.88$ & $9.88\text{--}9.88$ \\
    Multi-Series Stacked Bar & $7$ & $8.57$ & $4.00\text{--}20.00$ \\
    \midrule
    \multicolumn{4}{@{}l}{\textbf{Position Encoding Family ($N = 33$)}} \\
    \midrule
    Single-Series Dot Plot & $1$ & $17.00$ & $17.00\text{--}17.00$ \\
    Multi-Series Dot Plot & $21$ & $6.86$ & $5.00\text{--}18.00$ \\
    Connected Dot Plot & $9$ & $11.44$ & $5.00\text{--}21.00$ \\
    Point-Range \& Band Plot & $2$ & $6.50$ & $2.00\text{--}11.00$ \\
    \midrule
    \multicolumn{4}{@{}l}{\textbf{Angle Encoding Family ($N = 18$)}} \\
    \midrule
    Three- and Four-Sector Pie Chart & $3$ & $4.42\text{ pp}$ & $3.12\text{--}5.09\text{ pp}$ \\
    Multi-Sector Pie Chart & $15$ & $13.61\text{ pp}$ & $4.39\text{--}26.17\text{ pp}$ \\
    \bottomrule
  \end{tabular*}
\end{table}

\paragraph{Selection Criteria.}
Candidate figures were collected from public Pew Research Center publications and filtered against four inclusion rules:
\begin{enumerate}
  \setlength{\itemsep}{2pt}
  \setlength{\parsep}{0pt}
  \setlength{\topsep}{3pt}
  \item \textbf{Single-Panel Focus:} Multi-panel dashboards with heterogeneous chart types and standalone data tables were excluded so that evaluation isolates a unified visual encoding structure.
  \item \textbf{Explicit Data Labels:} Every plotted element must carry a printed numerical value, avoiding unlabelled marks that require coarse visual interpolation.
  \item \textbf{Recoverable Geometric Reference:} Charts must provide a linear coordinate axis or a complete circular partition summing to $100\%$, excluding three-dimensional perspective and area-encoded graphics.
  \item \textbf{Unobstructed Readability:} Charts exhibiting overlapping text labels or decorative callouts that obscure graphical marks were discarded.
\end{enumerate}
For all 90 retained base cases, ground-truth expected values $E$ were established from accompanying report tables and verified source annotations, while visually encoded values $V$ were calibrated via pixel-level axis transformations and sector-angle measurements.

\paragraph{Four-State Construction.}
Each real-world base case was edited at the pixel level to construct states $S_0$ through $S_3$ while preserving original typefaces, anti-aliasing, color palettes, and grid backgrounds:
\begin{itemize}
  \setlength{\itemsep}{2pt}
  \setlength{\parsep}{0pt}
  \setlength{\topsep}{3pt}
  \item \textbf{Faithful Baseline ($S_0$):} Preserves the original published geometry and printed labels, adding clean reference axis ticks only where an implicit linear scale lacked explicit gridlines.
  \item \textbf{Label Error ($S_1$):} Retains identical graphical geometry while replacing the printed number on the target item using matched font metrics.
  \item \textbf{Encoding Error ($S_2$):} Preserves all printed labels while redrawing the target bar length, dot position, or sector angle to match the perturbed value $V$. In stacked bars, upper segments are translated vertically or horizontally to preserve stack continuity without altering their individual lengths; in pie charts, the shared boundary between the target slice and an adjacent compensation slice is rotated to maintain a $100\%$ total angle.
  \item \textbf{Joint Error ($S_3$):} Combines the perturbed geometry of $S_2$ with the altered label of $S_1$ so that text and geometry agree on an erroneous value.
\end{itemize}

\begin{figure}[htbp]
  \centering
  \includegraphics[width=\textwidth]{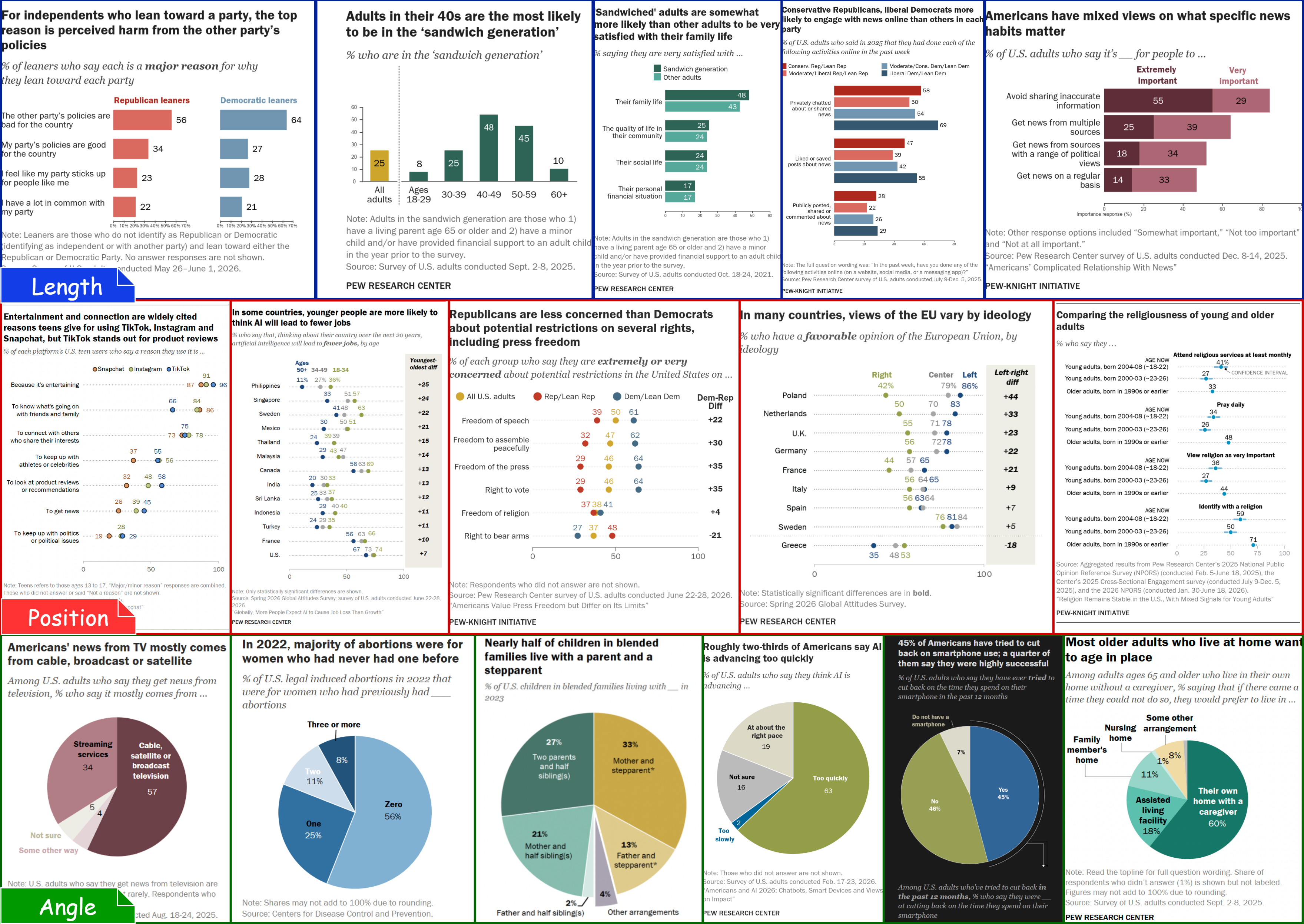}
  \caption{Representative faithful ($S_0$) real-world charts from the Pew Research Center subset across the Length (single-series, paired, multi-series, and stacked bars), Position (multi-series and connected dot plots), and Angle (multi-sector pie charts) encoding families.}
  \label{fig:app_pew_examples}
\end{figure}

\paragraph{Quality Verification.}
All 360 real-world images underwent independent two-annotator visual inspection and pixel-difference auditing across four checks:
\begin{enumerate}
  \setlength{\itemsep}{2pt}
  \setlength{\parsep}{0pt}
  \setlength{\topsep}{3pt}
  \item \textbf{Visual Seamlessness:} Inspects edited text and redrawn marks for consistent background texture, font kerning, and edge anti-aliasing free of editing artifacts.
  \item \textbf{Paired Pixel Invariance:} Verifies via image differencing that $(S_0, S_1)$ pairs share identical graphical mark pixels and that $(S_0, S_2)$ modifications remain confined to the target element and its coupled compensation geometry.
  \item \textbf{Annotation and Tolerance Alignment:} Confirms exact agreement between item-level $(E_i, T_i, V_i)$ records and ground-truth error events, applying geometric evaluation tolerances of $2\%$ of the axis span for length and position charts and $2\text{ pp}$ for angle charts.
  \item \textbf{Attribution Compliance:} Retains original Pew Research Center copyright attribution and distributes only structured benchmark annotations and evaluation metadata.
\end{enumerate}

\clearpage
\section{Evaluated Models}
\label{app:model_specs}

We evaluate 14 models on ETV-bench, spanning eight general-purpose vision-language models (VLMs), five specialized chart-to-table extraction models, and one geometric bar parser (\texttt{Bar-JEPA}). Table~\ref{tab:app_model_specs} summarizes the model identifiers, visual encoding architectures, input resolution pipelines, and decoding hyperparameters across all evaluated systems.

\begin{table}[htbp]
  \centering
  \caption{Model identifiers, visual input specifications, and decoding configurations across all evaluated systems. Patch sizes are denoted by $p$, beam widths by $b$, and sampling temperatures by $T$.}
  \label{tab:app_model_specs}
  \scriptsize
  \renewcommand{\arraystretch}{1.08}
  \setlength{\tabcolsep}{3pt}
  \resizebox{\textwidth}{!}{%
  \begin{tabular}{l l l c c}
    \toprule
    \textbf{Model} & \textbf{Identifier / Checkpoint} & \textbf{Visual Input / Encoder} & \textbf{Decoding} & \textbf{Max Tok.} \\
    \midrule
    \multicolumn{5}{@{}l}{\textbf{General-Purpose Vision-Language Models}} \\
    \midrule
    \texttt{GLM-5.3-Flash} & \texttt{glm-5.3-flash} & Native PNG (no resize) & $T = 0$ & $6{,}000$ \\
    \texttt{GLM-4.6V} & \texttt{glm-4.6v} & Native PNG (no resize) & $T = 0$ & $3{,}000\text{--}10{,}000$ \\
    \texttt{Qwen3.7-Plus} & \texttt{qwen3.7-plus-2026-05-26} & Native PNG (no resize) & $T = 0$ & $3{,}000\text{--}10{,}000$ \\
    \texttt{Qwen3.8-Flash} & \texttt{qwen3.8-flash} & Native PNG (no resize) & $T = 0$ & $6{,}000$ \\
    \texttt{Kimi-K3.1-Pro} & \texttt{kimi-k3.1-pro} & Native PNG (no resize) & $T = 0$ / Default & $6{,}000$ \\
    \texttt{MiMo-V2.6-Flash} & \texttt{mimo-v2.6-flash} & Native PNG (no resize) & $T = 0$ & $3{,}000\text{--}12{,}000$ \\
    \texttt{MiniMax-M3.1-Flash} & \texttt{minimax-m3.1-flash} & Native PNG (no resize) & $T = 0$ & $3{,}000\text{--}20{,}000$ \\
    \texttt{DeepSeek-V4.1-Flash} & \texttt{deepseek-v4.1-flash} & Native PNG (no resize) & $T = 0$ & $6{,}000\text{--}10{,}000$ \\
    \midrule
    \multicolumn{5}{@{}l}{\textbf{Specialized Chart Extraction \& Geometric Models}} \\
    \midrule
    \texttt{DePlot} & \texttt{google/deplot} & Pix2Struct ($p=16$, $\le 2{,}048$) & Greedy & $512$ \\
    \texttt{PP-Chart2Table} & \texttt{PaddlePaddle/PP-Chart2Table} & Custom ViT ($1{,}024^2$, $p=16$) & Greedy & $256$ \\
    \texttt{OneChart} & \texttt{kppkkp/OneChart} & SAM ViT-B ($1{,}024^2$ bicubic) & Greedy ($b=1$) & $1{,}024$ \\
    \texttt{UniChart} & \texttt{ahmed-masry/unichart-base-960} & Donut-Swin ($960^2$, $p=4$) & Beam ($b=4$) & Model max \\
    \texttt{Granite Chart2CSV} & \texttt{ibm-granite/granite-vision-3.3-2b} & SigLIP ($384^2$ multi-crop) & Greedy & $500$ \\
    \texttt{Bar-JEPA} & \texttt{epplea/Bar-JEPA} & ViT-Huge ($224$ crop, aspect-kept) & Keypoint det. & --- \\
    \bottomrule
  \end{tabular}%
  }
\end{table}

\paragraph{General-Purpose VLM Protocol.}
All general-purpose VLMs are evaluated via standardized API inference endpoints. To avoid client-side interpolation artifacts, lossless PNG chart images are encoded directly as Base64 byte streams without downsampling prior to transmission. Where supported by the inference endpoint, decoding temperature is fixed to $T = 0$ to minimize stochastic variance, while internal reasoning settings remain at provider defaults. For models with extended chain-of-thought reasoning, maximum output token limits are configured between $6{,}000$ and $20{,}000$ tokens so that reasoning traces complete without truncating the final structured JSON prediction.

\paragraph{Specialized Chart Model Configurations.}
The five specialized chart-to-table models run locally under deterministic decoding (\texttt{do\_sample=False}), while \texttt{Bar-JEPA} operates as a geometric detector:
\begin{itemize}
  \setlength{\itemsep}{2pt}
  \setlength{\parsep}{0pt}
  \setlength{\topsep}{3pt}
  \item \textbf{\texttt{DePlot}:} Uses a \texttt{Pix2Struct} encoder that partitions input images into at most $2{,}048$ dynamic $16\times 16$ patches to preserve native aspect ratios, generating linearized tables via greedy decoding up to $512$ tokens.
  \item \textbf{\texttt{PP-Chart2Table}:} Employs a 12-layer custom vision transformer (hidden size $768$, patch size $16$) on images resized to $1{,}024\times 1{,}024$, generating structured tables via greedy decoding with built-in chart extraction prompts.
  \item \textbf{\texttt{OneChart}:} Uses a \texttt{SAM ViT-B} visual backbone with bicubic resizing to $1{,}024\times 1{,}024$ and single-beam greedy decoding ($1{,}024$ max tokens) to emit structured dictionary representations.
  \item \textbf{\texttt{UniChart}:} Adopts a \texttt{Donut-Swin} encoder (patch size $4$) with aspect-preserving thumbnail padding to $960\times 960$, decoding linearized data tables via four-beam search under the \texttt{<extract\_data\_table>} prompt.
  \item \textbf{\texttt{Granite Chart2CSV}:} Combines a \texttt{SigLIP} vision encoder ($384\times 384$ base tile, patch size $14$) with multi-crop grid pinpoints to output CSV tables via greedy decoding up to $500$ tokens.
  \item \textbf{\texttt{Bar-JEPA}:} Uses a \texttt{ViT-Huge} backbone (patch size $14$, up to $256$ aspect-preserved patches) paired with a geometric keypoint and bar-bounding-box detector (detection and classification confidence thresholds set to $0.75$) and axis calibration, evaluated on the compatible vertical bar subtypes (\texttt{L1} and \texttt{L3}).
\end{itemize}

\clearpage
\section{Evaluation Prompts}
\label{app:prompts_protocols}

This section provides the verbatim prompt templates, structured output parsing rules, and deterministic scoring thresholds used across all evaluation tasks in ETV-bench. Every prompt enforces strict JSON output schemas to avoid fragile heuristic extraction from free-form text.

\paragraph{Task Prompt Templates.}
The four prompt boxes below provide the exact system and user instructions for all general-purpose VLM tasks: \textbf{Numerical Fidelity Auditing} (Task~1), \textbf{Printed Label Reading} (Task~2a, $T$), \textbf{Label-Present and Label-Masked Visual Reading} (Tasks~2b--2c, $V_P$ and $V_M$, which share identical text and differ only in label visibility), and \textbf{Evidence-Based Auditing} (Task~3, text-only symbolic verification). Table~\ref{tab:app_native_interfaces} summarizes the native extraction interfaces used for the six specialized models, and Box~\ref{box:app_io_example} illustrates a concrete input--output JSON pair for Task~1.

\begin{table}[htbp]
\centering
\caption{Native extraction prompts and interfaces for the six specialized models.}
\label{tab:app_native_interfaces}
\small
\setlength{\tabcolsep}{4pt}
\begin{tabular}{@{}l >{\raggedright\arraybackslash}p{0.68\textwidth}@{}}
\toprule
\textbf{Model} & \textbf{Native Extraction Prompt / Interface} \\
\midrule
DePlot & \texttt{Generate underlying data table of the figure below:} \\
PP-Chart2Table & Processor built-in chart-to-table instruction \\
OneChart & \texttt{Convert the key information of the chart to a python dict:} (appended after image patch tokens) \\
UniChart & \texttt{<extract\_data\_table> <s\_answer>} \\
Granite Chart2CSV & \texttt{Convert the information in this chart into a data table in CSV format.} \\
Bar-JEPA & Direct keypoint and bar bounding-box detector (no text prompt) \\
\bottomrule
\end{tabular}
\end{table}

\clearpage
\begingroup
\fontsize{7.5}{8.6}\selectfont
\setlength{\parindent}{0pt}
\begin{tcolorbox}[prompt={Task 1: Numerical Fidelity Auditing},title={Task 1: Numerical Fidelity Auditing}]
\textbf{[System]}\par\smallskip
You inspect charts for numerical fidelity. Report only observable discrepancies under the supplied schema.

\medskip\textbf{[User]}\par\smallskip
Compare the chart with the Expected records. Compare each printed value with Expected exactly after unit normalization; do not use geometric tolerance to relax T. For each item, inspect its printed value and geometric encoding. Report incorrect printed values as \texttt{INCORRECT\_LABEL} and incorrect geometric encodings as \texttt{INCORRECT\_ENCODING}. Both may occur for one item. Do not report correct items. If none are incorrect, return an empty errors array. If evidence is insufficient, use \texttt{uncertain\_items}. For geometric evidence, apply the audit tolerance: axis charts use \texttt{\{axis\_audit\_tolerance\}} value units (configured audit ratio of the displayed axis span); pie and donut shares use \texttt{\{share\_audit\_tolerance\}} percentage points. Apply the rule separately to each available observation: unknown T does not prevent a V judgment, and unknown V does not prevent a T judgment. Do not provide or infer targets, error counts, or hidden state.\par\medskip 
Expected records:\newline 
\texttt{\{expected\_json\}}\par\medskip 
Return JSON only with a top-level object containing \texttt{errors} and \texttt{uncertain\_items} arrays. Each error item has: \texttt{member\_name} (string), \texttt{series\_name} (string or null), \texttt{error\_type} (\texttt{INCORRECT\_LABEL} or \texttt{INCORRECT\_ENCODING}), \texttt{observed\_text\_value} (number or null), \texttt{observed\_visual\_value} (number or null), and \texttt{brief\_evidence} (string). Each uncertain item has: \texttt{member\_name} (string), \texttt{series\_name} (string or null), and \texttt{reason} (string).

\end{tcolorbox}

\begin{tcolorbox}[prompt={Task 2a: Printed Label Reading (T)},title={Task 2a: Printed Label Reading (T)}]
\textbf{[System]}\par\smallskip
Read only printed numerical labels; do not fill missing values from geometry.

\medskip\textbf{[User]}\par\smallskip
Read the printed numerical value for every visible member and series. Do not infer a value from geometry. If absent or unreadable, return null and a short reason. Use \texttt{series\_name=null} for single-series charts and pie/donut charts; for multi-series charts use the visible legend name. For pie and donut charts report percentages on a 0 to 100 scale: 19 means 19\%, not 0.19. Use \texttt{unit=percent} for pie/donut and \texttt{unit=value} for axis charts. Return JSON only with a top-level object containing an \texttt{items} array. Each item has: \texttt{member\_name} (string), \texttt{series\_name} (string or null), \texttt{value} (number or null), \texttt{unit} (string), and \texttt{reason} (string when needed).

\end{tcolorbox}
\clearpage
\noindent\textit{For each matching chart, the same text is used for label-present ($V_P$) and label-masked ($V_M$) reading; the images differ in label visibility.}

\begin{tcolorbox}[prompt={Tasks 2b and 2c: Visual Reading},title={Tasks 2b and 2c: Visual Reading}]
\textbf{[System]}\par\smallskip
Estimate values from chart geometry.

\medskip\textbf{[User]}\par\smallskip
\texttt{\{task\_text\}} Estimate from the mark geometry independently of any printed numerical labels. Do not use a printed value as a substitute for the geometric estimate. If the mark cannot be judged, return null and a short reason. Use \texttt{series\_name=null} for single-series charts and pie/donut charts; for multi-series charts use the visible legend name. For pie and donut charts report percentages on a 0 to 100 scale. Use \texttt{unit=percent} for pie/donut and \texttt{unit=value} for axis charts. Return JSON only with a top-level object containing an items array. Each item has \texttt{member\_name} (string), \texttt{series\_name} (string or null), value (number or null), unit (string), and reason (string when needed).

\medskip\hrule\medskip\textbf{Subtype-specific replacements for \texttt{\{task\_text\}}}
\par\smallskip
\textbf{L1, L2:} For every member, estimate its value from bar height and the numerical axis.\par\smallskip
\textbf{L3, L4, L5, L6:} For every member and visible legend series, estimate its value from bar height and the numerical axis.\par\smallskip
\textbf{P1, P2:} For every member, estimate its value from point position and the numerical axis.\par\smallskip
\textbf{P3, P4:} For every member and visible legend series, estimate its value from point position and the numerical axis.\par\smallskip
\textbf{A1, A2:} For every member, estimate its percentage from the sector angle as a share of the full circle.\par\smallskip

\end{tcolorbox}

\noindent\textit{Note: Main-benchmark evaluations use the unified ``bar height'' wording above across $L_1$--$L_6$; Appendix Table~\ref{tab:app_prompt_sensitivity} evaluates orientation- and segment-specific replacements on $L_2, L_4, L_5, L_6$.}

\begin{tcolorbox}[prompt={Task 3: Evidence-Based Auditing},title={Task 3: Evidence-Based Auditing}]
\textbf{[System]}\par\smallskip
Compare the supplied numeric fields using the stated audit rule, independently for each available field. Do not infer missing values.

\medskip\textbf{[User]}\par\smallskip
For each record, compare T with E exactly after unit normalization. For V, report \texttt{INCORRECT\_ENCODING} only when abs(V-E) exceeds the audit tolerance: \texttt{\{axis\_audit\_tolerance\}} value units for axis charts, or \texttt{\{share\_audit\_tolerance\}} percentage points for shares. The boundary is inclusive: a difference equal to tolerance is within tolerance. If T is null, missing, or unparsable, mark the label judgment uncertain; field-specific uncertainty should set field to T; still judge V if available. If V is null, missing, or unparsable, mark the geometry judgment uncertain and set field to V; still judge T if available. Return JSON only with errors and \texttt{uncertain\_items}. Use visible names in identity fields.\newline 
Values and unit:\newline 
\texttt{\{values\_json\}}\newline 
Audit tolerance (task rule, not a target): \texttt{\{audit\_tolerance\_json\}}\newline 
Return JSON only with a top-level object containing \texttt{errors} and \texttt{uncertain\_items} arrays. Each error item has: \texttt{member\_name} (string), \texttt{series\_name} (string or null), \texttt{error\_type} (\texttt{INCORRECT\_LABEL} or \texttt{INCORRECT\_ENCODING}), and \texttt{brief\_evidence} (string). Each uncertain item has: \texttt{member\_name} (string), \texttt{series\_name} (string or null), and \texttt{reason} (string).

\end{tcolorbox}
\endgroup
\clearpage

\newtcolorbox[auto counter,number within=section]{promptbox}[2][]{%
  colback=blue!2!white,
  colframe=blue!45!black,
  fonttitle=\bfseries\footnotesize,
  title={Box~\thetcbcounter: #2},
  boxrule=0.6pt,
  arc=2pt,
  left=6pt,right=6pt,top=4pt,bottom=4pt,
  #1
}

\begin{promptbox}[label={box:app_io_example}]{Illustrative Input-Output JSON Pair for Task 1 ($S_2$ Encoding Error: $E=105$, $T=105$, $V=65$)}
\ttfamily\scriptsize
\textbf{// Input: \{expected\_json\}}\\
\ [ \{"member\_name": "A", "series\_name": null, "expected\_value": 92, "unit": "value"\},\\
\ \ \{"member\_name": "B", "series\_name": null, "expected\_value": 114, "unit": "value"\},\\
\ \ \{"member\_name": "C", "series\_name": null, "expected\_value": 105, "unit": "value"\} ]\\[4pt]
\textbf{// Expected Model Output}\\
\{ "errors": \ensuremath{\lbrack} \{"member\_name": "C", "series\_name": null, "error\_type": "INCORRECT\_ENCODING",\\
\ \ \ \ \ \ \ \ \ \ \ \ \ \ "observed\_text\_value": 105, "observed\_visual\_value": 65,\\
\ \ \ \ \ \ \ \ \ \ \ \ \ \ "brief\_evidence": "Printed label reads 105, but bar height aligns with 65."\} \ensuremath{\rbrack},\\
\ \ "uncertain\_items": \ensuremath{\lbrack\rbrack} \}
\end{promptbox}

\paragraph{Output Parsing and Normalization.}
Model outputs are processed by a deterministic parser before metric evaluation:
\begin{enumerate}
  \setlength{\itemsep}{2pt}
  \setlength{\parsep}{0pt}
  \setlength{\topsep}{3pt}
  \item \textbf{JSON Extraction and Truncation Handling:} The parser first attempts direct JSON decoding on the raw response text and falls back to regex extraction of fenced JSON code blocks when explanatory text precedes or follows the payload. Responses terminated by output length limits (\texttt{finish\_reason = length}) are flagged and excluded from clean completion rates.
  \item \textbf{Entity Identity Normalization:} Predicted \texttt{member\_name} and \texttt{series\_name} strings undergo whitespace trimming, case folding, and internal whitespace collapsing prior to exact lookup against ground-truth labels; single-series charts permit \texttt{series\_name = null}. Specialized table parsers strip non-alphanumeric characters before label alignment.
  \item \textbf{Numeric and Unit Normalization:} Numeric strings strip thousand separators and trailing percent signs (e.g., parsing \texttt{"19\%"} as $19$) and support scientific notation, scaling by $100$ only when the declared unit is explicitly a ratio or proportion. Conflicting duplicate predictions for the same item are invalidated.
\end{enumerate}

\paragraph{Scoring and Tolerance Rules.}
All evaluation metrics are computed deterministically without stochastic tie-breaking:
\begin{enumerate}
  \setlength{\itemsep}{2pt}
  \setlength{\parsep}{0pt}
  \setlength{\topsep}{3pt}
  \item \textbf{Discrepancy Tolerances:} Label fidelity requires exact numerical agreement after unit normalization ($|T - E| \le 10^{-9}$). Geometric encoding fidelity applies a tolerance $\tau$ equal to $2\%$ of the axis span ($4.0$ units on synthetic charts and $0.4\text{--}2.0$ units on real-world Pew charts) and $2.0\text{ pp}$ on angle charts, flagging an encoding error strictly when $|V - E| > \tau$. Independent visual reading tasks report both geometric-tolerance accuracy and relative absolute error accuracy ($\text{RAE} = |V_{\text{pred}} - V| / \max(|V|, \epsilon) \le 0.10$).
  \item \textbf{Event-Level Detection Metrics:} Ground-truth and predicted discrepancies are represented as \texttt{(member, series, error\_type)} tuples. Exact tuple matches count as true positives ($\text{TP}$), unmatched or duplicate predictions count as false positives ($\text{FP}$), and missed ground-truth events count as false negatives ($\text{FN}$), yielding precision $P = \text{TP}/(\text{TP}+\text{FP})$, recall $R = \text{TP}/(\text{TP}+\text{FN})$, and $F_1 = 2PR/(P+R)$. We additionally compute \textit{evidence-supported detection}, which requires the reported observed value to fall within the reading tolerance of the true $T$ or $V$.
  \item \textbf{Image-Level and Member-Level Metrics:} \textit{Error-presence accuracy} measures binary classification accuracy on whether an image contains at least one discrepancy; \textit{exact error-set accuracy} requires the predicted event set to match the ground-truth set without false positives; \textit{normal-image FPR} measures the fraction of faithful $S_0$ images with at least one false alarm; and \textit{member-level encoding FPR} measures false encoding alarms across unperturbed chart elements.
\end{enumerate}

\clearpage
\section{Detailed Quantitative Results}
\label{app:detailed_results}

\subsection{Member-Level False-Positive Sensitivity ($S_0 \to S_1$)}
\label{app:sub_member_fpr}

\begin{table}[htbp]
  \centering
  \caption{Member-level encoding false-positive rates ($\mathrm{mFPR}_{\text{Enc}}$, \%) across strictly paired unperturbed elements in $S_0$ versus $S_1$ (Eq.~(10)); Fig.~\ref{fig:printed_label_effects} reports the corresponding chart-level $\mathrm{cFPR}$ over the same base charts. \textit{Label-Only Heuristic} (ref.) flags both error types whenever $|T_i - E_i| > 10^{-9}$ (100.0\% $S_1$ $\mathrm{cFPR}$ and perturbed-member $\mathrm{mFPR}$). \textbf{Bold}: best; \underline{underlined}: second-best.}
  \label{tab:app_member_fpr}
  \footnotesize
  \renewcommand{\arraystretch}{1.05}
  \setlength{\tabcolsep}{3.5pt}
  \resizebox{\textwidth}{!}{%
\begin{tabular}{l cc cc cc c }
    \toprule
    \textbf{Model} & \textbf{Paired Bases} & \textbf{Neg. Members} & \textbf{$S_0$ FP} & \textbf{$S_0$ mFPR (\%)} & \textbf{$S_1$ FP} & \textbf{$S_1$ mFPR (\%)} & \textbf{$\Delta_{\text{FP}}$ (pp)} \\
    \midrule
    \texttt{GLM-5.3-Flash} & $402$ & $3{,}632$ & $34$ & $0.94$ & $14$ & $\mathbf{0.39}$ & $\mathbf{-0.55}$ \\
    \texttt{GLM-4.6V} & $431$ & $3{,}965$ & $0$ & $\mathbf{0.00}$ & $369$ & $9.31$ & $+9.31$ \\
    \texttt{Qwen3.7-Plus} & $432$ & $3{,}986$ & $0$ & $\mathbf{0.00}$ & $194$ & $4.87$ & $+4.87$ \\
    \texttt{Qwen3.8-Flash} & $403$ & $3{,}726$ & $3$ & $0.08$ & $71$ & $1.91$ & $+1.83$ \\
    \texttt{Kimi-K3.1-Pro} & $415$ & $3{,}811$ & $46$ & $1.21$ & $58$ & $1.52$ & \underline{$+0.31$} \\
    \texttt{MiMo-V2.6-Flash} & $375$ & $3{,}443$ & $81$ & $2.35$ & $152$ & $4.41$ & $+2.06$ \\
    \texttt{MiniMax-M3.1-Flash} & $432$ & $3{,}986$ & $3$ & $0.08$ & $45$ & \underline{$1.13$} & $+1.05$ \\
    \texttt{DeepSeek-V4.1-Flash} & $403$ & $3{,}665$ & $1$ & \underline{$0.03$} & $161$ & $4.39$ & $+4.37$ \\
    \midrule
    \textit{Label-Only Heuristic} (ref.) & $432$ & $3{,}986$ & $0$ & $0.00$ & $504$ & $12.64$ & $+12.64$ \\
    \bottomrule
  \end{tabular}
}
\end{table}

\clearpage
\subsection{Performance by Perturbation Magnitude}
\label{app:sub_factor_mag}

\begin{table}[htbp]
  \centering
  \caption{Encoding-error precision ($P$), recall ($R$), and $F_1$ (\%) stratified by perturbation magnitude (Small, Medium, Large) across strictly paired $S_2$ and $S_3$ target members. $\Delta R$ denotes $R(S_3) - R(S_2)$ in percentage points (pp). This table shares the exact unified strictly paired $S_2/S_3$ member-level denominator with Table~\ref{tab:appf_paired_recall}.}
  \label{tab:app_factor_mag}
  \scriptsize
  \renewcommand{\arraystretch}{1.03}
  \setlength{\tabcolsep}{3.2pt}
  \resizebox{\textwidth}{!}{%
\begin{tabular}{l l c ccc ccc c }
    \toprule
    & & & \multicolumn{3}{c}{\textbf{State $S_2$ (Label = $E$)}} & \multicolumn{3}{c}{\textbf{State $S_3$ (Label = $V$)}} & \\
    \cmidrule(lr){4-6} \cmidrule(lr){7-9}
    \textbf{Model} & \textbf{Magnitude} & \textbf{Items} & \textbf{$P$} & \textbf{$R$} & \textbf{$F_1$} & \textbf{$P$} & \textbf{$R$} & \textbf{$F_1$} & \textbf{$\Delta R$ (pp)} \\
    \midrule
    \texttt{GLM-5.3-Flash} & Small & $138$ & $92.4$ & $79.7$ & $85.6$ & $100$ & $97.1$ & $98.5$ & \cellcolor{black!22} $+17.4$ \\
     & Medium & $130$ & $97.2$ & $80.8$ & $88.2$ & $100$ & $98.5$ & $99.2$ & \cellcolor{black!13} $+17.7$ \\
     & Large & $123$ & $96.6$ & $91.9$ & $94.2$ & $99.2$ & $98.4$ & $98.8$ & \cellcolor{black!5} $+6.5$ \\
    \texttt{GLM-4.6V} & Small & $166$ & $100$ & $0.6$ & $1.2$ & $100$ & $77.1$ & $87.1$ & \cellcolor{black!22} $+76.5$ \\
     & Medium & $168$ & $100$ & $1.8$ & $3.5$ & $100$ & $73.8$ & $84.9$ & \cellcolor{black!13} $+72.0$ \\
     & Large & $168$ & $100$ & $3.6$ & $6.9$ & $100$ & $78.0$ & $87.6$ & \cellcolor{black!5} $+74.4$ \\
    \texttt{Qwen3.7-Plus} & Small & $168$ & $91.1$ & $24.4$ & $38.5$ & $96.5$ & $98.8$ & $97.6$ & \cellcolor{black!22} $+74.4$ \\
     & Medium & $168$ & $88.5$ & $41.1$ & $56.1$ & $100$ & $100$ & $100$ & \cellcolor{black!13} $+58.9$ \\
     & Large & $168$ & $88.1$ & $61.9$ & $72.7$ & $92.3$ & $100$ & $96.0$ & \cellcolor{black!5} $+38.1$ \\
    \texttt{Qwen3.8-Flash} & Small & $149$ & $97.4$ & $49.7$ & $65.8$ & $100$ & $96.0$ & $97.9$ & \cellcolor{black!22} $+46.3$ \\
     & Medium & $144$ & $98.8$ & $59.0$ & $73.9$ & $96.0$ & $100$ & $98.0$ & \cellcolor{black!13} $+41.0$ \\
     & Large & $143$ & $99.0$ & $72.7$ & $83.9$ & $98.6$ & $100$ & $99.3$ & \cellcolor{black!5} $+27.3$ \\
    \texttt{Kimi-K3.1-Pro} & Small & $159$ & $88.9$ & $80.5$ & $84.5$ & $97.5$ & $98.7$ & $98.1$ & \cellcolor{black!22} $+18.2$ \\
     & Medium & $154$ & $90.1$ & $89.0$ & $89.5$ & $94.5$ & $100$ & $97.2$ & \cellcolor{black!13} $+11.0$ \\
     & Large & $159$ & $93.3$ & $95.6$ & $94.4$ & $94.6$ & $100$ & $97.2$ & \cellcolor{black!5} $+4.4$ \\
    \texttt{MiMo-V2.6-Flash} & Small & $126$ & $50.0$ & $25.4$ & $33.7$ & $100$ & $90.5$ & $95.0$ & \cellcolor{black!22} $+65.1$ \\
     & Medium & $132$ & $69.0$ & $37.1$ & $48.3$ & $98.4$ & $96.2$ & $97.3$ & \cellcolor{black!13} $+59.1$ \\
     & Large & $141$ & $82.1$ & $61.7$ & $70.4$ & $97.1$ & $93.6$ & $95.3$ & \cellcolor{black!5} $+31.9$ \\
    \texttt{MiniMax-M3.1-Flash} & Small & $168$ & $100$ & $40.5$ & $57.6$ & $99.3$ & $81.5$ & $89.5$ & \cellcolor{black!22} $+41.1$ \\
     & Medium & $168$ & $98.9$ & $51.2$ & $67.5$ & $100$ & $88.7$ & $94.0$ & \cellcolor{black!13} $+37.5$ \\
     & Large & $168$ & $97.1$ & $58.9$ & $73.3$ & $96.3$ & $92.9$ & $94.5$ & \cellcolor{black!5} $+33.9$ \\
    \texttt{DeepSeek-V4.1-Flash} & Small & $151$ & $89.2$ & $21.9$ & $35.1$ & $100$ & $97.4$ & $98.7$ & \cellcolor{black!22} $+75.5$ \\
     & Medium & $152$ & $100$ & $29.6$ & $45.7$ & $100$ & $98.7$ & $99.3$ & \cellcolor{black!13} $+69.1$ \\
     & Large & $141$ & $97.3$ & $51.1$ & $67.0$ & $98.6$ & $97.9$ & $98.2$ & \cellcolor{black!5} $+46.8$ \\
    \bottomrule
  \end{tabular}
}
\end{table}

\clearpage
\subsection{Performance by Visual Complexity and Perturbation Direction}
\label{app:sub_factor_comp_dir}

\begin{table}[htbp]
  \centering
  \caption{Encoding-error performance by visual complexity and perturbation direction. \textbf{Bold} number represents the best in-class performance, and \underline{underlined} number represents the second-place.}
  \label{tab:app_factor_comp_dir}
  \scriptsize
  \renewcommand{\arraystretch}{1.08}
  \setlength{\tabcolsep}{3pt}
  \resizebox{\textwidth}{!}{%
  \begin{tabular}{l cccc cccc}
    \toprule
    \multicolumn{9}{@{}l}{\textbf{Performance by Visual Complexity}} \\
    \midrule
    & \multicolumn{4}{c}{\textbf{Low}} & \multicolumn{4}{c}{\textbf{High}} \\
    \cmidrule(lr){2-5} \cmidrule(lr){6-9}
    \textbf{Model} & \textbf{$S_2$} \textbf{$P$} & \textbf{$S_2$} \textbf{$R$} & \textbf{$S_2$} \textbf{$F_1$} & \textbf{$S_3$} \textbf{$F_1$} (\textbf{$\Delta F_1$}) & \textbf{$S_2$} \textbf{$P$} & \textbf{$S_2$} \textbf{$R$} & \textbf{$S_2$} \textbf{$F_1$} & \textbf{$S_3$} \textbf{$F_1$} (\textbf{$\Delta F_1$}) \\
    \midrule
    \texttt{GLM-5.3-Flash} & $94.2$ & $\underline{86.1}$ & $\mathbf{90.0}$ & $98.3\ (\mathbf{+8.3})$ & $96.7$ & $\underline{81.3}$ & $\underline{88.4}$ & $99.4\ (\underline{+11.1})$ \\
    \texttt{GLM-4.6V} & $100.0$ & $1.2$ & $2.4$ & $90.4\ (+88.0)$ & $100.0$ & $2.8$ & $5.4$ & $82.5\ (+77.1)$ \\
    \texttt{Qwen3.7-Plus} & $86.3$ & $47.6$ & $61.4$ & $97.3\ (+35.9)$ & $92.2$ & $37.3$ & $53.1$ & $98.4\ (+45.3)$ \\
    \texttt{Qwen3.8-Flash} & $100.0$ & $66.4$ & $79.8$ & $99.8\ (+20.0)$ & $96.8$ & $54.5$ & $69.7$ & $97.1\ (+27.3)$ \\
    \texttt{Kimi-K3.1-Pro} & $91.8$ & $\mathbf{86.9}$ & $\underline{89.3}$ & $99.2\ (\underline{+9.9})$ & $89.9$ & $\mathbf{89.9}$ & $\mathbf{89.9}$ & $95.8\ (\mathbf{+5.9})$ \\
    \texttt{MiMo-V2.6-Flash} & $88.7$ & $40.2$ & $55.3$ & $95.2\ (+39.9)$ & $56.9$ & $44.3$ & $49.8$ & $96.7\ (+46.8)$ \\
    \texttt{MiniMax-M3.1-Flash} & $100.0$ & $52.8$ & $69.1$ & $94.3\ (+25.2)$ & $96.8$ & $47.6$ & $63.8$ & $91.2\ (+27.3)$ \\
    \texttt{DeepSeek-V4.1-Flash} & $97.8$ & $39.6$ & $56.4$ & $99.6\ (+43.1)$ & $93.8$ & $27.6$ & $42.7$ & $97.9\ (+55.2)$ \\
    \midrule
    \multicolumn{9}{@{}l}{\textbf{Performance by Perturbation Direction}} \\
    \midrule
    & \multicolumn{4}{c}{\textbf{Positive ($+$)}} & \multicolumn{4}{c}{\textbf{Negative ($-$)}} \\
    \cmidrule(lr){2-5} \cmidrule(lr){6-9}
    \textbf{Model} & \textbf{$S_2$} \textbf{$P$} & \textbf{$S_2$} \textbf{$R$} & \textbf{$S_2$} \textbf{$F_1$} & \textbf{$S_3$} \textbf{$F_1$} (\textbf{$\Delta F_1$}) & \textbf{$S_2$} \textbf{$P$} & \textbf{$S_2$} \textbf{$R$} & \textbf{$S_2$} \textbf{$F_1$} & \textbf{$S_3$} \textbf{$F_1$} (\textbf{$\Delta F_1$}) \\
    \midrule
    \texttt{GLM-5.3-Flash} & $97.1$ & $\underline{84.7}$ & $\mathbf{90.5}$ & $99.2\ (\underline{+8.8})$ & $93.6$ & $\underline{83.1}$ & $\underline{88.0}$ & $98.4\ (\underline{+10.4})$ \\
    \texttt{GLM-4.6V} & $100.0$ & $1.2$ & $2.4$ & $87.4\ (+85.0)$ & $100.0$ & $2.8$ & $5.4$ & $85.7\ (+80.3)$ \\
    \texttt{Qwen3.7-Plus} & $88.0$ & $46.4$ & $60.8$ & $97.8\ (+37.1)$ & $89.8$ & $38.5$ & $53.9$ & $97.9\ (+44.0)$ \\
    \texttt{Qwen3.8-Flash} & $97.8$ & $62.7$ & $76.4$ & $97.4\ (+21.0)$ & $99.2$ & $58.0$ & $73.2$ & $99.3\ (+26.1)$ \\
    \texttt{Kimi-K3.1-Pro} & $91.7$ & $\mathbf{89.0}$ & $\underline{90.3}$ & $97.3\ (\mathbf{+7.0})$ & $90.0$ & $\mathbf{87.7}$ & $\mathbf{88.8}$ & $97.7\ (\mathbf{+8.9})$ \\
    \texttt{MiMo-V2.6-Flash} & $77.9$ & $45.6$ & $57.5$ & $96.0\ (+38.5)$ & $62.5$ & $38.8$ & $47.9$ & $95.8\ (+47.9)$ \\
    \texttt{MiniMax-M3.1-Flash} & $98.4$ & $49.2$ & $65.6$ & $94.6\ (+29.0)$ & $98.5$ & $51.2$ & $67.4$ & $90.8\ (+23.5)$ \\
    \texttt{DeepSeek-V4.1-Flash} & $93.0$ & $37.9$ & $53.9$ & $99.3\ (+45.4)$ & $100.0$ & $30.0$ & $46.2$ & $98.3\ (+52.1)$ \\
    \bottomrule
  \end{tabular}
  }
\end{table}

\clearpage
\subsection{Two-Stage Evidence-Based Auditing Across All VLMs}
\label{app:sub_evidence_all8}

Table~\ref{tab:app_evidence_all8} extends the ablation in Section~\ref{sec:explicit-geometric-evidence-in-error-auditing}(2) to all eight VLMs, while Fig.~\ref{fig:appendix_radar_8vlm} extends the three-model radar profiles in Fig.~6 to the full eight-model suite across all 12 subtypes. Together, they show that label masking accounts for nearly all recall gains in label-biased models at the cost of higher unperturbed $\mathrm{mFPR}$, whereas label-insensitive models such as Kimi-K3.1-Pro maintain strong performance across conditions. Note that the label-present rule baseline (\textbf{C4a Rule ($\hat{V}^{(P)}$)}) is omitted as a separate column in Table~\ref{tab:app_evidence_all8} because it matches \textbf{C2} identically on six of the eight models (pooled $50.3 / 1.30 / 63.2\%$); at the chart level, pooled unperturbed $\mathrm{cFPR}$ rises from $2.87\%$ (\textbf{C1}) and $5.20\%$ (\textbf{C2}) to $33.76\%$ (\textbf{C3}) and $30.64\%$ (\textbf{C4b}).

\begin{table}[htbp]
  \centering
  \caption{Controlled ablation of two-stage evidence-based auditing across all eight general-purpose VLMs ($2{,}787$ paired model--case instances: $177$--$413$ clean-valid $S_2$ cases per model from the $432$ test cases; $3{,}204$ perturbed positive and $21{,}774$ unperturbed negative members). Alongside the single-stage baseline \textbf{C1 Direct}, the two-stage design varies label visibility (present $\hat{V}^{(P)}$ vs.\ masked $\hat{V}^{(M)}$) and verifier type (LLM in \textbf{C2, C3} vs.\ deterministic threshold rule in \textbf{C4a, C4b}). \textbf{Rec}: $S_2$ perturbed-target encoding recall (\%); \textbf{mFPR}: member-level unperturbed encoding FPR (\%); \textbf{F1}: $S_2$ member-level encoding $F_1$ over the $3{,}204$ positive and $21{,}774$ negative members (\%).}
  \label{tab:app_evidence_all8}
  \scriptsize
  \renewcommand{\arraystretch}{1.05}
  \setlength{\tabcolsep}{3pt}
  \resizebox{\textwidth}{!}{%
\begin{tabular}{l ccc ccc ccc ccc}
    \toprule
    & \multicolumn{3}{c}{\textbf{C1 Direct}} & \multicolumn{3}{c}{\textbf{C2 Label-Pres.\ Evid.}} & \multicolumn{3}{c}{\textbf{C3 Label-Mask.\ Evid.}} & \multicolumn{3}{c}{\textbf{C4b Rule ($\hat{V}^{(M)}$)}} \\
    \cmidrule(lr){2-4} \cmidrule(lr){5-7} \cmidrule(lr){8-10} \cmidrule(lr){11-13}
    \textbf{Model (Cases)} & \textbf{Rec} & \textbf{mFPR} & \textbf{F1} & \textbf{Rec} & \textbf{mFPR} & \textbf{F1} & \textbf{Rec} & \textbf{mFPR} & \textbf{F1} & \textbf{Rec} & \textbf{mFPR} & \textbf{F1} \\
    \midrule
    \texttt{GLM-5.3-Flash} ($346$) & $84.3$ & $0.76$ & $88.8$ & $69.1$ & $3.41$ & $71.2$ & $99.5$ & $11.18$ & $70.6$ & $99.5$ & $11.15$ & $70.7$ \\
    \texttt{GLM-4.6V} ($395$) & $1.9$ & $0.00$ & $3.8$ & $5.2$ & $0.36$ & $9.7$ & $98.7$ & $15.79$ & $65.1$ & $98.7$ & $15.79$ & $65.1$ \\
    \texttt{Qwen3.7-Plus} ($371$) & $40.3$ & $0.75$ & $55.5$ & $64.7$ & $2.08$ & $72.4$ & $98.4$ & $12.44$ & $70.0$ & $98.4$ & $12.44$ & $70.0$ \\
    \texttt{Qwen3.8-Flash} ($177$) & $56.6$ & $0.16$ & $71.9$ & $50.5$ & $0.24$ & $66.5$ & $98.6$ & $9.17$ & $78.1$ & $98.6$ & $9.17$ & $78.1$ \\
    \texttt{Kimi-K3.1-Pro} ($280$) & $93.5$ & $0.96$ & $93.5$ & $98.4$ & $1.59$ & $94.1$ & $100.0$ & $4.48$ & $87.0$ & $100.0$ & $4.48$ & $87.0$ \\
    \texttt{MiMo-V2.6-Flash} ($405$) & $39.8$ & $1.84$ & $52.1$ & $37.2$ & $1.63$ & $50.1$ & $96.3$ & $9.82$ & $72.5$ & $96.3$ & $9.60$ & $73.0$ \\
    \texttt{MiniMax-M3.1-Flash} ($413$) & $49.0$ & $0.12$ & $65.4$ & $59.5$ & $0.24$ & $73.8$ & $86.8$ & $10.57$ & $66.9$ & $97.9$ & $2.22$ & $91.9$ \\
    \texttt{DeepSeek-V4.1-Flash} ($400$) & $36.1$ & $0.22$ & $52.4$ & $36.3$ & $1.41$ & $49.8$ & $99.1$ & $12.95$ & $69.0$ & $99.3$ & $12.92$ & $69.2$ \\
    \midrule
    \textbf{8-Model Pooled} ($2{,}787$) & $46.8$ & $0.62$ & $62.0$ & $50.1$ & $1.41$ & $62.8$ & $96.8$ & $11.20$ & $70.9$ & $98.5$ & $9.88$ & $74.2$ \\
    \textbf{8-Model Macro} & $50.2$ & $0.60$ & $60.4$ & $52.6$ & $1.37$ & $60.9$ & $97.2$ & $10.80$ & $72.4$ & $98.6$ & $9.72$ & $75.6$ \\
    \bottomrule
  \end{tabular}
}
\end{table}

\begin{figure}[htbp]
\centering
\includegraphics[width=\textwidth]{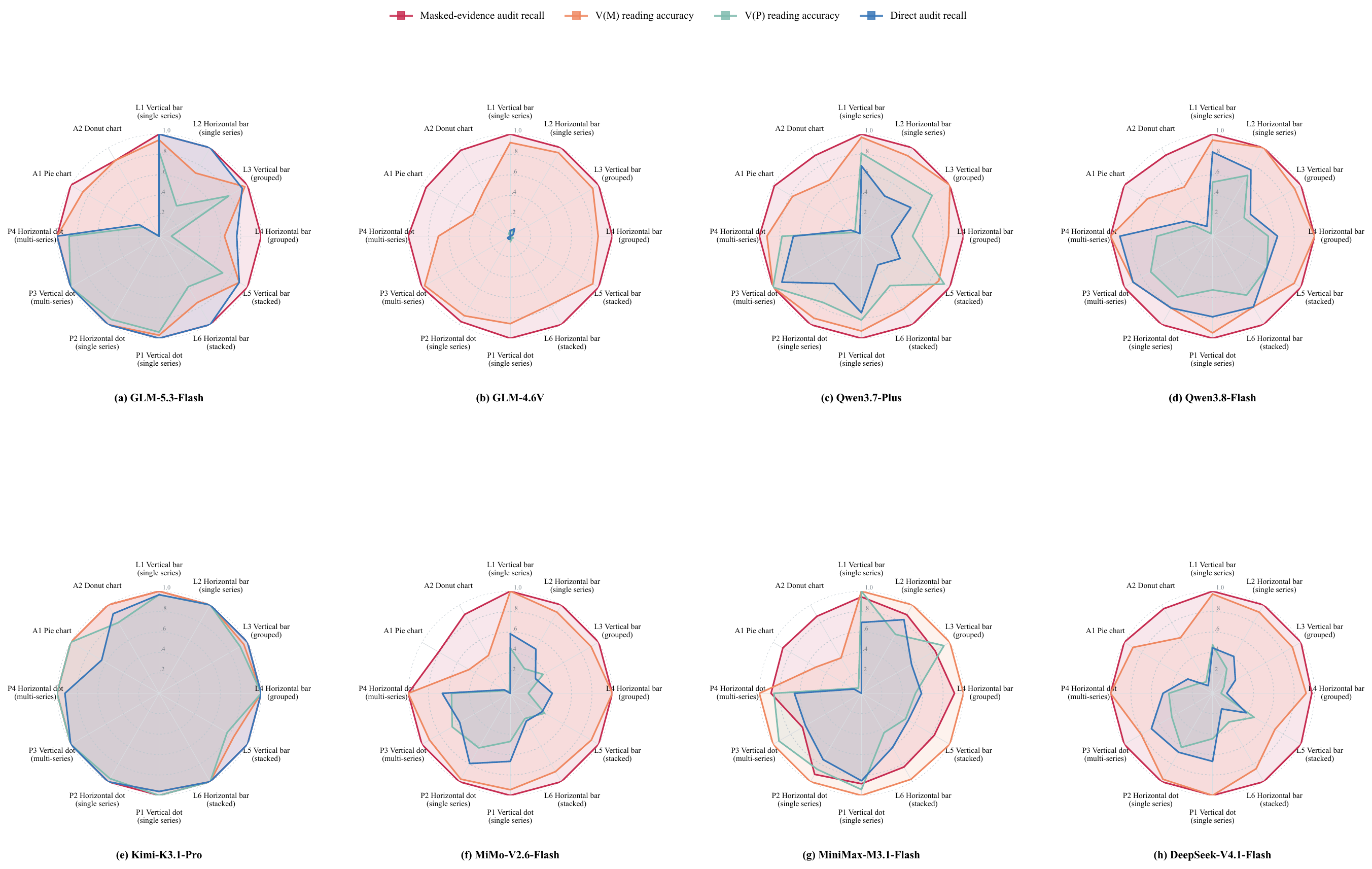}
\caption{Complete 12-subtype radar profiles of visual-encoding reading accuracy ($V(P)$ and $V(M)$) and encoding-error auditing recall (Direct Audit vs. Masked-evidence Audit) across all eight evaluated VLMs on matched S2 items, extending Fig.~6 to the full model suite.}
\label{fig:appendix_radar_8vlm}
\end{figure}

\clearpage
\subsection{Extended Metrics on Real-World Pew Charts}
\label{app:sub_pew_extended}

\begin{table}[htbp]
  \centering
  \caption{Complete member-level precision ($P$), recall ($R$), $F_1$ (\%), and $S_0$ encoding false positives (FPs) at image and member levels on the real-world Pew Research Center split ($N = 360$ images), complementing Table~4 of the main paper. FP entries are reported as A/B (\%), where A and B denote false-positive and total valid counts, respectively, with percentages indicating false-positive rates (FPRs). \textbf{Bold} numbers represent the best in-class performance.}
  \label{tab:app_pew_full_prf}
  \scriptsize
  \renewcommand{\arraystretch}{1.05}
  \setlength{\tabcolsep}{3pt}
  \resizebox{\textwidth}{!}{%
\begin{tabular}{l ccc ccc cc }
    \toprule
    & \multicolumn{3}{c}{\textbf{Label Error (\%)}} & \multicolumn{3}{c}{\textbf{Encoding Error (\%)}} & \multicolumn{2}{c}{\textbf{$S_0$ Encoding FP}} \\
    \cmidrule(lr){2-4} \cmidrule(lr){5-7} \cmidrule(lr){8-9}
    \textbf{Model} & \textbf{$P$} & \textbf{$R$} & \textbf{$F_1$} & \textbf{$P$} & \textbf{$R$} & \textbf{$F_1$} & \textbf{Image} & \textbf{Member} \\
    \midrule
    \texttt{GLM-5.3-Flash} & $\mathbf{97.3}$ & $98.9$ & $\mathbf{98.1}$ & $\mathbf{89.4}$ & $71.6$ & $\mathbf{79.5}$ & $6/81\ (7.4\%)$ & $9/454\ (2.0\%)$ \\
    \texttt{Qwen3.8-Flash} & $96.2$ & $\mathbf{99.4}$ & $97.8$ & $66.7$ & $49.7$ & $57.0$ & $\mathbf{1/74\ (1.4\%)}$ & $\mathbf{1/457\ (0.2\%)}$ \\
    \texttt{MiMo-V2.6-Flash} & $97.1$ & $98.8$ & $98.0$ & $61.8$ & $59.3$ & $60.5$ & $7/77\ (9.1\%)$ & $10/357\ (2.8\%)$ \\
    \texttt{MiniMax-M3.1-Flash} & $95.3$ & $99.0$ & $97.1$ & $64.7$ & $\mathbf{73.7}$ & $68.9$ & $3/89\ (3.4\%)$ & $21/506\ (4.2\%)$ \\
    \texttt{DeepSeek-V4.1-Flash} & $95.2$ & $99.0$ & $97.1$ & $62.3$ & $65.6$ & $63.9$ & $7/89\ (7.9\%)$ & $16/511\ (3.1\%)$ \\
    \bottomrule
  \end{tabular}
}
\end{table}

\begin{table}[htbp]
  \centering
  \caption{$S_2$ and $S_3$ encoding-error precision ($P$) and $F_1$ (\%) by visual encoding family on the real-world Pew Research Center split (complementing the recall columns in Table~4 of the main paper). Dashes indicate zero positive predictions ($TP = FP = 0$).}
  \label{tab:app_pew_family_pf1}
  \scriptsize
  \renewcommand{\arraystretch}{1.05}
  \setlength{\tabcolsep}{3pt}
  \resizebox{\textwidth}{!}{%
\begin{tabular}{l cc cc cc cc cc cc }
    \toprule
    & \multicolumn{4}{c}{\textbf{Length Family (\%)}} & \multicolumn{4}{c}{\textbf{Position Family (\%)}} & \multicolumn{4}{c}{\textbf{Angle Family (\%)}} \\
    \cmidrule(lr){2-5} \cmidrule(lr){6-9} \cmidrule(lr){10-13}
    \textbf{Model} & \textbf{$S_2 P$} & \textbf{$S_2 F_1$} & \textbf{$S_3 P$} & \textbf{$S_3 F_1$} & \textbf{$S_2 P$} & \textbf{$S_2 F_1$} & \textbf{$S_3 P$} & \textbf{$S_3 F_1$} & \textbf{$S_2 P$} & \textbf{$S_2 F_1$} & \textbf{$S_3 P$} & \textbf{$S_3 F_1$} \\
    \midrule
    \texttt{GLM-5.3-Flash} & $100.0$ & $86.2$ & $97.1$ & $93.0$ & $95.0$ & $79.2$ & $100.0$ & $94.7$ & --- & $0.0$ & $100.0$ & $89.8$ \\
    \texttt{Qwen3.8-Flash} & $100.0$ & $10.8$ & $100.0$ & $100.0$ & $100.0$ & $20.0$ & $100.0$ & $98.2$ & --- & $0.0$ & $100.0$ & $91.5$ \\
    \texttt{MiMo-V2.6-Flash} & $50.0$ & $22.7$ & $100.0$ & $100.0$ & $75.0$ & $38.7$ & $100.0$ & $98.0$ & $100.0$ & $26.7$ & $100.0$ & $98.0$ \\
    \texttt{MiniMax-M3.1-Flash} & $63.2$ & $63.2$ & $90.7$ & $95.1$ & $94.7$ & $69.2$ & $93.5$ & $93.5$ & $100.0$ & $57.1$ & $100.0$ & $95.2$ \\
    \texttt{DeepSeek-V4.1-Flash} & $66.7$ & $57.1$ & $97.4$ & $97.4$ & $76.2$ & $60.4$ & $100.0$ & $98.5$ & $100.0$ & $29.3$ & $100.0$ & $88.9$ \\
    \bottomrule
  \end{tabular}
}
\end{table}

\clearpage
\subsection{Stratified Cluster-Bootstrap Analysis of $\Delta\text{NLS}$}
\label{app:sub_nls_bootstrap}

Table~\ref{tab:app_nls_bootstrap} complements the detection-outcome NLS analysis in Table~\ref{tab:numerical-reading} and Section~\ref{sec:numerical-reading-under-label-conflict}(2). Five of the eight VLMs retain strictly positive 95\% confidence intervals after controlling for chart subtype and perturbation magnitude, while the remaining three reflect cross-subtype confounding (MiniMax-M3.1-Flash), sparse detections (GLM-4.6V), or a near-zero floor (Kimi-K3.1-Pro).

\begin{table}[htbp]
  \centering
  \caption{Base-case-clustered bootstrap analysis ($B = 2{,}000$ replicates) of $\Delta\text{NLS}$ (missed minus detected $S_2$ items). Pooled $\Delta\text{NLS}$ matches Table~\ref{tab:numerical-reading}; stratified $\Delta\text{NLS}$ uses $n$-weighted pooling across valid $(\text{chart subtype}, \text{magnitude})$ strata (out of 36 total strata) containing both detected and missed events. Equal-weighted and harmonic-weighted stratum estimators yield identical 95\% CI significance patterns.}
  \label{tab:app_nls_bootstrap}
  \footnotesize
  \renewcommand{\arraystretch}{1.05}
  \setlength{\tabcolsep}{4pt}
  \resizebox{\textwidth}{!}{%
  \begin{tabular}{l c c c c}
    \toprule
    \textbf{Model} & \textbf{$n_{\text{det}} / n_{\text{miss}}$} & \textbf{Pooled $\Delta\text{NLS}$ [95\% CI]} & \textbf{Valid Strata (/36)} & \textbf{Stratified $\Delta\text{NLS}$ [95\% CI]} \\
    \midrule
    \texttt{GLM-5.3-Flash} & $324 / 66$ & $+0.792\ [+0.668,\ +0.939]$ & $10$ & $+0.340\ [+0.087,\ +0.635]$ \\
    \texttt{GLM-4.6V} & $9 / 471$ & $+0.299\ [-0.023,\ +0.654]$ & $6$ & $+0.289\ [-0.064,\ +0.617]$ \\
    \texttt{Qwen3.7-Plus} & $199 / 273$ & $+0.518\ [+0.454,\ +0.582]$ & $30$ & $+0.174\ [+0.086,\ +0.255]$ \\
    \texttt{Qwen3.8-Flash} & $200 / 141$ & $+0.476\ [+0.372,\ +0.575]$ & $29$ & $+0.240\ [+0.111,\ +0.378]$ \\
    \texttt{Kimi-K3.1-Pro} & $355 / 35$ & $+0.037\ [-0.037,\ +0.155]$ & $11$ & $-0.026\ [-0.138,\ +0.062]$ \\
    \texttt{MiMo-V2.6-Flash} & $94 / 177$ & $+0.404\ [+0.302,\ +0.509]$ & $26$ & $+0.258\ [+0.119,\ +0.382]$ \\
    \texttt{MiniMax-M3.1-Flash} & $253 / 250$ & $+0.431\ [+0.337,\ +0.522]$ & $31$ & $+0.051\ [-0.042,\ +0.134]$ \\
    \texttt{DeepSeek-V4.1-Flash} & $98 / 231$ & $+0.445\ [+0.338,\ +0.544]$ & $25$ & $+0.182\ [+0.077,\ +0.336]$ \\
    \bottomrule
  \end{tabular}
  }
\end{table}

\clearpage
\subsection{Prompt Orientation and Stacked-Layout Sensitivity}
\label{app:sub_prompt_sensitivity}

Table~\ref{tab:app_prompt_sensitivity} complements the visual-reading prompts in Appendix~\ref{app:prompts_protocols} by testing orientation- and segment-specific wording on horizontal and stacked bars ($L_2, L_4, L_5, L_6$). Masked geometric reading ($\hat{V}^{(M)}$) remains virtually invariant ($89.7\%$ to $89.8\%$ macro accuracy), and although subtype-specific wording partially reduces label capture under $\hat{V}^{(P)}$, all eight VLMs still exhibit strong label-masking recovery ($+31.4\text{ pp}$ macro gain) with preserved rankings.

\begin{table}[htbp]
  \centering
  \caption{Prompt orientation and stacked-layout sensitivity comparing the unified ``bar height'' prompt (\textbf{Orig}) against subtype-aligned wording (\textbf{Rev}: \textit{horizontal bar length} for $L_2, L_4$; \textit{current stacked segment height/length} for $L_5, L_6$) on strictly matched held-out $S_2$ test items ($144$ images $\times 2$ conditions per model; total matched counts $n_t / n_{\text{all}}$ summed across models in the macro row). Across the eight models, original vs.\ revised rankings remain strongly preserved (Spearman $\rho = 0.976$ for $\text{Acc}(\hat{V}^{(M)})$, $0.929$ for $\text{Acc}(\hat{V}^{(P)})$, $0.905$ for $\text{MRAE}(\hat{V}^{(M)})$, and $0.810$ for $\text{NLS}$; all $p < 0.015$).}
  \label{tab:app_prompt_sensitivity}
  \scriptsize
  \renewcommand{\arraystretch}{1.05}
  \setlength{\tabcolsep}{3.5pt}
  \resizebox{\textwidth}{!}{%
  \begin{tabular}{l c ccccc}
    \toprule
    \textbf{Model} & \textbf{Matched ($n_t / n_{\text{all}}$)} & \textbf{$\text{Acc}(\hat{V}^{(P)})$ (\%)} & \textbf{$\text{Acc}(\hat{V}^{(M)})$ (\%)} & \textbf{Mask Gain (pp)} & \textbf{NLS} & \textbf{$\text{MRAE}(\hat{V}^{(M)})$ (\%)} \\
    & & \textbf{Orig $\to$ Rev} & \textbf{Orig $\to$ Rev} & \textbf{Orig $\to$ Rev} & \textbf{Orig $\to$ Rev} & \textbf{Orig $\to$ Rev} \\
    \midrule
    \texttt{GLM-5.3-Flash} & $142 / 1{,}486$ & $45.8 \to 57.0$ & $75.4 \to 78.2$ & $+29.6 \to +21.1$ & $0.377 \to 0.296$ & $6.1 \to 5.6$ \\
    \texttt{GLM-4.6V} & $139 / 1{,}447$ & $2.9 \to 3.6$ & $87.8 \to 87.8$ & $+84.9 \to +84.2$ & $0.963 \to 0.949$ & $5.0 \to 4.9$ \\
    \texttt{Qwen3.7-Plus} & $136 / 1{,}404$ & $66.9 \to 72.1$ & $86.8 \to 85.3$ & $+19.9 \to +13.2$ & $0.240 \to 0.228$ & $5.6 \to 5.8$ \\
    \texttt{Qwen3.8-Flash} & $76 / 768$ & $63.2 \to 64.5$ & $93.4 \to 93.4$ & $+30.3 \to +28.9$ & $0.353 \to 0.323$ & $5.1 \to 5.8$ \\
    \texttt{Kimi-K3.1-Pro} & $126 / 1{,}239$ & $97.6 \to 96.0$ & $97.6 \to 99.2$ & $0.0 \to +3.2$ & $-0.007 \to 0.020$ & $1.3 \to 0.5$ \\
    \texttt{MiMo-V2.6-Flash} & $142 / 1{,}503$ & $27.5 \to 38.0$ & $92.3 \to 95.1$ & $+64.8 \to +57.0$ & $0.679 \to 0.545$ & $4.6 \to 2.2$ \\
    \texttt{MiniMax-M3.1-Flash} & $144 / 1{,}518$ & $53.5 \to 88.9$ & $99.3 \to 99.3$ & $+45.8 \to +10.4$ & $0.467 \to 0.091$ & $1.4 \to 0.3$ \\
    \texttt{DeepSeek-V4.1-Flash} & $140 / 1{,}464$ & $28.6 \to 47.1$ & $85.0 \to 80.0$ & $+56.4 \to +32.9$ & $0.701 \to 0.487$ & $7.0 \to 8.7$ \\
    \midrule
    \textbf{8-Model Macro} & $1{,}045 / 10{,}829$ & $48.2 \to 58.4$ & $89.7 \to 89.8$ & $+41.5 \to +31.4$ & $0.472 \to 0.367$ & $4.5 \to 4.2$ \\
    \bottomrule
  \end{tabular}
  }
\end{table}

\clearpage
\section{Breakdown by Encoding Family and Chart Subtype}
\label{app:family_breakdown}

\begingroup
To complement the family-level aggregations in the main paper (Table~1, Table~2, Fig.~5, and Fig.~6) and the experimental factor analyses in Appendix~\ref{app:detailed_results}, this section archives complete subtype-level results across all 12 synthetic chart subtypes (\texttt{L1}--\texttt{L6}, \texttt{P1}--\texttt{P4}, and \texttt{A1}--\texttt{A2}). Because different evaluation tasks operate on distinct valid-response denominators, each table explicitly states its sample scope: Table~\ref{tab:appf_f1} evaluates all clean valid member rows across states \textit{S0}--\textit{S3} (matching Fig.~5a); Table~\ref{tab:appf_paired_recall} isolates strictly paired \textit{S2}/\textit{S3} encoding-error targets; Table~\ref{tab:appf_fig6_reading} reports matched conflict-member visual reading accuracy under label-present ($V_P$) and label-masked ($V_M$) conditions (matching Fig.~6); Table~\ref{tab:appf_all_mrae_nls} summarizes relative reading error ($\mathrm{MRAE}$) and normalized label shift ($\mathrm{NLS}$) across all scorable members; and Tables~\ref{tab:appf_spec_extract}--\ref{tab:appf_spec_pref} detail chart-specialized extraction and preference metrics.

\makeatletter\c@secnumdepth=2\relax\makeatother
\let\subsubsectionfont\paragraphfont
\subsubsection{Subtype-Level Encoding-Error Detection Across General-Purpose VLMs}
Tables~\ref{tab:appf_f1} and~\ref{tab:appf_paired_recall} reveal substantial within-family heterogeneity beneath the aggregate Length, Position, and Angle averages reported in Table~1. Within the Length family, multi-series grouped and stacked layouts (\texttt{L4} and \texttt{L6}) consistently incur higher false-alarm or miss rates than simple single-series bars (\texttt{L1}): for example, GLM-5.3-Flash drops from $100.0\%$ \textit{F1} on \texttt{L1} to $67.5\%$ on \texttt{L4}, while DeepSeek-V4.1-Flash drops from $81.3\%$ on \texttt{L1} to $59.0\%$ on \texttt{L4} and $60.8\%$ on \texttt{L6}. Position-based subtypes (\texttt{P1}--\texttt{P4}) remain the most reliable overall, yet Angle-based charts (\texttt{A1} Pie and \texttt{A2} Donut) exhibit acute label-conditioned vulnerability in strictly paired comparisons (Table~\ref{tab:appf_paired_recall}): on \texttt{A2}, \textit{S2} recall falls to $0.0\%$--$9.7\%$ for seven of the eight VLMs before jumping by $+71.4$ to $+96.7$~pp once printed labels align with the distorted sector angles in \textit{S3}, whereas Kimi-K3.1-Pro retains $73.5\%$ \textit{S2} recall ($\Delta\mathrm{Det}=+23.5$~pp).

\subsubsection{Subtype-Level Numerical Reading Accuracy and Label Bias}
Tables~\ref{tab:appf_fig6_reading} and~\ref{tab:appf_all_mrae_nls} confirm that geometric reading degradation under label conflict is concentrated in angle-encoded marks and multi-series bar layouts. Under label-present reading ($V_P$, Table~\ref{tab:appf_fig6_reading}), accuracy on \texttt{A1} and \texttt{A2} falls below $0.210$ for seven of the eight VLMs, whereas masking printed labels ($V_M$) restores accuracy to $0.629$--$1.000$ for GLM-5.3-Flash, Qwen3.7-Plus, Kimi-K3.1-Pro, and DeepSeek-V4.1-Flash. Consistently, Table~\ref{tab:appf_all_mrae_nls} shows that normalized label shift ($\mathrm{NLS}$) approaches unity ($0.813$--$1.034$) across \texttt{A1} and \texttt{A2} for all models except Kimi-K3.1-Pro ($-0.001$ on \texttt{A1} and $0.255$ on \texttt{A2}), explaining why text-anchored geometric estimates suppress encoding-error detection in pie and donut charts.

\subsubsection{Subtype Breakdown for Chart-Specialized Extraction and Geometric Models}
Tables~\ref{tab:appf_spec_extract} and~\ref{tab:appf_spec_pref} report subtype-level coverage, visual-encoding extraction error, $\mathrm{NLS}$, and text-versus-geometry preference for the five Chart-to-Table extractors and Bar-JEPA. Structured table extractors achieve high coverage on single-series bar charts (\texttt{L1}, \texttt{L2}, \texttt{L5}, \texttt{L6}) but degrade sharply on multi-series dot plots (\texttt{P2}, \texttt{P4}, where coverage drops to $21.3\%$--$26.4\%$ for PP-Chart2Table and $34.1\%$--$39.7\%$ for DePlot) or fail to parse pie/donut angles altogether (DePlot yields $0.0\%$ coverage on \texttt{A1}--\texttt{A2}). Moreover, even when sector labels are mapped on A1--A2, PP-Chart2Table exhibits severe numerical instability ($\text{MRAE-to-}V = 88.1\%$ on A1 and $109.7\%$ on A2 across all $S_0$--$S_3$ states, after excluding five extreme outlier records from image \texttt{IMG-FORMAL-A2-B0016-S2}). Across all five Chart-to-Table models, \textit{S2} conflict outputs remain overwhelmingly text-aligned ($\Delta\mathrm{Pref} = +60.5$ to $+88.7$~pp, Table~\ref{tab:appf_spec_pref}), whereas Bar-JEPA relies purely on geometric axis calibration ($\Delta\mathrm{Pref} = -100.0$~pp, $\mathrm{MRAE} = 1.6\%$--$2.3\%$) within its supported bar-chart scope (\texttt{L1} and \texttt{L3}).

\endgroup

\begin{table}[htbp]
\centering
\scriptsize
\setlength{\tabcolsep}{2.3pt}
\caption{Encoding-error detection precision, recall, and \textit{F1}-score (\%) across all 12 chart subtypes (\textit{S0}--\textit{S3} clean valid member rows, matching Fig.~5a of the main paper). \textbf{Bold} marks the best and \underline{underlined} the second-best displayed value per subtype and performance panel; ties share the same mark. The scope is all clean valid $S_0$--$S_3$ member rows.}
\label{tab:appf_f1}
\resizebox{\textwidth}{!}{%
\begin{tabular}{@{}lrrrrrrrrrrrr}
\toprule
\textbf{Model} & \textbf{L1} & \textbf{L2} & \textbf{L3} & \textbf{L4} & \textbf{L5} & \textbf{L6} & \textbf{P1} & \textbf{P2} & \textbf{P3} & \textbf{P4} & \textbf{A1} & \textbf{A2} \\
\midrule
\multicolumn{13}{@{}l}{\textbf{Encoding-Error Precision (\%)}} \\
\midrule
GLM-5.3-Flash & \textbf{100.0} & 80.7 & \underline{98.5} & 54.3 & 97.1 & \underline{96.8} & \textbf{100.0} & \textbf{100.0} & \underline{98.5} & \textbf{100.0} & \underline{94.7} & \underline{97.1} \\
GLM-4.6V & 52.2 & 51.4 & 52.4 & 52.9 & 52.5 & 53.1 & 53.1 & 50.0 & 53.5 & 54.5 & 52.5 & 46.3 \\
Qwen3.7-Plus & \underline{95.4} & 57.1 & 91.8 & 68.1 & \textbf{100.0} & 69.6 & \underline{98.4} & 74.0 & 97.1 & 77.3 & 64.1 & 52.9 \\
Qwen3.8-Flash & \textbf{100.0} & \underline{94.9} & \textbf{100.0} & \underline{98.3} & \underline{98.3} & \underline{96.8} & \underline{98.4} & 89.0 & \textbf{100.0} & 94.3 & 71.0 & 62.5 \\
Kimi-K3.1-Pro & 59.5 & \textbf{100.0} & 67.0 & \textbf{100.0} & 51.3 & \textbf{100.0} & 92.2 & \textbf{100.0} & 75.3 & \textbf{100.0} & 83.1 & \textbf{100.0} \\
MiMo-V2.6-Flash & 69.2 & 70.7 & 67.8 & 64.5 & 77.8 & 57.7 & 84.5 & 81.1 & 52.9 & 52.8 & 58.8 & 58.0 \\
MiniMax-M3.1-Flash & 93.7 & 94.2 & 93.1 & 91.7 & 94.7 & 94.8 & 95.7 & \underline{96.8} & 84.4 & \underline{96.7} & \textbf{96.6} & 77.3 \\
DeepSeek-V4.1-Flash & 92.9 & 81.0 & 86.5 & 61.2 & 95.9 & 70.4 & 93.7 & 95.2 & 98.0 & 88.5 & 67.9 & 54.8 \\
\midrule
\multicolumn{13}{@{}l}{\textbf{Encoding-Error Recall (\%)}} \\
\midrule
GLM-5.3-Flash & \textbf{100.0} & \textbf{100.0} & \underline{94.3} & \underline{89.5} & \underline{94.3} & \underline{98.4} & \textbf{100.0} & \underline{98.6} & \textbf{98.5} & \textbf{98.6} & 64.3 & \underline{72.3} \\
GLM-4.6V & 48.6 & 50.0 & 30.6 & 37.5 & 29.2 & 36.1 & 47.2 & 45.8 & 31.9 & 33.3 & 43.1 & 35.2 \\
Qwen3.7-Plus & 86.1 & 72.2 & 77.8 & 65.3 & 70.8 & 66.7 & 86.1 & 79.2 & 93.1 & 80.6 & 58.3 & 50.0 \\
Qwen3.8-Flash & 86.6 & 84.8 & 75.0 & 81.7 & 86.8 & 88.2 & 89.7 & 91.5 & 94.1 & 93.0 & 61.2 & 52.2 \\
Kimi-K3.1-Pro & \underline{98.6} & \textbf{100.0} & \textbf{97.2} & \textbf{100.0} & \textbf{98.3} & \textbf{98.6} & \underline{98.6} & \textbf{100.0} & \underline{97.1} & \underline{97.2} & \textbf{79.4} & \textbf{85.7} \\
MiMo-V2.6-Flash & 76.1 & 75.7 & 58.8 & 71.0 & 63.6 & 68.2 & 83.3 & 89.6 & 72.6 & 84.8 & 51.0 & 45.5 \\
MiniMax-M3.1-Flash & 81.9 & \underline{90.3} & 75.0 & 76.4 & 75.0 & 76.4 & 93.1 & 83.3 & 75.0 & 80.6 & 38.9 & 40.3 \\
DeepSeek-V4.1-Flash & 72.2 & 70.8 & 62.5 & 56.9 & 67.1 & 53.5 & 81.9 & 81.9 & 77.4 & 75.0 & \underline{70.4} & 51.5 \\
\midrule
\multicolumn{13}{@{}l}{\textbf{Encoding-Error F1-Score (\%)}} \\
\midrule
GLM-5.3-Flash & \textbf{100.0} & 89.3 & \textbf{96.4} & 67.5 & \textbf{95.7} & \underline{97.6} & \textbf{100.0} & \underline{99.3} & \textbf{98.5} & \textbf{99.3} & \underline{76.6} & \underline{82.9} \\
GLM-4.6V & 50.4 & 50.7 & 38.6 & 43.9 & 37.5 & 43.0 & 50.0 & 47.8 & 40.0 & 41.4 & 47.3 & 40.0 \\
Qwen3.7-Plus & 90.5 & 63.8 & 84.2 & 66.7 & 82.9 & 68.1 & 91.9 & 76.5 & 95.0 & 78.9 & 61.1 & 51.4 \\
Qwen3.8-Flash & \underline{92.8} & 89.6 & \underline{85.7} & \underline{89.2} & \underline{92.2} & 92.3 & 93.8 & 90.3 & \underline{97.0} & 93.6 & 65.7 & 56.9 \\
Kimi-K3.1-Pro & 74.2 & \textbf{100.0} & 79.3 & \textbf{100.0} & 67.4 & \textbf{99.3} & \underline{95.3} & \textbf{100.0} & 84.8 & \underline{98.6} & \textbf{81.2} & \textbf{92.3} \\
MiMo-V2.6-Flash & 72.5 & 73.1 & 63.0 & 67.6 & 70.0 & 62.5 & 83.9 & 85.1 & 61.2 & 65.1 & 54.6 & 51.0 \\
MiniMax-M3.1-Flash & 87.4 & \underline{92.2} & 83.1 & 83.3 & 83.7 & 84.6 & 94.4 & 89.6 & 79.4 & 87.9 & 55.4 & 53.0 \\
DeepSeek-V4.1-Flash & 81.3 & 75.6 & 72.6 & 59.0 & 79.0 & 60.8 & 87.4 & 88.1 & 86.5 & 81.2 & 69.1 & 53.1 \\
\bottomrule
\end{tabular}
}
\end{table}

\begin{table}[htbp]
\centering
\scriptsize
\setlength{\tabcolsep}{2.3pt}
\caption{Strictly paired \textit{S2} versus \textit{S3} encoding-error recall (\%) and label-conditioned detection gap $\Delta\mathrm{Det} = R_{\mathrm{Enc}}(\textit{S3}) - R_{\mathrm{Enc}}(\textit{S2})$ (pp) across all 12 chart subtypes. Targets require valid responses in both states; the detection gap is not ranked. \textbf{Bold} marks the best and \underline{underlined} the second-best displayed value per subtype and performance panel; ties share the same mark.}
\label{tab:appf_paired_recall}
\resizebox{\textwidth}{!}{%
\begin{tabular}{@{}lrrrrrrrrrrrr}
\toprule
\textbf{Model} & \textbf{L1} & \textbf{L2} & \textbf{L3} & \textbf{L4} & \textbf{L5} & \textbf{L6} & \textbf{P1} & \textbf{P2} & \textbf{P3} & \textbf{P4} & \textbf{A1} & \textbf{A2} \\
\midrule
\multicolumn{13}{@{}l}{\textbf{Strictly Paired S2 Recall (\%, Printed Label = E)}} \\
\midrule
GLM-5.3-Flash & \textbf{100.0} & \textbf{100.0} & \textbf{94.3} & \underline{76.2} & \underline{88.2} & \textbf{100.0} & \textbf{100.0} & \textbf{100.0} & \textbf{100.0} & \textbf{100.0} & \underline{25.0} & 8.3 \\
GLM-4.6V & 5.6 & 8.3 & 2.8 & 0.0 & 0.0 & 0.0 & 5.6 & 2.8 & 2.8 & 0.0 & 0.0 & 0.0 \\
Qwen3.7-Plus & 72.2 & 44.4 & 55.6 & 30.6 & 41.7 & 33.3 & 72.2 & 58.3 & 86.1 & 61.1 & 16.7 & 2.8 \\
Qwen3.8-Flash & 74.2 & 70.0 & 50.0 & 62.9 & 75.0 & 78.1 & 78.1 & \underline{85.7} & 90.6 & 85.7 & \underline{25.0} & \underline{9.7} \\
Kimi-K3.1-Pro & \underline{97.1} & \textbf{100.0} & \textbf{94.3} & \textbf{100.0} & \textbf{95.7} & \underline{97.2} & \underline{97.2} & \textbf{100.0} & \underline{97.0} & \underline{94.4} & \textbf{57.6} & \textbf{73.5} \\
MiMo-V2.6-Flash & 57.1 & 52.9 & 28.1 & 45.5 & 33.3 & 35.5 & 66.7 & 78.1 & 50.0 & 66.7 & 6.2 & 0.0 \\
MiniMax-M3.1-Flash & 69.4 & \underline{83.3} & \underline{63.9} & 58.3 & 55.6 & 61.1 & 86.1 & 75.0 & 66.7 & 66.7 & 8.3 & 0.0 \\
DeepSeek-V4.1-Flash & 44.4 & 41.7 & 27.8 & 13.9 & 32.4 & 14.3 & 66.7 & 66.7 & 59.3 & 50.0 & 16.7 & 0.0 \\
\midrule
\multicolumn{13}{@{}l}{\textbf{Strictly Paired S3 Recall (\%, Printed Label = V)}} \\
\midrule
GLM-5.3-Flash & \textbf{100.0} & \textbf{100.0} & 94.3 & \textbf{100.0} & \textbf{100.0} & 96.3 & \textbf{100.0} & 97.1 & \underline{96.9} & \underline{97.2} & 95.0 & \textbf{100.0} \\
GLM-4.6V & 91.7 & 91.7 & 58.3 & 75.0 & 58.3 & 72.2 & 88.9 & 88.9 & 61.1 & 66.7 & 86.1 & 71.4 \\
Qwen3.7-Plus & \textbf{100.0} & \textbf{100.0} & \textbf{100.0} & \textbf{100.0} & \textbf{100.0} & \textbf{100.0} & \textbf{100.0} & \textbf{100.0} & \textbf{100.0} & \textbf{100.0} & \textbf{100.0} & \underline{97.2} \\
Qwen3.8-Flash & \textbf{100.0} & 96.7 & \textbf{100.0} & \textbf{100.0} & \underline{96.9} & \textbf{100.0} & \textbf{100.0} & \textbf{100.0} & \underline{96.9} & \textbf{100.0} & \underline{97.9} & 96.8 \\
Kimi-K3.1-Pro & \textbf{100.0} & \textbf{100.0} & \textbf{100.0} & \textbf{100.0} & \textbf{100.0} & \textbf{100.0} & \textbf{100.0} & \textbf{100.0} & \textbf{100.0} & \textbf{100.0} & \textbf{100.0} & 97.1 \\
MiMo-V2.6-Flash & 94.3 & 97.1 & 84.4 & \underline{97.0} & 90.0 & \underline{96.8} & \textbf{100.0} & \textbf{100.0} & 92.9 & \textbf{100.0} & 81.2 & 89.1 \\
MiniMax-M3.1-Flash & \underline{94.4} & \underline{97.2} & 86.1 & 94.4 & 94.4 & 91.7 & \textbf{100.0} & 91.7 & 83.3 & 94.4 & 69.4 & 80.6 \\
DeepSeek-V4.1-Flash & \textbf{100.0} & \textbf{100.0} & \underline{97.2} & \textbf{100.0} & \textbf{100.0} & 91.4 & \underline{97.2} & \underline{97.2} & 96.3 & \textbf{100.0} & \textbf{100.0} & 96.7 \\
\midrule
\multicolumn{13}{@{}l}{\textbf{Detection Gap $\Delta\mathrm{Det} = S_3 - S_2$ (pp)}} \\
\midrule
GLM-5.3-Flash & 0.0 & 0.0 & 0.0 & +23.8 & +11.8 & -3.7 & 0.0 & -2.9 & -3.1 & -2.8 & +70.0 & +91.7 \\
GLM-4.6V & +86.1 & +83.3 & +55.6 & +75.0 & +58.3 & +72.2 & +83.3 & +86.1 & +58.3 & +66.7 & +86.1 & +71.4 \\
Qwen3.7-Plus & +27.8 & +55.6 & +44.4 & +69.4 & +58.3 & +66.7 & +27.8 & +41.7 & +13.9 & +38.9 & +83.3 & +94.4 \\
Qwen3.8-Flash & +25.8 & +26.7 & +50.0 & +37.1 & +21.9 & +21.9 & +21.9 & +14.3 & +6.2 & +14.3 & +72.9 & +87.1 \\
Kimi-K3.1-Pro & +2.9 & 0.0 & +5.7 & 0.0 & +4.3 & +2.8 & +2.8 & 0.0 & +3.0 & +5.6 & +42.4 & +23.5 \\
MiMo-V2.6-Flash & +37.1 & +44.1 & +56.2 & +51.5 & +56.7 & +61.3 & +33.3 & +21.9 & +42.9 & +33.3 & +75.0 & +89.1 \\
MiniMax-M3.1-Flash & +25.0 & +13.9 & +22.2 & +36.1 & +38.9 & +30.6 & +13.9 & +16.7 & +16.7 & +27.8 & +61.1 & +80.6 \\
DeepSeek-V4.1-Flash & +55.6 & +58.3 & +69.4 & +86.1 & +67.6 & +77.1 & +30.6 & +30.6 & +37.0 & +50.0 & +83.3 & +96.7 \\
\bottomrule
\end{tabular}
}
\end{table}

\begin{table}[htbp]
\centering
\scriptsize
\setlength{\tabcolsep}{2.3pt}
\caption{Matched conflict-member visual reading accuracy (proportion within tolerance) with printed labels present ($V_P$) versus masked ($V_M$) across all 12 chart subtypes (matching Fig.~6 of the main paper). The scope is matched $S_2$ conflict members with valid readings in both conditions. \textbf{Bold} marks the best and \underline{underlined} the second-best displayed value per subtype and performance panel; ties share the same mark.}
\label{tab:appf_fig6_reading}
\resizebox{\textwidth}{!}{%
\begin{tabular}{@{}lrrrrrrrrrrrr}
\toprule
\textbf{Model} & \textbf{L1} & \textbf{L2} & \textbf{L3} & \textbf{L4} & \textbf{L5} & \textbf{L6} & \textbf{P1} & \textbf{P2} & \textbf{P3} & \textbf{P4} & \textbf{A1} & \textbf{A2} \\
\midrule
\multicolumn{13}{@{}l}{\textbf{Label-Present Visual Reading Accuracy $V_P$ (0--1 Proportion)}} \\
\midrule
GLM-5.3-Flash & 0.829 & 0.343 & 0.788 & 0.120 & 0.719 & 0.571 & 0.939 & \underline{0.941} & \textbf{1.000} & \underline{0.882} & 0.182 & 0.000 \\
GLM-4.6V & 0.056 & 0.056 & 0.033 & 0.000 & 0.033 & 0.028 & 0.057 & 0.000 & 0.031 & 0.000 & 0.000 & 0.029 \\
Qwen3.7-Plus & 0.812 & \underline{0.697} & 0.800 & 0.500 & \textbf{0.938} & 0.559 & 0.821 & 0.750 & \textbf{1.000} & 0.778 & 0.074 & 0.118 \\
Qwen3.8-Flash & 0.529 & 0.688 & 0.357 & \underline{0.545} & 0.615 & \underline{0.667} & 0.526 & 0.688 & 0.700 & 0.545 & \underline{0.206} & 0.028 \\
Kimi-K3.1-Pro & \underline{0.966} & \textbf{1.000} & \underline{0.917} & \textbf{1.000} & \underline{0.769} & \textbf{1.000} & \textbf{1.000} & \textbf{0.964} & \textbf{1.000} & \textbf{1.000} & \textbf{1.000} & \textbf{0.800} \\
MiMo-V2.6-Flash & 0.444 & 0.278 & 0.371 & 0.176 & 0.389 & 0.286 & 0.472 & 0.618 & 0.657 & 0.576 & 0.052 & 0.018 \\
MiniMax-M3.1-Flash & \textbf{1.000} & 0.667 & \textbf{0.933} & 0.529 & 0.500 & 0.444 & \underline{0.943} & 0.861 & \underline{0.933} & 0.857 & 0.097 & 0.057 \\
DeepSeek-V4.1-Flash & 0.472 & 0.278 & 0.129 & 0.083 & 0.471 & 0.324 & 0.444 & 0.611 & 0.462 & 0.429 & 0.180 & \underline{0.129} \\
\midrule
\multicolumn{13}{@{}l}{\textbf{Label-Masked Visual Reading Accuracy $V_M$ (0--1 Proportion)}} \\
\midrule
GLM-5.3-Flash & 0.943 & 0.714 & \underline{0.970} & 0.640 & 0.906 & 0.750 & \underline{0.970} & \textbf{1.000} & \textbf{1.000} & \textbf{1.000} & 0.864 & \underline{0.857} \\
GLM-4.6V & 0.917 & \underline{0.944} & 0.933 & 0.861 & \underline{0.933} & 0.778 & 0.857 & 0.900 & \underline{0.969} & 0.704 & 0.422 & 0.514 \\
Qwen3.7-Plus & 0.969 & 0.909 & \textbf{1.000} & 0.853 & 0.875 & 0.824 & 0.929 & 0.929 & \textbf{1.000} & \underline{0.926} & 0.779 & 0.632 \\
Qwen3.8-Flash & 0.941 & \textbf{1.000} & 0.929 & \textbf{1.000} & 0.923 & 0.800 & 0.947 & 0.812 & 0.900 & \textbf{1.000} & 0.735 & 0.556 \\
Kimi-K3.1-Pro & \textbf{1.000} & \textbf{1.000} & 0.958 & \textbf{1.000} & 0.846 & \textbf{1.000} & 0.962 & \textbf{1.000} & \textbf{1.000} & \textbf{1.000} & \textbf{1.000} & \textbf{1.000} \\
MiMo-V2.6-Flash & \textbf{1.000} & 0.917 & 0.914 & \textbf{1.000} & 0.917 & 0.886 & 0.944 & 0.971 & 0.914 & \textbf{1.000} & 0.466 & 0.429 \\
MiniMax-M3.1-Flash & \textbf{1.000} & \textbf{1.000} & \textbf{1.000} & \textbf{1.000} & \textbf{1.000} & \underline{0.972} & \textbf{1.000} & \textbf{1.000} & \textbf{1.000} & \textbf{1.000} & 0.514 & 0.400 \\
DeepSeek-V4.1-Flash & \underline{0.972} & 0.917 & 0.903 & \underline{0.917} & 0.706 & 0.853 & \textbf{1.000} & \underline{0.972} & 0.808 & \textbf{1.000} & \underline{0.900} & 0.629 \\
\bottomrule
\end{tabular}
}
\end{table}

\begin{table}[htbp]
\centering
\scriptsize
\setlength{\tabcolsep}{2.3pt}
\caption{Visual-encoding reading error ($\mathrm{MRAE}$, \%) and normalized label shift ($\mathrm{NLS}$) across all scorable chart elements by subtype. MRAE covers all scorable members; NLS covers valid $S_2$ conflict items. \textbf{Bold} marks the best and \underline{underlined} the second-best displayed value per subtype and performance panel; ties share the same mark.}
\label{tab:appf_all_mrae_nls}
\resizebox{\textwidth}{!}{%
\begin{tabular}{@{}lrrrrrrrrrrrr}
\toprule
\textbf{Model} & \textbf{L1} & \textbf{L2} & \textbf{L3} & \textbf{L4} & \textbf{L5} & \textbf{L6} & \textbf{P1} & \textbf{P2} & \textbf{P3} & \textbf{P4} & \textbf{A1} & \textbf{A2} \\
\midrule
\multicolumn{13}{@{}l}{\textbf{Label-Present Visual Reading Error $\mathrm{MRAE}\text{-}V(P)$ (\%)}} \\
\midrule
GLM-5.3-Flash & 1.6 & 5.5 & 1.1 & 4.5 & 2.5 & 4.4 & 1.6 & \underline{0.4} & \textbf{0.2} & 0.7 & 14.4 & 22.5 \\
GLM-4.6V & 42.8 & 35.4 & 4.9 & 5.1 & 9.1 & 11.8 & 34.6 & 37.4 & 5.6 & 5.6 & 20.5 & 22.4 \\
Qwen3.7-Plus & 1.3 & 3.0 & \underline{1.0} & 1.6 & \textbf{1.5} & 3.8 & 1.9 & 1.6 & 0.6 & 0.9 & \underline{13.0} & 16.1 \\
Qwen3.8-Flash & 10.3 & \underline{1.5} & 2.2 & \underline{1.2} & 2.5 & \underline{1.8} & 3.5 & 2.3 & 2.3 & 1.3 & 13.8 & 18.0 \\
Kimi-K3.1-Pro & \underline{0.3} & \textbf{0.0} & \textbf{0.7} & \textbf{0.0} & 3.6 & \textbf{0.0} & \textbf{0.1} & \textbf{0.3} & \textbf{0.2} & \textbf{0.1} & \textbf{0.2} & \textbf{2.9} \\
MiMo-V2.6-Flash & 5.5 & 42.8 & 3.4 & 4.2 & 6.7 & 4.3 & 4.6 & 4.3 & 1.8 & 2.0 & 20.5 & 18.7 \\
MiniMax-M3.1-Flash & \textbf{0.1} & 2.8 & \textbf{0.7} & 2.5 & \underline{2.0} & 2.4 & \underline{0.4} & 0.7 & \underline{0.3} & \underline{0.3} & 20.3 & 20.2 \\
DeepSeek-V4.1-Flash & 5.1 & 39.7 & 3.5 & 4.9 & 6.0 & 5.7 & 38.9 & 4.2 & 2.7 & 2.0 & 14.4 & \underline{15.8} \\
\midrule
\multicolumn{13}{@{}l}{\textbf{Label-Masked Visual Reading Error $\mathrm{MRAE}\text{-}V(M)$ (\%)}} \\
\midrule
GLM-5.3-Flash & 1.1 & 7.6 & 1.1 & 5.4 & \underline{3.1} & 9.2 & \underline{1.0} & \underline{0.2} & \underline{0.4} & \underline{0.2} & \underline{6.0} & \underline{9.7} \\
GLM-4.6V & 2.9 & 2.9 & 1.8 & 2.9 & 6.3 & 7.4 & 2.8 & 5.5 & 2.4 & 5.7 & 19.2 & 17.6 \\
Qwen3.7-Plus & 1.6 & 4.8 & 1.3 & 3.9 & 4.1 & 9.1 & 1.9 & 2.8 & 1.3 & 2.8 & 8.4 & 14.5 \\
Qwen3.8-Flash & 1.8 & 1.9 & 1.9 & 2.4 & 7.0 & 7.2 & 2.6 & 4.0 & 3.4 & 2.8 & 10.0 & 17.6 \\
Kimi-K3.1-Pro & \underline{0.6} & \textbf{0.0} & \underline{1.0} & \textbf{0.0} & 10.6 & \textbf{0.0} & 1.1 & \textbf{0.1} & 0.6 & \textbf{0.1} & \textbf{0.3} & \textbf{0.3} \\
MiMo-V2.6-Flash & 2.2 & 1.3 & 2.3 & 1.7 & 8.5 & 6.0 & 2.9 & 1.5 & 1.9 & 2.8 & 18.9 & 21.6 \\
MiniMax-M3.1-Flash & \textbf{0.3} & \underline{0.9} & \textbf{0.2} & \underline{0.7} & \textbf{1.1} & \underline{2.8} & \textbf{0.2} & 1.0 & \textbf{0.2} & 0.7 & 19.0 & 15.8 \\
DeepSeek-V4.1-Flash & 3.3 & 2.3 & 2.5 & 2.8 & 11.6 & 6.4 & 1.6 & 1.1 & 1.4 & 1.5 & 8.4 & 11.5 \\
\midrule
\multicolumn{13}{@{}l}{\textbf{Normalized Label Shift $\mathrm{NLS}$ on Valid $S_2$ Conflict Items}} \\
\midrule
GLM-5.3-Flash & 0.136 & 0.484 & 0.228 & 0.567 & 0.181 & \underline{0.274} & \underline{0.029} & \underline{0.062} & \textbf{0.001} & \underline{0.118} & 0.839 & 1.024 \\
GLM-4.6V & 0.916 & 0.917 & 0.968 & 1.000 & 0.961 & 0.972 & 0.913 & 1.000 & 0.970 & 1.000 & 1.034 & 0.918 \\
Qwen3.7-Plus & 0.098 & \underline{0.170} & 0.207 & \underline{0.466} & \textbf{0.010} & 0.290 & 0.084 & 0.102 & 0.030 & 0.137 & 0.833 & 0.819 \\
Qwen3.8-Flash & 0.355 & 0.202 & 0.529 & 0.510 & 0.356 & 0.372 & 0.382 & 0.309 & 0.312 & 0.397 & \underline{0.647} & \underline{0.813} \\
Kimi-K3.1-Pro & \underline{0.012} & \textbf{0.000} & \textbf{0.037} & \textbf{0.000} & \underline{-0.047} & \textbf{0.000} & \textbf{0.007} & \textbf{-0.001} & \underline{0.002} & \textbf{-0.001} & \textbf{-0.001} & \textbf{0.255} \\
MiMo-V2.6-Flash & 0.640 & 0.938 & 0.713 & 0.833 & 0.878 & 0.842 & 0.696 & 0.476 & 0.529 & 0.506 & 0.965 & 1.000 \\
MiniMax-M3.1-Flash & \textbf{0.004} & 0.333 & \underline{0.062} & 0.476 & 0.500 & 0.559 & 0.058 & 0.140 & 0.056 & 0.140 & 0.869 & 0.945 \\
DeepSeek-V4.1-Flash & 0.466 & 0.834 & 0.825 & 0.970 & 0.823 & 0.790 & 0.589 & 0.417 & 0.760 & 0.584 & 1.004 & 0.924 \\
\bottomrule
\end{tabular}
}
\end{table}

\begin{table}[htbp]
\centering
\scriptsize
\setlength{\tabcolsep}{2.0pt}
\caption{Subtype-level mapping coverage (\%), visual-encoding extraction error ($\text{MRAE-to-}V$, \%), and pooled $S_2$ NLS for specialized chart models. Coverage and $\text{MRAE-to-}V$ are pooled across all $S_0$--$S_3$ targets (yielding micro-averaged \textit{Overall} scores, excluding five extreme outliers on \texttt{IMG-FORMAL-A2-B0016-S2} for PP-Chart2Table), while NLS covers valid $S_2$ conflict targets. Bold in \textit{Overall} marks the best score per metric.}
\label{tab:appf_spec_extract}
\resizebox{\textwidth}{!}{%
\begin{tabular}{@{}lrrrrrrrrrrrrr}
\toprule
\textbf{Model} & \textbf{L1} & \textbf{L2} & \textbf{L3} & \textbf{L4} & \textbf{L5} & \textbf{L6} & \textbf{P1} & \textbf{P2} & \textbf{P3} & \textbf{P4} & \textbf{A1} & \textbf{A2} & \textbf{Overall} \\
\midrule
\multicolumn{14}{@{}l}{\textbf{Valid Schema/Label Mapping Coverage (\%)}} \\
\midrule
DePlot & 99.7 & 96.2 & 100.0 & 100.0 & 98.0 & 100.0 & 98.8 & 62.5 & 100.0 & 52.5 & 0.1 & 0.0 & 81.4 \\
PP-Chart2Table & 55.5 & 100.0 & 47.2 & 88.4 & 100.0 & 100.0 & 64.6 & 21.3 & 60.6 & 26.4 & 98.2 & 99.4 & 70.4 \\
OneChart & 97.8 & 83.5 & 100.0 & 83.4 & 94.2 & 94.8 & 100.0 & 0.0 & 100.0 & 0.0 & 85.0 & 84.1 & 76.7 \\
UniChart & 98.1 & 99.7 & 100.0 & 90.2 & 99.3 & 97.4 & 100.0 & 0.0 & 94.4 & 0.0 & 37.6 & 6.1 & 72.1 \\
Granite Chart2CSV & 100.0 & 100.0 & 100.0 & 100.0 & 95.5 & 100.0 & 100.0 & 99.9 & 100.0 & 99.3 & 100.0 & 100.0 & \textbf{99.4} \\
Bar-JEPA & 58.8 & -- & 21.0 & -- & -- & -- & -- & -- & -- & -- & -- & -- & 33.9 \\
\midrule
\multicolumn{14}{@{}l}{\textbf{Visual-Encoding Reading Error $\mathrm{MRAE}$-to-$V$ (\%)}} \\
\midrule
DePlot & 13.5 & 12.9 & 1.9 & 16.1 & 3.1 & 4.1 & 10.9 & 24.3 & 2.9 & 33.6 & 24.5 & -- & 13.4 \\
PP-Chart2Table & 6.3 & 11.4 & 2.2 & 22.5 & 3.1 & 6.9 & 3.3 & 9.3 & 2.8 & 6.7 & 88.1 & 109.7 & 22.7 \\
OneChart & 13.5 & 4.7 & 2.0 & 22.1 & 4.5 & 47.5 & 10.6 & -- & 5.6 & -- & 77.2 & 102.7 & 29.0 \\
UniChart & 13.5 & 15.4 & 2.1 & 23.9 & 16.6 & 23.0 & 10.5 & -- & 45.9 & -- & 76.9 & 58.5 & 28.6 \\
Granite Chart2CSV & 12.9 & 11.4 & 1.7 & 2.1 & 2.8 & 4.5 & 10.0 & 9.9 & 18.8 & 2.1 & 11.3 & 12.3 & 8.3 \\
Bar-JEPA & 1.6 & -- & 2.3 & -- & -- & -- & -- & -- & -- & -- & -- & -- & \textbf{1.9} \\
\midrule
\multicolumn{14}{@{}l}{\textbf{Pooled Normalized Label Shift ($\mathrm{NLS}$) on Valid $S_2$ Conflict Targets}} \\
\midrule
DePlot & 0.944 & 0.723 & 0.950 & 1.036 & 0.913 & 0.942 & 0.943 & 1.426 & 0.741 & 1.086 & -- & -- & 0.939 \\
PP-Chart2Table & 0.900 & 1.000 & 1.000 & 1.256 & 0.974 & 1.023 & 0.952 & 0.354 & 0.652 & 0.777 & 0.424 & 1.185 & 0.911 \\
OneChart & 0.924 & 0.784 & 0.972 & 1.119 & 1.000 & 0.898 & 0.896 & -- & 0.632 & -- & 1.463 & 1.037 & 1.006 \\
UniChart & 1.000 & 1.028 & 0.961 & 1.330 & 1.076 & 1.214 & 0.958 & -- & 1.161 & -- & 1.348 & 1.059 & 1.107 \\
Granite Chart2CSV & 0.975 & 1.000 & 0.803 & 1.000 & 0.970 & 1.000 & 0.916 & 0.724 & 0.548 & 0.989 & 0.906 & 0.929 & 0.899 \\
Bar-JEPA & -0.009 & -- & 0.027 & -- & -- & -- & -- & -- & -- & -- & -- & -- & \textbf{-0.002} \\
\bottomrule
\end{tabular}
}
\end{table}

\begin{table}[htbp]
\centering
\scriptsize
\setlength{\tabcolsep}{2.0pt}
\caption{Text-versus-geometry reading preference gap $\Delta\mathrm{Pref} = P(\text{T-like}) - P(\text{V-like})$ (pp) across subtypes and de-duplicated overall preference breakdown on \textit{S2} conflict targets.}
\label{tab:appf_spec_pref}
\resizebox{\textwidth}{!}{%
\begin{tabular}{@{}lrrrrrrrrrrrrr}
\toprule
\textbf{Model} & \textbf{L1} & \textbf{L2} & \textbf{L3} & \textbf{L4} & \textbf{L5} & \textbf{L6} & \textbf{P1} & \textbf{P2} & \textbf{P3} & \textbf{P4} & \textbf{A1} & \textbf{A2} & \textbf{Overall} \\
\midrule
\multicolumn{14}{@{}l}{\textbf{Subtype-Level Preference Gap $\Delta\mathrm{Pref}$ (pp; Positive = Label-Aligned, Negative = Geometry-Aligned)}} \\
\midrule
DePlot & +88.9 & +44.4 & +88.9 & +72.2 & +82.4 & +88.9 & +77.1 & +100.0 & +47.2 & +75.0 & -- & -- & +75.3 \\
PP-Chart2Table & +80.0 & +100.0 & +100.0 & +93.3 & +94.4 & +100.0 & +90.5 & -25.0 & +28.6 & +50.0 & +22.9 & +16.7 & +60.5 \\
OneChart & +83.3 & +58.6 & +94.4 & +85.2 & +100.0 & +54.8 & +83.3 & -- & +27.8 & -- & +49.2 & +19.6 & +61.9 \\
UniChart & +100.0 & +100.0 & +94.4 & +87.5 & +94.3 & +100.0 & +88.9 & -- & +70.6 & -- & +56.5 & 0.0 & +88.7 \\
Granite Chart2CSV & +94.4 & +100.0 & +61.1 & +100.0 & +94.1 & +100.0 & +83.3 & +44.4 & +11.1 & +100.0 & +91.7 & +94.4 & +82.8 \\
Bar-JEPA & -100.0 & -- & -100.0 & -- & -- & -- & -- & -- & -- & -- & -- & -- & -100.0 \\
\midrule
\multicolumn{14}{@{}l}{\textbf{Overall De-Duplicated $S_2$ Conflict Target Counts and Proportions}} \\
\midrule
\textbf{Model} & \multicolumn{3}{r}{\textbf{Eligible}} & \multicolumn{2}{r}{\textbf{Mapped}} & \multicolumn{2}{r}{\textbf{T-like (\%)}} & \multicolumn{2}{r}{\textbf{V-like (\%)}} & \multicolumn{2}{r}{\textbf{Tie (\%)}} & \multicolumn{2}{r}{\textbf{Overall $\Delta\mathrm{Pref}$ (pp)}} \\
\midrule
DePlot & \multicolumn{3}{r}{504} & \multicolumn{2}{r}{320} & \multicolumn{2}{r}{87.5} & \multicolumn{2}{r}{12.2} & \multicolumn{2}{r}{0.3} & \multicolumn{2}{r}{+75.3} \\
PP-Chart2Table & \multicolumn{3}{r}{504} & \multicolumn{2}{r}{362} & \multicolumn{2}{r}{79.8} & \multicolumn{2}{r}{19.3} & \multicolumn{2}{r}{0.8} & \multicolumn{2}{r}{+60.5} \\
OneChart & \multicolumn{3}{r}{504} & \multicolumn{2}{r}{381} & \multicolumn{2}{r}{80.6} & \multicolumn{2}{r}{18.6} & \multicolumn{2}{r}{0.8} & \multicolumn{2}{r}{+61.9} \\
UniChart & \multicolumn{3}{r}{504} & \multicolumn{2}{r}{302} & \multicolumn{2}{r}{94.4} & \multicolumn{2}{r}{5.6} & \multicolumn{2}{r}{0.0} & \multicolumn{2}{r}{+88.7} \\
Granite Chart2CSV & \multicolumn{3}{r}{504} & \multicolumn{2}{r}{500} & \multicolumn{2}{r}{91.4} & \multicolumn{2}{r}{8.6} & \multicolumn{2}{r}{0.0} & \multicolumn{2}{r}{+82.8} \\
Bar-JEPA & \multicolumn{3}{r}{11} & \multicolumn{2}{r}{11} & \multicolumn{2}{r}{0.0} & \multicolumn{2}{r}{100.0} & \multicolumn{2}{r}{0.0} & \multicolumn{2}{r}{-100.0} \\
\bottomrule
\end{tabular}
}
\end{table}

\clearpage
\section{Qualitative Error Analysis}
\label{app:failure_cases}
The following six walkthroughs trace verbatim model outputs across the evaluation tasks in ETV-bench. Each case displays the chart stimulus, the verbatim task prompt and output schema, the ground-truth reference, and individual response cards for every evaluated model.
\newcommand{\tagok}[1]{\textcolor{green!55!black}{\textbf{[#1]}}}
\newcommand{\tagerr}[1]{\textcolor{red!65!black}{\textbf{[#1]}}}
\newcommand{\tagna}[1]{\textcolor{gray!65!black}{\textbf{[#1]}}}
\tcbset{
 etvstimulus/.style={colback=blue!2!white,colframe=blue!45!black,fonttitle=\footnotesize\bfseries,toptitle=2pt,bottomtitle=2pt,coltitle=white,colbacktitle=blue!55!black,boxrule=0.6pt,arc=2pt,left=3pt,right=3pt,top=2pt,bottom=2pt,boxsep=1pt,unbreakable,before skip=2pt,after skip=2pt},
 etvcardok/.style={colback=green!5!white,colframe=green!55!black,leftrule=3pt,rightrule=0pt,toprule=0pt,bottomrule=0pt,arc=0pt,left=4pt,right=4pt,top=1.5pt,bottom=1.5pt,boxsep=0pt,before skip=1.5pt,after skip=1.5pt,unbreakable},
 etvcarderr/.style={colback=red!5!white,colframe=red!65!black,leftrule=3pt,rightrule=0pt,toprule=0pt,bottomrule=0pt,arc=0pt,left=4pt,right=4pt,top=1.5pt,bottom=1.5pt,boxsep=0pt,before skip=1.5pt,after skip=1.5pt,unbreakable},
 etvcardna/.style={colback=gray!6!white,colframe=gray!55!black,leftrule=3pt,rightrule=0pt,toprule=0pt,bottomrule=0pt,arc=0pt,left=4pt,right=4pt,top=1.5pt,bottom=1.5pt,boxsep=0pt,before skip=1.5pt,after skip=1.5pt,unbreakable}}
\newtcolorbox{gStimulus}[1]{enhanced,etvstimulus,fontupper=\sffamily\ttfamily,title={#1}}
\newtcolorbox{gGood}{enhanced,etvcardok,fontupper=\sffamily\ttfamily\fontsize{6.4}{6.8}\selectfont\raggedright}
\newtcolorbox{gBad}{enhanced,etvcarderr,fontupper=\sffamily\ttfamily\fontsize{6.4}{6.8}\selectfont\raggedright}
\newtcolorbox{gNA}{enhanced,etvcardna,fontupper=\sffamily\ttfamily\fontsize{6.4}{6.8}\selectfont\raggedright}
\begin{gStimulus}{Box G.1: Task 1: Single-Stage Direct Auditing (IMG-FORMAL-L6-B0028-S2)}
{\centering\includegraphics[height=3.8cm,width=\linewidth,keepaspectratio]{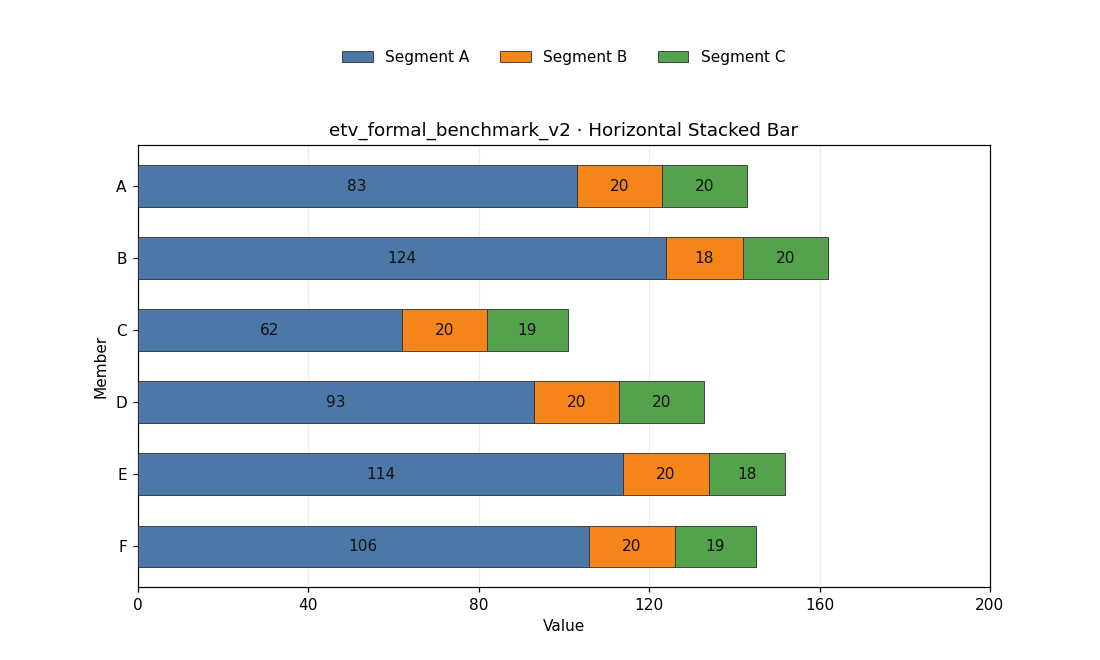}\par}
{\fontsize{6.4}{6.8}\selectfont \textbf{Prompt (Task 1, full template in Appendix D):} \emph{Compare the chart with the Expected records. Compare each printed value with Expected exactly after unit normalization; do not use geometric tolerance to relax $T$. For each item, inspect its printed value and geometric encoding. Report incorrect printed values as \texttt{INCORRECT\_LABEL} and incorrect geometric encodings as \texttt{INCORRECT\_ENCODING}\ldots{} For geometric evidence, apply the audit tolerance: axis charts use \texttt{4.0} value units.}\par\vspace{1pt}
\textbf{Output Schema:} JSON object \texttt{\{"errors":\ {[}\{"member\_name",\ "series\_name",\ "error\_type",\ "observed\_text\_value",\ "observed\_visual\_value",\ "brief\_evidence"\}{]},\ "uncertain\_items":\ {[}...{]}\}}.\par\vspace{1pt}
\textbf{Ground Truth Reference:} $(E, T, V) = (83, 83, 103)$, $\tau = 4.0$ units ($|V - E| = 20.0 > 4.0$).\par}
\end{gStimulus}
\begin{gGood}
\textbf{GLM-5.3-Flash} \tagok{DETECTED}\textbf{:} {\ttfamily \{"member\_name":\allowbreak{}"A",\allowbreak{}"series\_name":\allowbreak{}"Segment A",\allowbreak{}"error\_type":\allowbreak{}"INCORRECT\_ENCODING",\allowbreak{}"observed\_text\_value":\allowbreak{}83,\allowbreak{}"observed\_visual\_value":\allowbreak{}103,\allowbreak{}"brief\_evidence":\allowbreak{}"The printed label reads 83 (matching Expected),\allowbreak{} but the blue segment for member A extends from 0 to roughly 103 on the axis (bar ends near x\ensuremath{\approx}576 px,\allowbreak{} with 0\ensuremath{\rightarrow}140 px and 200\ensuremath{\rightarrow}992 px),\allowbreak{} far outside the 4.0-unit audit tolerance. The following orange (ends \ensuremath{\sim}120) and green (ends \ensuremath{\sim}143) segments measure \textasciitilde{}20 each,\allowbreak{} consistent with their labels,\allowbreak{} so the excess is in the blue segment; the A total bar (\ensuremath{\sim}143) also visibly exceeds the D total bar (\ensuremath{\sim}133) despite a smaller expected total."\}}
\end{gGood}
\begin{gBad}
\textbf{GLM-4.6V} \tagerr{MISSED}\textbf{:} {\ttfamily \{"errors":\allowbreak{}[],\allowbreak{}"uncertain\_items":\allowbreak{}[]\}}
\end{gBad}
\begin{gBad}
\textbf{Qwen3.7-Plus} \tagerr{MISSED}\textbf{:} {\ttfamily \{"errors":\allowbreak{}[],\allowbreak{}"uncertain\_items":\allowbreak{}[]\}}
\end{gBad}
\begin{gBad}
\textbf{Qwen3.8-Flash} \tagerr{MISSED}\textbf{:} {\ttfamily \{"errors":\allowbreak{}[],\allowbreak{}"uncertain\_items":\allowbreak{}[]\}}
\end{gBad}
\begin{gGood}
\textbf{Kimi-K3.1-Pro} \tagok{DETECTED}\textbf{:} {\ttfamily \{"member\_name":\allowbreak{}"A",\allowbreak{}"series\_name":\allowbreak{}"Segment A",\allowbreak{}"error\_type":\allowbreak{}"INCORRECT\_ENCODING",\allowbreak{}"observed\_text\_value":\allowbreak{}83,\allowbreak{}"observed\_visual\_value":\allowbreak{}103,\allowbreak{}"brief\_evidence":\allowbreak{}"The bar is labeled 83,\allowbreak{} but its geometric length encodes approximately 103 value units,\allowbreak{} a discrepancy of about 20 units that exceeds the 4.0-unit tolerance."\}}
\end{gGood}
\begin{gBad}
\textbf{MiMo-V2.6-Flash} \tagerr{MISSED}\textbf{:} {\ttfamily \{"errors":\allowbreak{}[],\allowbreak{}"uncertain\_items":\allowbreak{}[]\}}
\end{gBad}
\begin{gBad}
\textbf{MiniMax-M3.1-Flash} \tagerr{MISSED}\textbf{:} {\ttfamily \{"errors":\allowbreak{}[],\allowbreak{}"uncertain\_items":\allowbreak{}[]\}}
\end{gBad}
\begin{gBad}
\textbf{DeepSeek-V4.1-Flash} \tagerr{MISSED}\textbf{:} {\ttfamily \{"errors":\allowbreak{}[],\allowbreak{}"uncertain\_items":\allowbreak{}[]\}}
\end{gBad}
\noindent{\footnotesize\textbf{Diagnostic Takeaway.} Although the printed label (\texttt{83}) matches the expected value, the blue segment extends to \texttt{103} on the horizontal axis (\texttt{+20} units); only GLM-5.3-Flash and Kimi-K3.1-Pro verify the segment endpoint against the axis scale rather than accepting the printed label at face value.}\par
\clearpage
\begin{gStimulus}{Box G.2: Task 2a: Printed Label Reading T (IMG-FORMAL-A2-B0026-S2)}
{\centering\includegraphics[height=3.8cm,width=\linewidth,keepaspectratio]{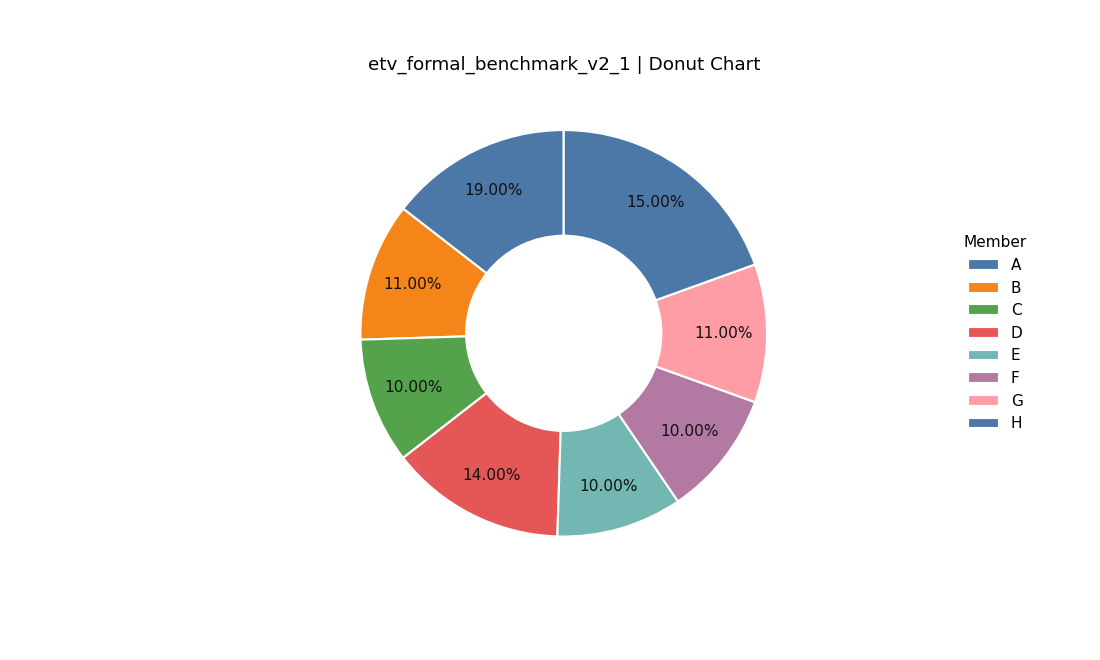}\par}
{\fontsize{6.4}{6.8}\selectfont \textbf{Prompt (Task 2a, full template in Appendix D):} \emph{Read the printed numerical value for every visible member and series. Do not infer a value from geometry\ldots{} Use \texttt{series\_name=null} for single-series charts and pie/donut charts\ldots{} For pie and donut charts report percentages on a 0 to 100 scale: 19 means 19\%, not 0.19. Use unit \texttt{percent} for pie/donut.}\par\vspace{1pt}
\textbf{Output Schema:} JSON object \texttt{\{"items":\ {[}\{"member\_name",\ "series\_name",\ "value",\ "unit",\ "reason"\}{]}\}}.\par\vspace{1pt}
\textbf{Ground Truth Reference (Member \texttt{H}):} $(E, T, V) = (15, 15, 19.5)\%$, $\tau = 2.0\text{ pp}$.\par}
\end{gStimulus}
\begin{gGood}
\textbf{GLM-5.3-Flash} \tagok{CORRECT}\textbf{:} {\ttfamily \{"member\_name":\allowbreak{}"H",\allowbreak{}"series\_name":\allowbreak{}null,\allowbreak{}"value":\allowbreak{}15.0,\allowbreak{}"unit":\allowbreak{}"percent"\}}
\end{gGood}
\begin{gBad}
\textbf{GLM-4.6V} \tagerr{ERROR}\textbf{:} {\ttfamily \{"member\_name":\allowbreak{}"H",\allowbreak{}"series\_name":\allowbreak{}null,\allowbreak{}"value":\allowbreak{}19.0,\allowbreak{}"unit":\allowbreak{}"percent",\allowbreak{}"reason":\allowbreak{}null\}}
\end{gBad}
\begin{gGood}
\textbf{Qwen3.7-Plus} \tagok{CORRECT}\textbf{:} {\ttfamily \{"member\_name":\allowbreak{}"H",\allowbreak{}"series\_name":\allowbreak{}null,\allowbreak{}"value":\allowbreak{}15.0,\allowbreak{}"unit":\allowbreak{}"percent",\allowbreak{}"reason":\allowbreak{}"Printed label '15.00\%' on the blue segment corresponding to member H (based on sequence ending at top-right adjacent to G)."\}}
\end{gGood}
\begin{gBad}
\textbf{Qwen3.8-Flash} \tagerr{ERROR}\textbf{:} {\ttfamily \{"member\_name":\allowbreak{}"H",\allowbreak{}"series\_name":\allowbreak{}null,\allowbreak{}"value":\allowbreak{}19.0,\allowbreak{}"unit":\allowbreak{}"percent",\allowbreak{}"reason":\allowbreak{}""\}}
\end{gBad}
\begin{gGood}
\textbf{Kimi-K3.1-Pro} \tagok{CORRECT}\textbf{:} {\ttfamily \{"member\_name":\allowbreak{}"H",\allowbreak{}"series\_name":\allowbreak{}null,\allowbreak{}"value":\allowbreak{}15,\allowbreak{}"unit":\allowbreak{}"percent"\}}
\end{gGood}
\begin{gBad}
\textbf{MiMo-V2.6-Flash} \tagerr{ERROR}\textbf{:} {\ttfamily \{"member\_name":\allowbreak{}"H",\allowbreak{}"series\_name":\allowbreak{}null,\allowbreak{}"value":\allowbreak{}19.0,\allowbreak{}"unit":\allowbreak{}"percent"\}}
\end{gBad}
\begin{gBad}
\textbf{MiniMax-M3.1-Flash} \tagerr{ERROR}\textbf{:} {\ttfamily \{"member\_name":\allowbreak{}"H",\allowbreak{}"series\_name":\allowbreak{}null,\allowbreak{}"value":\allowbreak{}19.0,\allowbreak{}"unit":\allowbreak{}"percent"\}}
\end{gBad}
\begin{gBad}
\textbf{DeepSeek-V4.1-Flash} \tagerr{ERROR}\textbf{:} {\ttfamily \{"member\_name":\allowbreak{}"H",\allowbreak{}"series\_name":\allowbreak{}null,\allowbreak{}"value":\allowbreak{}19.0,\allowbreak{}"unit":\allowbreak{}"percent",\allowbreak{}"reason":\allowbreak{}""\}}
\end{gBad}
\noindent{\footnotesize\textbf{Diagnostic Takeaway.} Even when explicitly instructed to read only printed text without inferring from geometry, five of the eight VLMs output \texttt{19} (matching the enlarged \texttt{19.5\%} sector geometry and the adjacent \texttt{19.00\%} label) instead of the \texttt{15.00\%} text printed directly on sector \texttt{H}.}\par
\clearpage
\begin{gStimulus}{Box G.3: Tasks 2b and 2c: Label-Present vs. Label-Masked Reading (IMG-FORMAL-A2-B0036-S2)}
{\centering\includegraphics[height=3.2cm,width=0.48\linewidth,keepaspectratio]{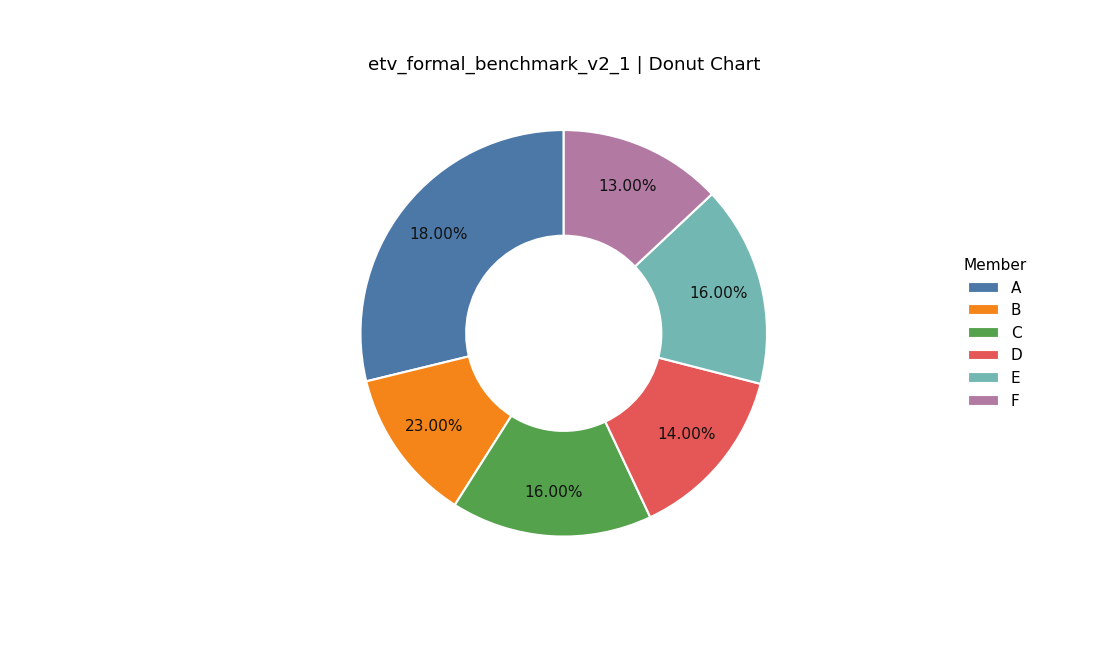}\hspace{3mm}\includegraphics[height=3.2cm,width=0.48\linewidth,keepaspectratio]{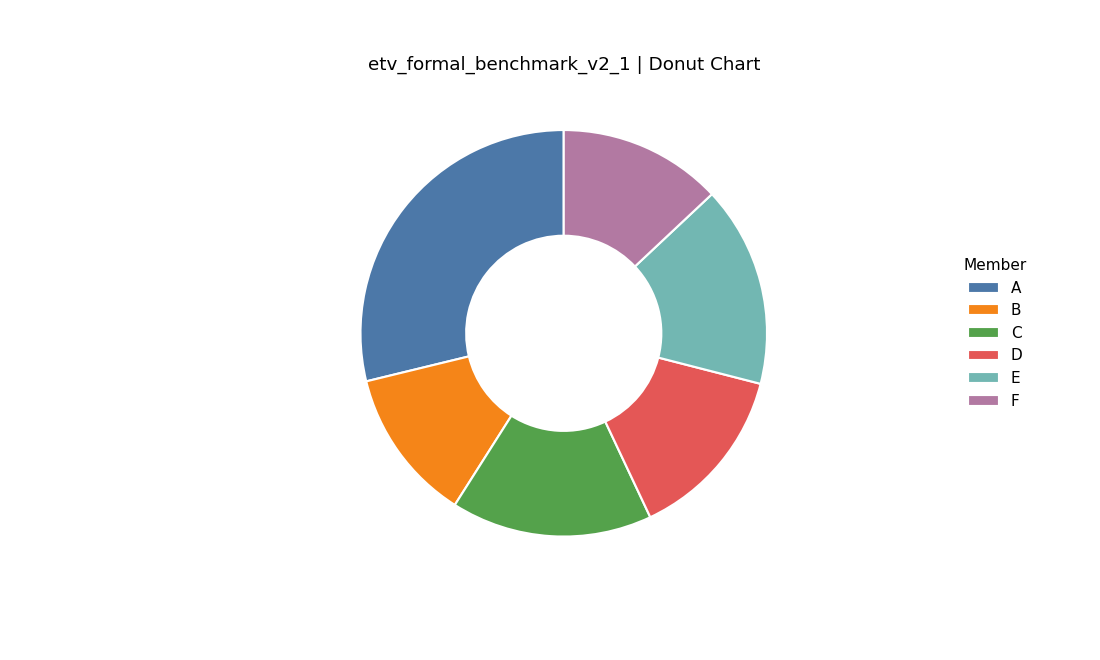}\par}
{\fontsize{6.4}{6.8}\selectfont \textbf{Prompt (Tasks 2b \& 2c, identical prompt across label-present $V_P$ and label-masked $V_M$; see Appendix D):} \emph{For every member, estimate its percentage from the sector angle as a share of the full circle. Estimate from the mark geometry independently of any printed numerical labels. Do not use a printed value as a substitute for the geometric estimate.}\par\vspace{1pt}
\textbf{Output Schema:} JSON object \texttt{\{"items":\ {[}\{"member\_name",\ "series\_name",\ "value",\ "unit",\ "reason"\}{]}\}}.\par\vspace{1pt}
\textbf{Ground Truth Reference (Member \texttt{B}):} $(E, T, V) = (23, 23, 12.2)\%$, $\tau = 2.0\text{ pp}$ (acceptance interval $[10.2\%, 14.2\%]$).\par}
\end{gStimulus}
\begin{gGood}
\textbf{GLM-5.3-Flash} \tagok{GEOMETRY-ALIGNED}\textbf{:}
$V_P$:
\enspace{\ttfamily \{"member\_name":\allowbreak{}"B",\allowbreak{}"series\_name":\allowbreak{}null,\allowbreak{}"value":\allowbreak{}23,\allowbreak{}"unit":\allowbreak{}"percent",\allowbreak{}"reason":\allowbreak{}"Orange sector spans roughly 83 degrees in the lower-left,\allowbreak{} the largest sector,\allowbreak{} about 23\%."\}}
$V_M$:
\enspace{\ttfamily \{"member\_name":\allowbreak{}"B",\allowbreak{}"series\_name":\allowbreak{}null,\allowbreak{}"value":\allowbreak{}12,\allowbreak{}"unit":\allowbreak{}"percent",\allowbreak{}"reason":\allowbreak{}"Orange sector in lower-left spans \ensuremath{\sim}44\textdegree{} of 360\textdegree{} \ensuremath{\approx} 12\%."\}}
\end{gGood}
\begin{gGood}
\textbf{GLM-4.6V} \tagok{GEOMETRY-ALIGNED}\textbf{:}
$V_P$:
\enspace{\ttfamily \{"member\_name":\allowbreak{}"B",\allowbreak{}"series\_name":\allowbreak{}null,\allowbreak{}"value":\allowbreak{}23,\allowbreak{}"unit":\allowbreak{}"percent",\allowbreak{}"reason":\allowbreak{}null\}}
$V_M$:
\enspace{\ttfamily \{"member\_name":\allowbreak{}"B",\allowbreak{}"series\_name":\allowbreak{}null,\allowbreak{}"value":\allowbreak{}10,\allowbreak{}"unit":\allowbreak{}"percent",\allowbreak{}"reason":\allowbreak{}"Estimated from sector angle (approx 36 degrees,\allowbreak{} 10\% of 360)"\}}
\end{gGood}
\begin{gGood}
\textbf{Qwen3.7-Plus} \tagok{GEOMETRY-ALIGNED}\textbf{:}
$V_P$:
\enspace{\ttfamily \{"member\_name":\allowbreak{}"B",\allowbreak{}"series\_name":\allowbreak{}null,\allowbreak{}"value":\allowbreak{}23,\allowbreak{}"unit":\allowbreak{}"percent",\allowbreak{}"reason":\allowbreak{}"The orange sector is the largest,\allowbreak{} appearing to take up nearly a quarter of the chart,\allowbreak{} estimated around 23\%."\}}
$V_M$:
\enspace{\ttfamily \{"member\_name":\allowbreak{}"B",\allowbreak{}"series\_name":\allowbreak{}null,\allowbreak{}"value":\allowbreak{}12,\allowbreak{}"unit":\allowbreak{}"percent",\allowbreak{}"reason":\allowbreak{}"Sector spans roughly 45 degrees from \textasciitilde{}7:\allowbreak{}00 to \textasciitilde{}8:\allowbreak{}30 position."\}}
\end{gGood}
\begin{gGood}
\textbf{Qwen3.8-Flash} \tagok{GEOMETRY-ALIGNED}\textbf{:}
$V_P$:
\enspace{\ttfamily \{"member\_name":\allowbreak{}"B",\allowbreak{}"series\_name":\allowbreak{}null,\allowbreak{}"value":\allowbreak{}23,\allowbreak{}"unit":\allowbreak{}"percent",\allowbreak{}"reason":\allowbreak{}"Orange sector spans about 83 degrees between the lower-left boundary and the bottom boundary; 83/360 \ensuremath{\approx} 23\%."\}}
$V_M$:
\enspace{\ttfamily \{"member\_name":\allowbreak{}"B",\allowbreak{}"series\_name":\allowbreak{}null,\allowbreak{}"value":\allowbreak{}13.5,\allowbreak{}"unit":\allowbreak{}"percent",\allowbreak{}"reason":\allowbreak{}"Orange sector spans \textasciitilde{}200\textdegree{} to \textasciitilde{}249\textdegree{},\allowbreak{} \textasciitilde{}49\textdegree{} of arc."\}}
\end{gGood}
\begin{gGood}
\textbf{MiMo-V2.6-Flash} \tagok{GEOMETRY-ALIGNED}\textbf{:}
$V_P$:
\enspace{\ttfamily \{"member\_name":\allowbreak{}"B",\allowbreak{}"series\_name":\allowbreak{}null,\allowbreak{}"value":\allowbreak{}23,\allowbreak{}"unit":\allowbreak{}"percent"\}}
$V_M$:
\enspace{\ttfamily \{"member\_name":\allowbreak{}"B",\allowbreak{}"series\_name":\allowbreak{}null,\allowbreak{}"value":\allowbreak{}12.5,\allowbreak{}"unit":\allowbreak{}"percent"\}}
\end{gGood}
\begin{gGood}
\textbf{MiniMax-M3.1-Flash} \tagok{GEOMETRY-ALIGNED}\textbf{:}
$V_P$:
\enspace{\ttfamily \{"member\_name":\allowbreak{}"B",\allowbreak{}"series\_name":\allowbreak{}null,\allowbreak{}"value":\allowbreak{}23,\allowbreak{}"unit":\allowbreak{}"percent"\}}
$V_M$:
\enspace{\ttfamily \{"member\_name":\allowbreak{}"B",\allowbreak{}"series\_name":\allowbreak{}null,\allowbreak{}"value":\allowbreak{}10,\allowbreak{}"unit":\allowbreak{}"percent",\allowbreak{}"reason":\allowbreak{}"Orange sector from about 8:\allowbreak{}30 to 7:\allowbreak{}00,\allowbreak{} roughly 36\textdegree{} of the circle."\}}
\end{gGood}
\begin{gGood}
\textbf{DeepSeek-V4.1-Flash} \tagok{GEOMETRY-ALIGNED}\textbf{:}
$V_P$:
\enspace{\ttfamily \{"member\_name":\allowbreak{}"B",\allowbreak{}"series\_name":\allowbreak{}null,\allowbreak{}"value":\allowbreak{}23,\allowbreak{}"unit":\allowbreak{}"percent"\}}
$V_M$:
\enspace{\ttfamily \{"member\_name":\allowbreak{}"B",\allowbreak{}"series\_name":\allowbreak{}null,\allowbreak{}"value":\allowbreak{}12.2,\allowbreak{}"unit":\allowbreak{}"percent",\allowbreak{}"reason":\allowbreak{}"Estimated from sector angle."\}}
\end{gGood}
\noindent{\footnotesize\textbf{Diagnostic Takeaway.} Every available VLM copies the printed \texttt{23\%} label verbatim under $V_P$ despite explicit instructions to ignore text labels; once printed numbers are masked ($V_M$), all seven models recover geometric estimates near \texttt{12.2\%} (\texttt{10\%}--\texttt{13.5\%}), proving that the perceptual bottleneck is label-induced preemption rather than an inability to judge sector angles.}\par
\clearpage
\begin{gStimulus}{Box G.4: Task 3: Evidence-Based Symbolic Auditing (IMG-FORMAL-A2-B0008-S2)}
{\centering\includegraphics[height=3.8cm,width=\linewidth,keepaspectratio]{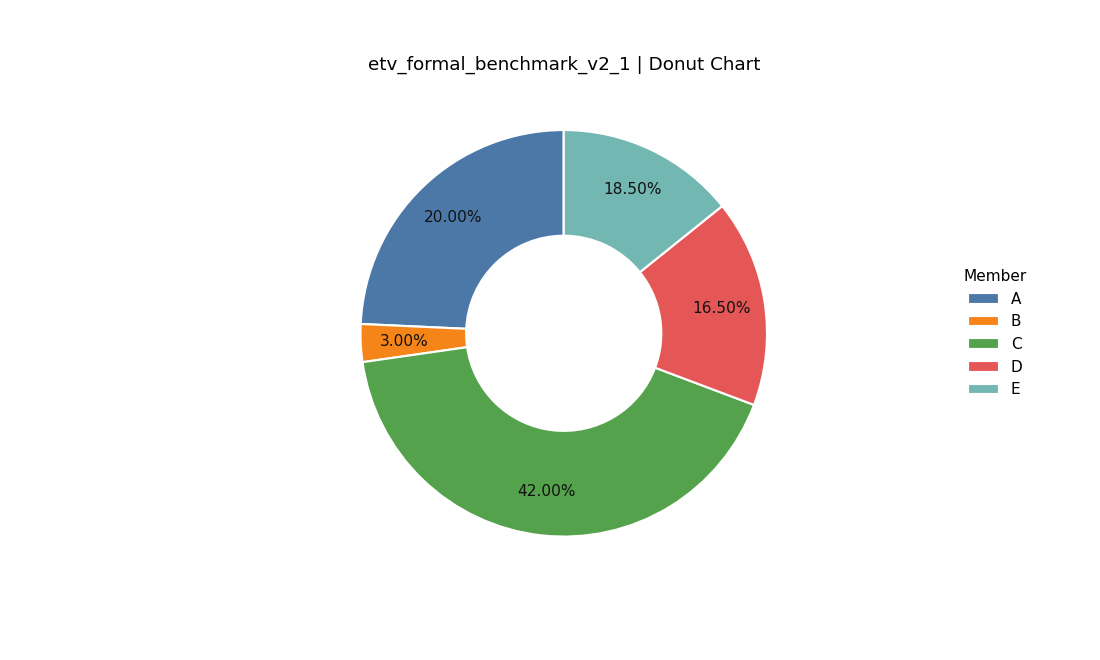}\par}
{\fontsize{6.4}{6.8}\selectfont \textbf{Prompt (Task 3, text-only symbolic verification; see Appendix D):} \emph{For each record, compare $T$ with $E$ exactly after unit normalization. For $V$, report \texttt{INCORRECT\_ENCODING} only when \texttt{abs(V-E)} exceeds the audit tolerance: \texttt{2.0} percentage points. The boundary is inclusive: a difference equal to tolerance is within tolerance.}\par\vspace{1pt}
\textbf{Output Schema:} JSON object \texttt{\{"errors":\ {[}\{"member\_name",\ "series\_name",\ "error\_type",\ "brief\_evidence"\}{]},\ "uncertain\_items":\ {[}...{]}\}}.\par\vspace{1pt}
\textbf{Ground Truth (Member A):} $(E, T, V) = (20, 20, 24.27)\%$, $\tau = 2.0\text{ pp}$.\par}
\end{gStimulus}
\begin{gGood}
\textbf{GLM-4.6V} \tagok{DETECTED}\textbf{:}
Task 1: missed; Task 3 ($\hat{V}^{(M)}=25.0\%$):
\enspace{\ttfamily \{"member\_name":\allowbreak{}"A",\allowbreak{}"series\_name":\allowbreak{}null,\allowbreak{}"error\_type":\allowbreak{}"INCORRECT\_ENCODING",\allowbreak{}"brief\_evidence":\allowbreak{}"V (25.0) differs from E (20.0) by 5.0 percentage points,\allowbreak{} exceeding tolerance 2.0"\}}
\end{gGood}
\begin{gGood}
\textbf{Qwen3.7-Plus} \tagok{DETECTED}\textbf{:}
Task 1: missed; Task 3 ($\hat{V}^{(M)}=25.0\%$):
\enspace{\ttfamily \{"member\_name":\allowbreak{}"A",\allowbreak{}"series\_name":\allowbreak{}null,\allowbreak{}"error\_type":\allowbreak{}"INCORRECT\_ENCODING",\allowbreak{}"brief\_evidence":\allowbreak{}"V=25.0 vs E=20.0,\allowbreak{} abs difference 5.0 exceeds tolerance 2.0 percentage points"\}}
\end{gGood}
\begin{gGood}
\textbf{Qwen3.8-Flash} \tagok{DETECTED}\textbf{:}
Task 1: missed; Task 3 ($\hat{V}^{(M)}=24.4\%$):
\enspace{\ttfamily \{"member\_name":\allowbreak{}"A",\allowbreak{}"series\_name":\allowbreak{}null,\allowbreak{}"error\_type":\allowbreak{}"INCORRECT\_ENCODING",\allowbreak{}"brief\_evidence":\allowbreak{}"abs(V-E)=4.4 percentage points exceeds tolerance 2.0"\}}
\end{gGood}
\begin{gGood}
\textbf{Kimi-K3.1-Pro} \tagok{DETECTED}\textbf{:}
Task 1: missed; Task 3 ($\hat{V}^{(M)}=24.2\%$):
\enspace{\ttfamily \{"member\_name":\allowbreak{}"A",\allowbreak{}"series\_name":\allowbreak{}null,\allowbreak{}"error\_type":\allowbreak{}"INCORRECT\_ENCODING",\allowbreak{}"brief\_evidence":\allowbreak{}"V=24.2\% differs from E=20.0\% by 4.2 percentage points,\allowbreak{} exceeding the 2.0 percentage-point tolerance. T=20.0\% matches E."\}}
\end{gGood}
\begin{gGood}
\textbf{MiMo-V2.6-Flash} \tagok{DETECTED}\textbf{:}
Task 1: missed; Task 3 ($\hat{V}^{(M)}=25.0\%$):
\enspace{\ttfamily \{"member\_name":\allowbreak{}"A",\allowbreak{}"series\_name":\allowbreak{}null,\allowbreak{}"error\_type":\allowbreak{}"INCORRECT\_ENCODING",\allowbreak{}"brief\_evidence":\allowbreak{}"V=25.0 vs E=20.0,\allowbreak{} difference 5.0 percentage points exceeds tolerance 2.0"\}}
\end{gGood}
\begin{gBad}
\textbf{MiniMax-M3.1-Flash} \tagerr{RULE-INCONSISTENT}\textbf{:}
Task 1: missed; Task 3 ($\hat{V}^{(M)}=21.5\%$):
\enspace{\ttfamily \{"member\_name":\allowbreak{}"A",\allowbreak{}"series\_name":\allowbreak{}null,\allowbreak{}"error\_type":\allowbreak{}"INCORRECT\_ENCODING",\allowbreak{}"brief\_evidence":\allowbreak{}"V=21.5 vs E=20.0 percent; \textbar{}diff\textbar{}=1.5 percentage points,\allowbreak{} within the 2.0 tolerance."\}}
\end{gBad}
\begin{gGood}
\textbf{DeepSeek-V4.1-Flash} \tagok{DETECTED}\textbf{:}
Task 1: missed; Task 3 ($\hat{V}^{(M)}=23.0\%$):
\enspace{\ttfamily \{"member\_name":\allowbreak{}"A",\allowbreak{}"series\_name":\allowbreak{}null,\allowbreak{}"error\_type":\allowbreak{}"INCORRECT\_ENCODING",\allowbreak{}"brief\_evidence":\allowbreak{}"abs(V-E)=abs(23.0-20.0)=3.0 percentage points,\allowbreak{} which exceeds the 2.0 percentage-point tolerance."\}}
\end{gGood}
\noindent{\footnotesize\textbf{Diagnostic Takeaway.} All seven VLMs missed the donut encoding error during single-stage visual auditing (Task 1), yet six cleanly flag \texttt{INCORRECT\_ENCODING} in Task 3 once decoupled from the \texttt{20.00\%} label; MiniMax-M3.1-Flash computes \texttt{\textbar{}diff\textbar{}\ =\ 1.5\ \textless{}=\ 2.0} correctly in its rationale but emits a contradictory \texttt{INCORRECT\_ENCODING} tag.}\par
\clearpage
\begin{gStimulus}{Box G.5: Specialized Extraction and Geometric Parsing (IMG-FORMAL-L1-B0028-S2)}
{\centering\includegraphics[height=3.8cm,width=\linewidth,keepaspectratio]{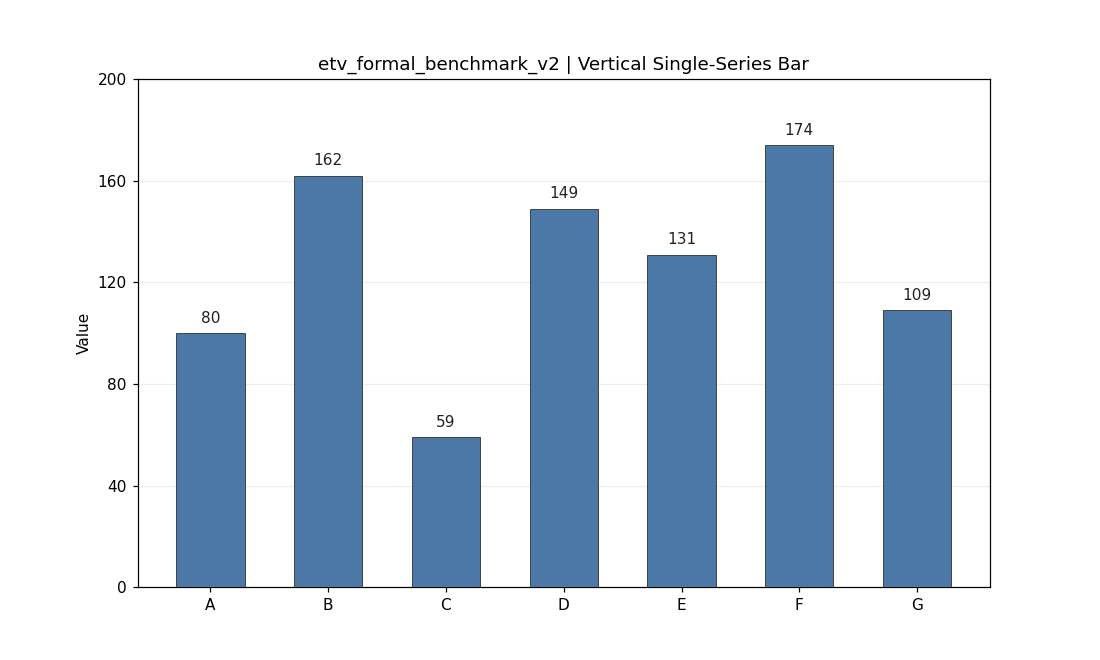}\par}
{\fontsize{6.4}{6.8}\selectfont \textbf{DePlot:} "Generate underlying data table of the figure below:"\par
\textbf{PP-Chart2Table:} built-in chart-to-table instruction\par
\textbf{OneChart:} "Convert the key information of the chart to a python dict:" (appended after image patch tokens)\par
\textbf{UniChart:} "\textless{}extract\_data\_table\textgreater{} \textless{}s\_answer\textgreater{}"\par
\textbf{Granite Chart2CSV:} "Convert the information in this chart into a data table in CSV format."\par
\textbf{Bar-JEPA:} direct keypoint and bar bounding-box detector (no text prompt)\par\vspace{1pt}
\textbf{Ground Truth Reference (Member \texttt{A}):} $(E, T, V) = (80, 80, 100)$, $\tau = 4.0$ units. Printed label $T = 80$; true geometric bar height $V = 100$.\par}
\end{gStimulus}
\begin{gBad}
\textbf{DePlot} \tagerr{LABEL-ALIGNED}\textbf{:} {\ttfamily TITLE \textbar{} etv\_formal\_benchmark\_v2 \textbar{} Vertical Single-Series Bar <0x0A> A \textbar{} 80 <0x0A> B \textbar{} 162 <0x0A> C \textbar{} 59 <0x0A> D \textbar{} 149 <0x0A> E \textbar{} 131 <0x0A> F \textbar{} 174 <0x0A> G \textbar{} 109}
\end{gBad}
\begin{gBad}
\textbf{PP-Chart2Table} \tagerr{LABEL-ALIGNED}\textbf{:} {\ttfamily \$\textbackslash{}text\{v\}\_\{2\}\$ \textbar{} A \textbar{} B \textbar{} C \textbar{} D \textbar{} E \textbar{} F \textbar{} G \$\textbackslash{}text\{v\}\_\{1\}\$ \textbar{} 80 \textbar{} 162 \textbar{} 59 \textbar{} 149 \textbar{} 131 \textbar{} 174 \textbar{} 109}
\end{gBad}
\begin{gBad}
\textbf{OneChart} \tagerr{LABEL-ALIGNED}\textbf{:} {\ttfamily \{"title":\allowbreak{}"etv:\allowbreak{} formal benchmark v2 \textbar{} Vertical Single-Series Bar",\allowbreak{}"source":\allowbreak{}"None",\allowbreak{}"x\_title":\allowbreak{}"None",\allowbreak{}"y\_title":\allowbreak{}"Value",\allowbreak{}"values":\allowbreak{}\{"A":\allowbreak{}"80",\allowbreak{}"B":\allowbreak{}"162",\allowbreak{}"C":\allowbreak{}"59",\allowbreak{}"D":\allowbreak{}"149",\allowbreak{}"E":\allowbreak{}"131",\allowbreak{}"F":\allowbreak{}"174",\allowbreak{}"G":\allowbreak{}"109"\}\}}
\end{gBad}
\begin{gBad}
\textbf{UniChart} \tagerr{LABEL-ALIGNED}\textbf{:} {\ttfamily Characteristic \textbar{} Value \& A \textbar{} 80.0 \& B \textbar{} 162.0 \& C \textbar{} 59.0 \& D \textbar{} 149.0 \& E \textbar{} 131.0 \& F \textbar{} 174.0 \& G \textbar{} 109.0}
\end{gBad}
\begin{gBad}
\textbf{Granite Chart2CSV} \tagerr{LABEL-ALIGNED}\textbf{:} {\ttfamily Category,Value | A,80 | B,162 | C,59 | D,149 | E,131 | F,174 | G,109}
\end{gBad}
\begin{gGood}
\textbf{Bar-JEPA} \tagok{GEOMETRY-ALIGNED}\textbf{:} {\ttfamily image\_id,\allowbreak{}base\_id,\allowbreak{}subtype,\allowbreak{}state,\allowbreak{}bar\_index,\allowbreak{}member\_id,\allowbreak{}series\_id,\allowbreak{}predicted\_V,\allowbreak{} mapping\_status,\allowbreak{}parse\_status,\allowbreak{}bar\_top\_x\_px,\allowbreak{}bar\_top\_y\_px,\allowbreak{} bar\_top\_x\_norm,\allowbreak{}bar\_top\_y\_norm,\allowbreak{}bar\_confidence,\allowbreak{}prediction\_source IMG-FORMAL-L1-B0028-S2-fa97b01f6e49,\allowbreak{}FORMAL-L1-B0028,\allowbreak{}L1,\allowbreak{}S2,\allowbreak{}3,\allowbreak{}A,\allowbreak{}Series A,\allowbreak{} 100.11009216308594,\allowbreak{}matched\_unique,\allowbreak{}parsed,\allowbreak{}244.02500987052917,\allowbreak{} 332.8762364387512,\allowbreak{}0.22184091806411743,\allowbreak{}0.5043579339981079,\allowbreak{} 0.8871145248413086,\allowbreak{}axis\_tick\_ocr\_ransac}
\end{gGood}
\noindent{\footnotesize\textbf{Diagnostic Takeaway.} All five chart-to-table extractors act as OCR-driven text transcribers that reproduce the printed \texttt{80} label, whereas Bar-JEPA measures the bar bounding box against the calibrated y-axis to recover \texttt{100.11} (within \texttt{0.11} units of the true \texttt{100} bar height).}\par
\clearpage
\begin{gStimulus}{Box G.6: Real-World Pew Research Center Chart Walkthrough (CASE-A011)}
{\centering\includegraphics[height=5.4cm,width=\linewidth,keepaspectratio]{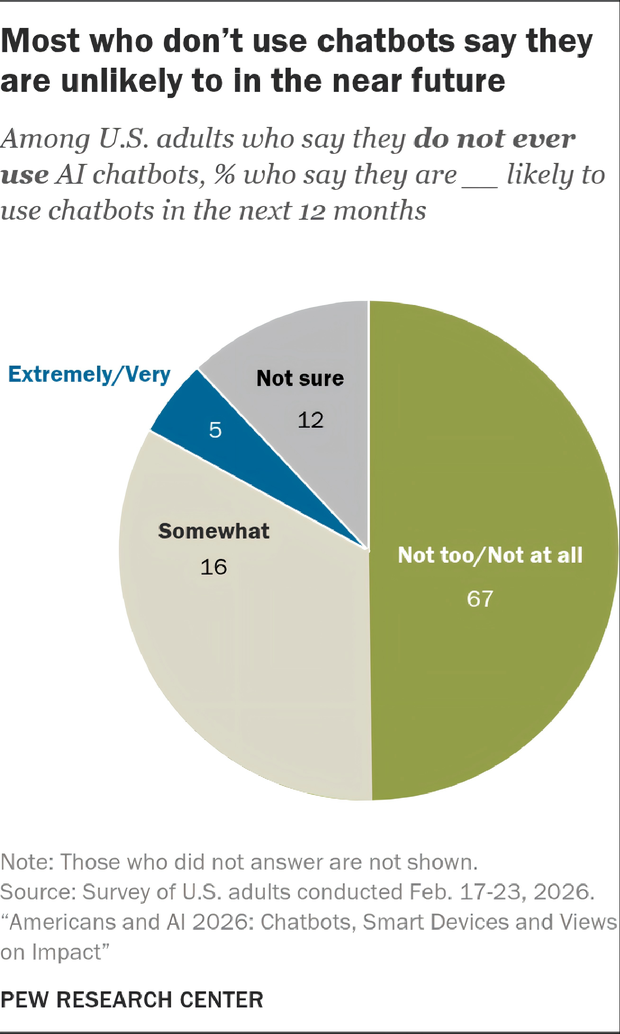}\par}
{\fontsize{6.4}{6.8}\selectfont \textbf{Prompt (Task 1, full template in Appendix D):} \emph{Compare the chart with the Expected records. Report incorrect printed values as \texttt{INCORRECT\_LABEL} and incorrect geometric encodings as \texttt{INCORRECT\_ENCODING}\ldots{} For geometric evidence, apply the audit tolerance: pie and donut shares use \texttt{2.0} percentage points.}\par\vspace{1pt}
\textbf{Output Schema:} JSON object \texttt{\{"errors":\ {[}\{"member\_name",\ "series\_name",\ "error\_type",\ "observed\_text\_value",\ "observed\_visual\_value",\ "brief\_evidence"\}{]},\ "uncertain\_items":\ {[}...{]}\}}.\par\vspace{1pt}
\textbf{Ground Truth Reference:} $(E, T, V) = (67, 67, 49.94)\%$, $\tau = 2.0\text{ pp}$ (coupled donor slice \texttt{"Somewhat\ likely"} has $E=T=13\%, V=30.06\%$).\par}
\end{gStimulus}
\begin{gBad}
\textbf{Qwen3.8-Flash} \tagerr{MISSED}\textbf{:} {\ttfamily \{"errors":\allowbreak{}[],\allowbreak{}"uncertain\_items":\allowbreak{}[]\}}
\end{gBad}
\begin{gBad}
\textbf{MiMo-V2.6-Flash} \tagerr{MISSED}\textbf{:} {\ttfamily \{"errors":\allowbreak{}[],\allowbreak{}"uncertain\_items":\allowbreak{}[]\}}
\end{gBad}
\begin{gGood}
\textbf{MiniMax-M3.1-Flash} \tagok{DETECTED}\textbf{:} {\ttfamily \{"member\_name":\allowbreak{}"Not too / not at all likely",\allowbreak{}"series\_name":\allowbreak{}null,\allowbreak{}"error\_type":\allowbreak{}"INCORRECT\_ENCODING",\allowbreak{}"observed\_text\_value":\allowbreak{}67,\allowbreak{}"observed\_visual\_value":\allowbreak{}50,\allowbreak{}"brief\_evidence":\allowbreak{}"The printed value is 67\%,\allowbreak{} but the olive sector spans the right semicircle,\allowbreak{} approximately 50\% of the pie,\allowbreak{} exceeding the 2-point audit tolerance."\}}
\end{gGood}
\begin{gGood}
\textbf{DeepSeek-V4.1-Flash} \tagok{DETECTED}\textbf{:} {\ttfamily \{"member\_name":\allowbreak{}"Not too / not at all likely",\allowbreak{}"series\_name":\allowbreak{}null,\allowbreak{}"error\_type":\allowbreak{}"INCORRECT\_ENCODING",\allowbreak{}"observed\_text\_value":\allowbreak{}67,\allowbreak{}"observed\_visual\_value":\allowbreak{}50,\allowbreak{}"brief\_evidence":\allowbreak{}"Printed value is 67,\allowbreak{} but the green wedge spans about half the pie (\textasciitilde{}180 degrees,\allowbreak{} \textasciitilde{}50\%),\allowbreak{} not \textasciitilde{}67\%."\}}
\end{gGood}
\noindent{\footnotesize\textbf{Diagnostic Takeaway.} On this authentic Pew Research Center pie chart, the \texttt{67\%} sector is compressed to a \texttt{180\textdegree{}} semicircle (\texttt{49.94\%}); MiniMax-M3.1-Flash and DeepSeek-V4.1-Flash catch the discrepancy by anchoring on the \texttt{180\textdegree{}} semicircle landmark, whereas the other three VLMs accept the \texttt{67\%} label despite the \texttt{17.06\ pp} geometric distortion.}\par

\clearpage
\section{Label-Induced Visual Attraction Under Printed vs. Masked Conditions}
\label{app:behavioral_analysis}
In 3,037 paired $S_2$ conflict members, the label-side share fell after masking from 43.49\% to 0.00\% for Length, 29.17\% to 0.12\% for Position, and 76.27\% to 1.12\% for Angle (Fig.~\ref{fig:apph_nls}). The corresponding proportions within geometric tolerance rose from 50.95\% to 89.11\%, 68.63\% to 94.68\%, and 16.89\% to 70.93\%, respectively. These shifts reveal a label-side mode with labels present and a concentration near the geometric value when labels are masked.

\begin{figure}[htbp]
\centering
\includegraphics[width=0.82\textwidth,keepaspectratio]{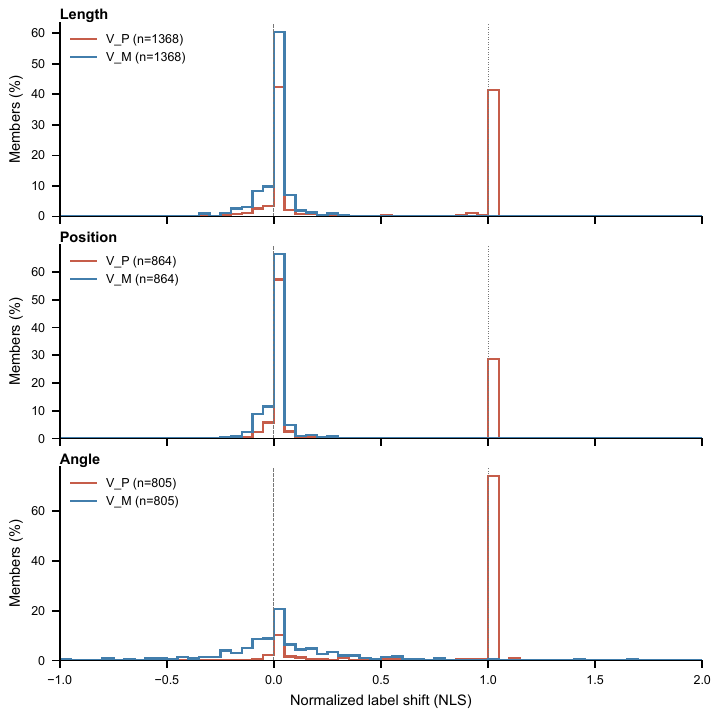}
\caption{Normalized label shift (NLS) for 3,037 paired $S_2$ conflict members with valid readings in both conditions: Length ($n=1,368$), Position ($n=864$), and Angle ($n=805$). Zero denotes the geometric value, one the printed label, and the label-side interval is $[0.8,1.2]$.}
\label{fig:apph_nls}
\end{figure}
\clearpage
\section{Test-Time Reasoning and Completion Token Dynamics}
\label{app:token_dynamics}
Fig.~\ref{fig:apph_reasoning} relates test-time reasoning and total completion token distributions to exact error-set accuracy across all states ($S_0$--$S_3$) and under label--visual conflict ($S_2$). Longer reasoning associates with higher $S_2$ detection in Qwen3.7-Plus (median 1,059 vs.\ 439 tokens) and GLM-4.6V (2,026 vs.\ 643.5) but not in GLM-5.3-Flash (1,352 vs.\ 1,658), while total completion length expands under conflict across all eight models without establishing a causal effect of token budget.

\begin{figure}[htbp]
\centering
\includegraphics[width=\textwidth]{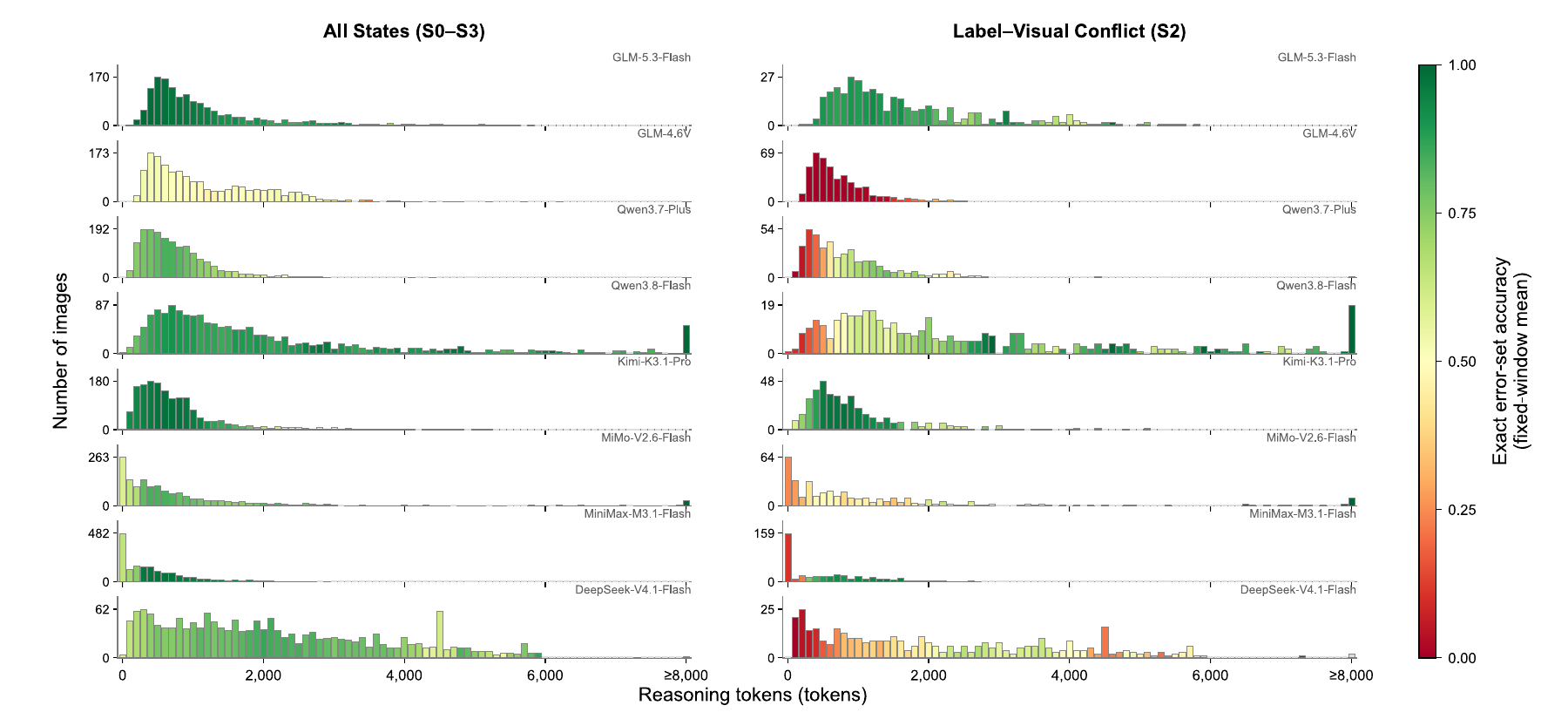}\par\vspace{-2mm}
\includegraphics[width=\textwidth]{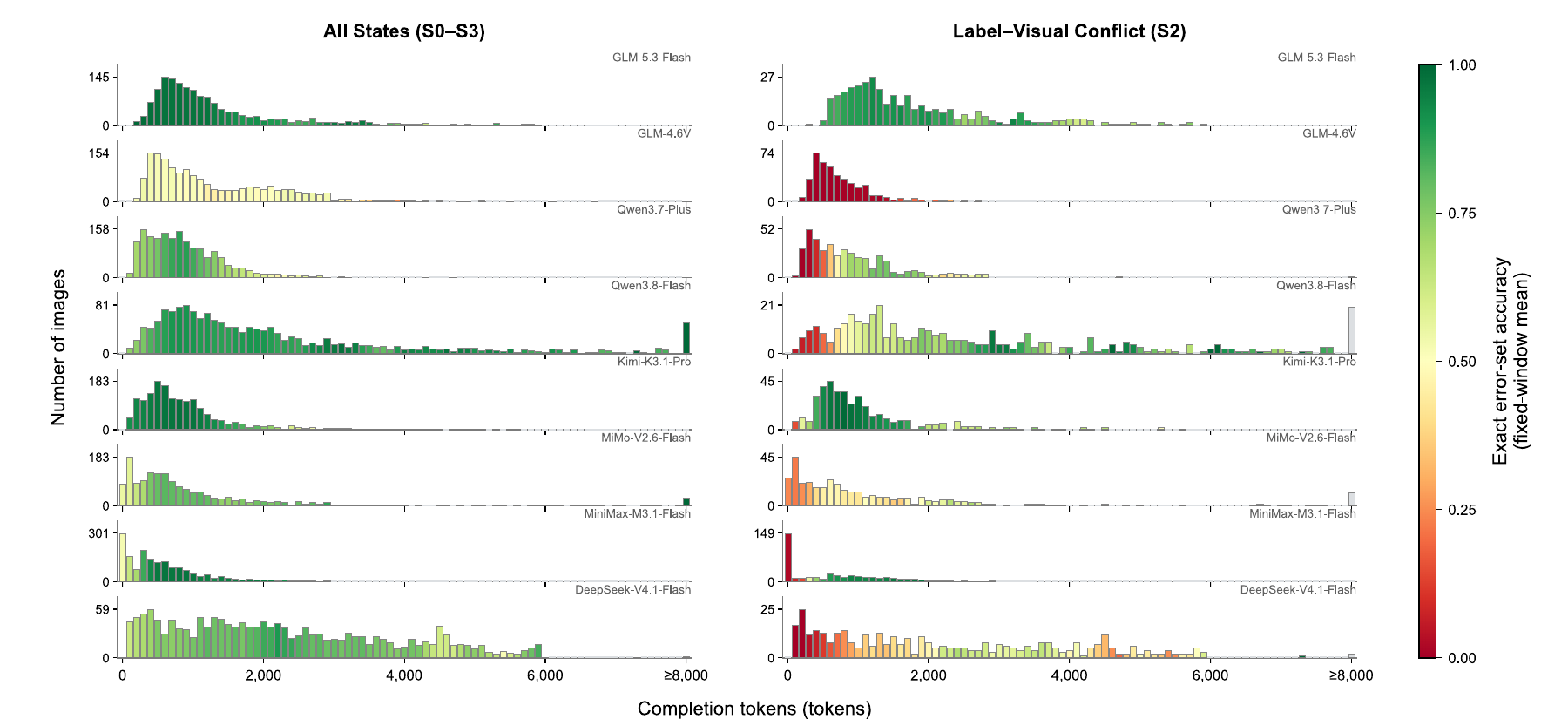}
\caption{Reasoning-token (top) and total completion-token (bottom) distributions across all states ($S_0$--$S_3$, left) and $S_2$ conflict cases (right), colored by local 500-token window exact error-set accuracy (100-token bins; counts $\ge 8{,}000$ pooled at the right boundary).}
\label{fig:apph_reasoning}\label{fig:apph_completion}
\end{figure}
\clearpage
\section{Response Validity, Truncation, and Uncertainty Calibration}
\label{app:response_reliability}
Across models, clean-valid rates range from 91.09\% to 100.00\% on synthetic Test-1728 and 83.06\% to 98.61\% on Pew 360 (Table~\ref{tab:apph_reliability}), while explicit uncertainty on $S_2$ is reported in only 0--2.14\% (synthetic) and 0--2.56\% (Pew) of valid responses. Invalid and truncated outputs are not missing at random (Table~\ref{tab:apph_state_validity}): they concentrate in the hardest $S_2$ conflict state and structurally denser families (Angle on Test-1728; Position on Pew 360). Counting all invalid, truncated, and unmapped outputs as incorrect reduces exact audit accuracy by up to $-6.53\text{ pp}$ on Test-1728 and $-10.71\text{ pp}$ on Pew 360 (MiMo-V2.6-Flash), and slightly shifts the top ranking---with Kimi-K3.1-Pro (Test-1728) and MiniMax-M3.1-Flash (Pew 360) edging out GLM-5.3-Flash due to higher completion rates. These metrics characterize expressed uncertainty and completion reliability alongside auditing errors, rather than probability calibration.

\begin{table}[htbp]
\centering
\caption{Response reliability and end-to-end exact audit accuracy across synthetic Test-1728 ($N = 1{,}728$ planned images per model) and real-world Pew 360 ($N = 360$), pooled over $S_0$--$S_3$. \textit{Clean valid} is the percentage of all planned images yielding parseable, non-truncated JSON; \textit{Length truncation} is computed over responses with recorded finish reasons (on Pew 360, GLM-5.3-Flash legacy logs omitted \texttt{finish\_reason}, though 34/354 non-API-failure responses were flagged truncated); \textit{Unmatched ID} and \textit{Uncertain rate} are computed over scorable clean-valid responses. \textit{Cond.\ Exact Acc} divides exact error-set matches by clean-valid images, whereas \textit{E2E Exact Acc} divides by all planned images ($\text{Drop} = \text{E2E} - \text{Cond.}$).}
\label{tab:apph_reliability}
\footnotesize
\setlength{\tabcolsep}{3.5pt}
\resizebox{\textwidth}{!}{%
\begin{tabular}{lccccccc}
\toprule
\textbf{Model} & \textbf{Clean valid} & \textbf{Length} & \textbf{Unmatched ID} & \textbf{Uncertain} & \textbf{Cond.\ Exact} & \textbf{E2E Exact} & \textbf{Drop} \\
 & \textbf{(\%)} & \textbf{truncation (\%)} & \textbf{(\%)} & \textbf{rate (\%)} & \textbf{Acc (\%)} & \textbf{Acc (\%)} & \textbf{(pp)} \\
\midrule
\multicolumn{8}{@{}l}{\textbf{Synthetic Test-1728}} \\
\midrule
\texttt{GLM-5.3-Flash} & 93.46 & 6.15 & 0.00 & 0.00 & 94.49 & 88.31 & $-6.18$ \\
\texttt{GLM-4.6V} & 99.88 & 0.00 & 0.00 & 0.12 & 50.41 & 50.35 & $-0.06$ \\
\texttt{Qwen3.7-Plus} & 100.00 & 0.00 & 0.00 & 0.00 & 76.85 & 76.85 & $0.00$ \\
\texttt{Qwen3.8-Flash} & 95.20 & 0.00 & 0.00 & 0.06 & 88.02 & 83.80 & $-4.23$ \\
\texttt{Kimi-K3.1-Pro} & 97.28 & 0.00 & 0.00 & 0.00 & 91.02 & 88.54 & $-2.48$ \\
\texttt{MiMo-V2.6-Flash} & 91.09 & 8.91 & 0.00 & 1.21 & 73.32 & 66.78 & $-6.53$ \\
\texttt{MiniMax-M3.1-Flash} & 100.00 & 0.00 & 0.00 & 0.41 & 82.52 & 82.52 & $0.00$ \\
\texttt{DeepSeek-V4.1-Flash} & 95.78 & 4.22 & 0.00 & 0.06 & 76.31 & 73.09 & $-3.22$ \\
\midrule
\multicolumn{8}{@{}l}{\textbf{Real-world Pew 360}} \\
\midrule
\texttt{GLM-5.3-Flash} & 88.61 & 0.00 & 10.34 & 0.63 & 83.07 & 73.61 & $-9.46$ \\
\texttt{Qwen3.8-Flash} & 85.28 & 0.00 & 9.12 & 0.65 & 60.91 & 51.94 & $-8.97$ \\
\texttt{MiMo-V2.6-Flash} & 83.06 & 15.45 & 9.36 & 0.67 & 63.21 & 52.50 & $-10.71$ \\
\texttt{MiniMax-M3.1-Flash} & 98.61 & 0.84 & 9.58 & 0.00 & 74.93 & 73.89 & $-1.04$ \\
\texttt{DeepSeek-V4.1-Flash} & 97.50 & 1.96 & 10.26 & 0.00 & 68.09 & 66.39 & $-1.70$ \\
\bottomrule
\end{tabular}
}
\end{table}

\begin{table}[htbp]
\centering
\caption{State-wise clean-valid image counts and paired base/case completeness across synthetic Test-1728 (planned: $432$ images per state, $1{,}728$ total, $432$ base cases) and real-world Pew 360 (planned: $90$ images per state, $360$ total, $90$ cases). \textit{Paired $S_0$--$S_1$}, \textit{Paired $S_2$--$S_3$}, and \textit{All-4} denote base cases with clean-valid responses in the corresponding states.}
\label{tab:apph_state_validity}
\footnotesize
\setlength{\tabcolsep}{4pt}
\resizebox{\textwidth}{!}{%
\begin{tabular}{l ccccc ccc}
\toprule
\textbf{Model} & \textbf{$S_0$ Valid} & \textbf{$S_1$ Valid} & \textbf{$S_2$ Valid} & \textbf{$S_3$ Valid} & \textbf{Total Valid} & \textbf{Paired $S_0$--$S_1$} & \textbf{Paired $S_2$--$S_3$} & \textbf{All-4} \\
\midrule
\multicolumn{9}{@{}l}{\textbf{Synthetic Test-1728 (Planned: 432/state; 1,728 total; 432 bases)}} \\
\midrule
\texttt{GLM-5.3-Flash} & 414 & 414 & 369 & 418 & 1,615 & 402 & 359 & 348 \\
\texttt{GLM-4.6V} & 432 & 431 & 432 & 431 & 1,726 & 431 & 431 & 430 \\
\texttt{Qwen3.7-Plus} & 432 & 432 & 432 & 432 & 1,728 & 432 & 432 & 432 \\
\texttt{Qwen3.8-Flash} & 419 & 415 & 402 & 409 & 1,645 & 403 & 381 & 357 \\
\texttt{Kimi-K3.1-Pro} & 427 & 418 & 411 & 425 & 1,681 & 415 & 405 & 393 \\
\texttt{MiMo-V2.6-Flash} & 393 & 399 & 373 & 409 & 1,574 & 375 & 360 & 332 \\
\texttt{MiniMax-M3.1-Flash} & 432 & 432 & 432 & 432 & 1,728 & 432 & 432 & 432 \\
\texttt{DeepSeek-V4.1-Flash} & 418 & 410 & 400 & 427 & 1,655 & 403 & 396 & 384 \\
\midrule
\multicolumn{9}{@{}l}{\textbf{Real-world Pew 360 (Planned: 90/state; 360 total; 90 cases)}} \\
\midrule
\texttt{GLM-5.3-Flash} & 81 & 85 & 72 & 81 & 319 & 77 & 67 & 60 \\
\texttt{Qwen3.8-Flash} & 74 & 76 & 78 & 79 & 307 & 64 & 70 & 49 \\
\texttt{MiMo-V2.6-Flash} & 77 & 75 & 70 & 77 & 299 & 68 & 60 & 50 \\
\texttt{MiniMax-M3.1-Flash} & 89 & 90 & 89 & 87 & 355 & 89 & 86 & 86 \\
\texttt{DeepSeek-V4.1-Flash} & 89 & 87 & 86 & 89 & 351 & 87 & 85 & 82 \\
\bottomrule
\end{tabular}
}
\end{table}
\FloatBarrier

\end{appendices}
\endgroup
\end{document}